\documentclass{article}
\usepackage[T1]{fontenc}
\usepackage[preprint]{colm2026_conference}

\usepackage{amsmath,amsfonts,bm}

\def\eqref#1{equation~\ref{#1}}

\def\1{\bm{1}}

\DeclareMathAlphabet{\mathsfit}{\encodingdefault}{\sfdefault}{m}{sl}
\SetMathAlphabet{\mathsfit}{bold}{\encodingdefault}{\sfdefault}{bx}{n}

\usepackage{booktabs}
\usepackage{array}
\usepackage{multirow}
\usepackage{makecell}
\usepackage{siunitx}
\usepackage{hyperref}
\usepackage{colortbl}
\usepackage{xspace}
\newcommand{\dclm}{\textsc{DCLM}\xspace}
\newcommand{\megamathpp}{\textsc{\mbox{MegaMath++}}\xspace}
\newcommand{\mathsynth}{\textsc{\mbox{Math-Synth}}\xspace}
\newcommand{\codesynth}{\textsc{\mbox{Code-Synth}}\xspace}
\newcommand{\dataset}[1]{\textsc{\mbox{#1}}}
\newcommand{\model}[1]{\textsc{\mbox{#1}}}
\newcommand{\sd}[1]{{\tiny\(\pm\)#1}}
\usepackage{url}
\usepackage{listings}
\usepackage{amsmath}
\usepackage{amssymb}
\usepackage{subcaption}
\usepackage{graphicx}
\usepackage{tcolorbox}
\usepackage{placeins}
\tcbuselibrary{raster}
\tcbuselibrary{listings,breakable}
\newtcolorbox{graderubric}[1]{
    title={#1},
    breakable,
    colback=white,
    colframe=black,
    colbacktitle=white,
    coltitle=black,
    fonttitle=\bfseries,
    fontupper=\small,
    boxrule=0.6pt,
    arc=0pt,
    left=2mm,
    right=2mm,
    top=1mm,
    bottom=1mm
}


\usepackage{tikz}
\usepackage[bottom]{footmisc}
\usepackage[letterpaper, top=2.4cm, bottom=2.0cm, left=2.5cm, right=2.5cm,
  headheight=20pt, headsep=14pt, footskip=24pt, marginparwidth=2.1cm, marginparsep=0.2cm]{geometry}
\tcbuselibrary{skins,breakable}

\definecolor{ink}{HTML}{0F1E3C}
\definecolor{inksoft}{HTML}{334163}
\definecolor{inkmute}{HTML}{6B7388}
\definecolor{abstractfill}{HTML}{EAF1FB}
\definecolor{brandblue}{HTML}{2A61F1}
\definecolor{brandsky}{HTML}{00A9F4}
\definecolor{brandcyan}{HTML}{6FE5F5}
\colorlet{coverink}{ink}
\colorlet{coverinksoft}{inksoft}
\colorlet{coverheader}{ink}
\newcommand{\coverlogo}{assets/datology_logo_dark.pdf}
\newcommand{\coverunderlay}{\fill[abstractfill] (frame.south west) rectangle (frame.north east);}
\newcommand{\coveroverlay}{%
  \fill[brandblue] ([yshift=-0.30cm]frame.north east) circle (0.65cm);
  \fill[brandsky] ([xshift=-1.10cm, yshift=-1.10cm]frame.north east) circle (0.40cm);
  \fill[brandcyan] ([xshift=-1.45cm, yshift=-0.40cm]frame.north east) circle (0.22cm);}

\newcommand{\papertitle}{Generative Curriculum Learning}
\newcommand{\paperbyline}{Animesh Jha$^{1}$, Karthik Mohan$^{2\dagger}$, Haakon Mongstad$^{1}$, Maximilian B\"other$^{1}$, Ties Robroek$^{1}$,\\
Ari S.~Morcos$^{1}$, David Schwab$^{1}$, Matthew Leavitt$^{1}$, Pratyush Maini$^{1}$\\[3pt]
  {\footnotesize $^{1}$DatologyAI\quad $^{2}$UC San Diego}}

\renewcommand{\headrule}{\vskip 2pt{\color{coverink}\hrule width\headwidth height 0.8pt}}
\fancypagestyle{cover}{\fancyhf{}\renewcommand{\headrule}{}\cfoot{\thepage}}

\renewcommand{\maketitle}{%
  \thispagestyle{cover}%
  \noindent
  \begin{tcolorbox}[enhanced, colback=white, colframe=white, boxrule=0pt, arc=4pt,
      left=18pt, right=18pt, top=12pt, bottom=12pt, before skip=0pt, after skip=0pt,
      underlay={\begin{scope}\path[clip,rounded corners=4pt] (frame.south west) rectangle (frame.north east);\coverunderlay\end{scope}},
      overlay={\begin{scope}\path[clip,rounded corners=4pt] (frame.south west) rectangle (frame.north east);\coveroverlay\end{scope}}]
    \setlength{\parindent}{0pt}%
    \includegraphics[height=16pt]{\coverlogo}\par
    \vspace{1.2em}
    {\LARGE\bfseries\color{coverink}\papertitle\par}
    \vspace{0.7em}
    {\small\color{coverinksoft}\paperbyline\par}
    \vspace{0.9em}
    {\small\color{coverink}Curriculum learning, training on data in a defined order rather than at random, has been frustratingly inconsistent for LLM pretraining despite its intuitive appeal, success in reinforcement learning, and ubiquity in human and animal learning environments. We start by implementing representative curriculum methods to confirm the inconsistency. We find, for example, that a method that helps by 6 percentage points (pp) on one corpus hurts by the same amount on another, and only uniform sampling is robust to the choice of corpus. This leads us to identify a shortcoming of existing curriculum methods: they take the corpus as given and impose an order over it. We argue that this puts the cart before the horse. An arbitrary corpus that was never designed to be progressive may not contain the material a model needs at each stage or the signals required to create a curriculum. We sidestep this problem by turning to synthetic data, which allows us to write the curriculum directly into the data. We define this as \emph{generative curriculum learning}. In generative curriculum learning, we specify a progression of stages first, and then generate the data for each stage. We demonstrate its efficacy first in math, in which we rewrite math problems using a curriculum of grade level difficulty for grades 1 through 7. Training in grade order beats uniform sampling of the same data by 3--6~pp on \dataset{GSM8K} and \dataset{MATH-500} pass@8 at both 0.6B and 1.7B parameters. We find that this holds across domains, from mathematics to code. Our results suggest that generating data with an explicitly designed progression is a promising, underexplored axis for curriculum research in LLM pretraining.
\par}
  \end{tcolorbox}\par
  \vspace{1.0em}%
  {\renewcommand{\thefootnote}{}\footnotetext{$^{\dagger}$Work done while interning at DatologyAI.}}%
}

\usetikzlibrary{calc}
\definecolor{labsnavy}{HTML}{10224A}
\definecolor{labsslate}{HTML}{43536B}
\definecolor{labsblue}{HTML}{2A61F1}
\hypersetup{colorlinks=true,citecolor=labsblue,linkcolor=labsblue,urlcolor=labsblue}
\colorlet{coverink}{labsnavy}
\colorlet{coverinksoft}{labsslate}
\colorlet{coverheader}{labsblue}
\renewcommand{\coverlogo}{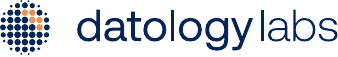}
\renewcommand{\coverunderlay}{\path let \p1=($(frame.north east)-(frame.south west)$) in node[inner sep=0pt] at (frame.center) {\includegraphics[width=\x1,height=\y1]{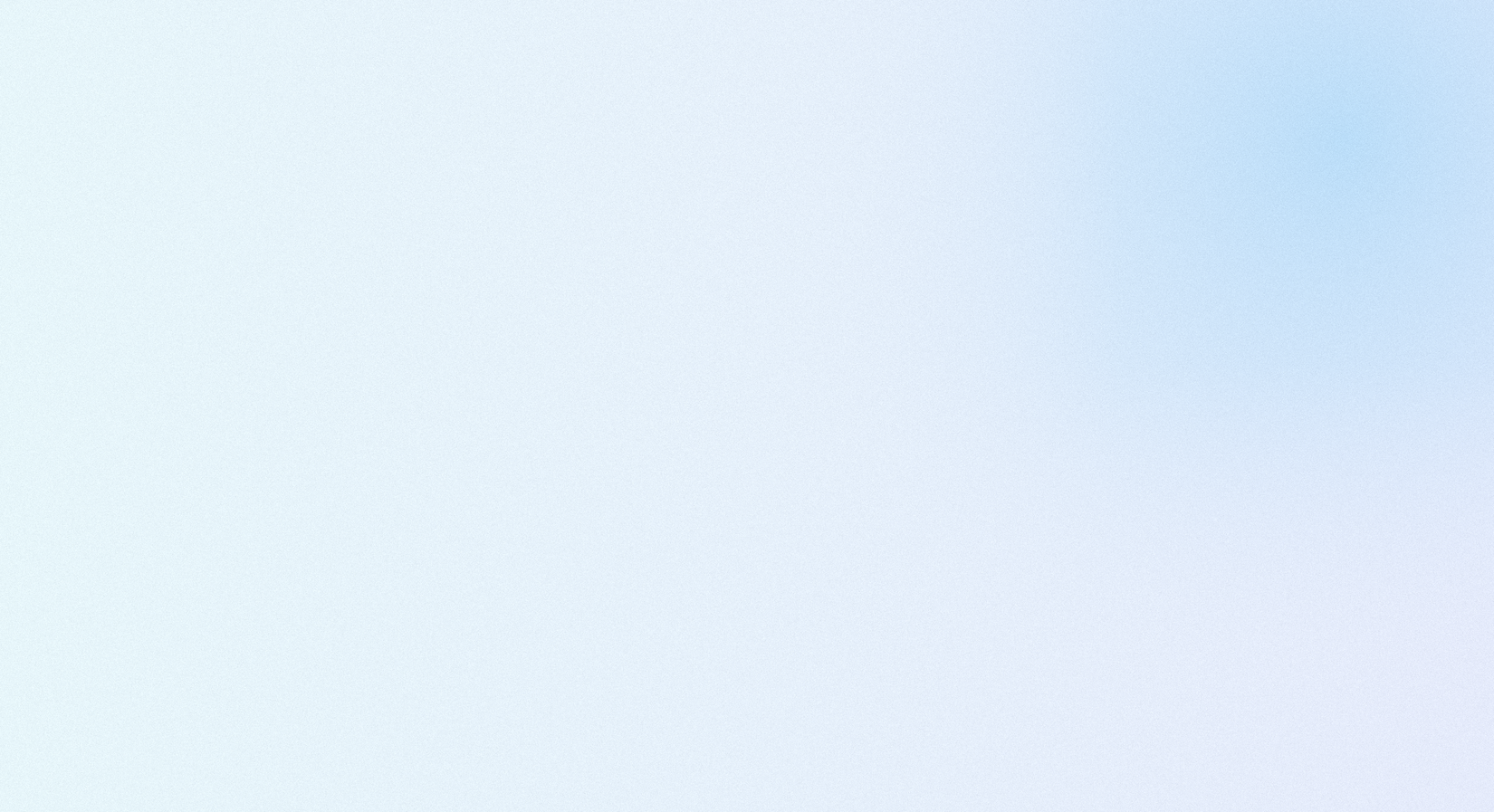}};}

\begin{document}
\maketitle

\section{Introduction}
\begin{figure}[b]
    \centering
    \includegraphics[width=\textwidth]{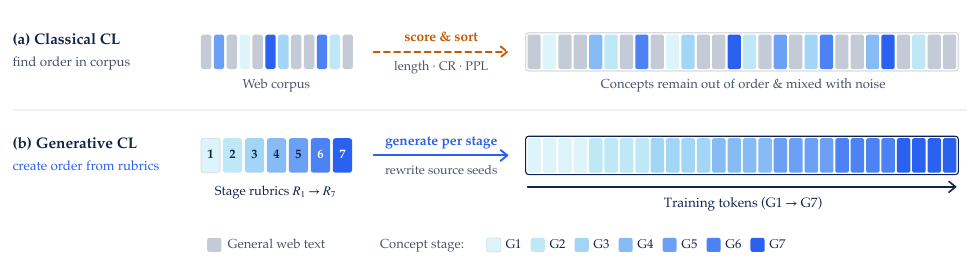}
    \caption{\textbf{Two ways to build a curriculum:} (a) Classical curriculum learning scores the documents of an existing corpus and sorts them. The concepts remain out of order and mixed with unrelated text. (b) Generative curriculum learning specifies a progression and generates data for each stage, so the corpus follows the progression.}
    \label{fig:curriculum-concept}
\end{figure}

\begin{figure}[t]
    \centering
    \includegraphics[width=\textwidth]{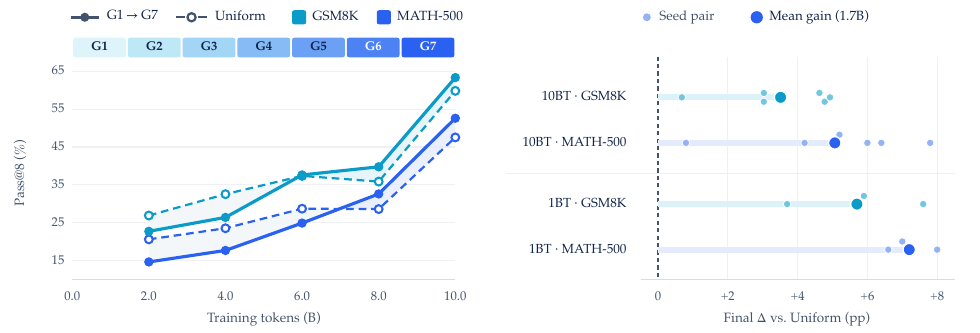}
    \caption{\textbf{Training in grade order beats uniform shuffling of the same data.} \model{Qwen3-1.7B} trained from scratch on \mathsynth, either in grade order (G1$\to$G7) or uniformly shuffled. Each seed pair shares an initialization and sees the same data once, so only the order differs. \textbf{Left:} pass@8 during 10BT training, averaged over six seed pairs. The grade-ordered model trails early and finishes ahead, as it is taught more and more complex topics. \textbf{Right:} final gain in pass@8 over Uniform on \dataset{GSM8K} and \dataset{MATH-500} at 10BT (six seed pairs) and 1BT (three seed pairs). We plot the mean along with the individual paired differences.}
    \label{fig:grade1-to7-training-curves}
\end{figure}

Language models are typically pretrained by randomly sampling data. Curriculum learning is the idea that a deliberate order beats a random one, and has been proved to work quite well in certain cases, \citep{Elman1993LearningAD,Sanger1994NeuralNL,Avrahami01081997,bengio2009curriculum}, however in practice it rarely does \citep{wu2020curricula}, and language model pretraining is no exception \citep{zhang2026beyond}. 
We observe this inconsistency firsthand when reimplementing representative curriculum methods and training models on \megamathpp, a curated corpus of mathematical web text, and \dclm, a general web corpus \citep{li2024datacomplm}. The same method raises (relative to uniform) \dataset{GSM8K} pass@8 by 5.3--6.0~pp on \megamathpp and lowers it by 5.8--7.8~pp on \dclm (\S\ref{sec:dclm-results}).

Curricula do work in reinforcement learning (RL), where an agent produces training data through rollouts, and a curriculum decides which tasks it attempts next. Methods that select or generate tasks based on an agent’s current capabilities have been shown to accelerate learning and improve generalization \citep{florensa2018automatic,matiisen2019teacher,jiang2021prioritized}, with similar findings emerging for language models \citep{chen2025self,bae2026online,gao2026prompt}. These results suggest that curricula are most effective when training data is matched to what a model is ready to learn. We hypothesize that the same principle extends to pretraining.

In reinforcement learning, curricula match tasks to an agent's evolving capabilities by evaluating its performance throughout training. In pretraining, repeated evaluation over billions of tokens is expensive, so we instead design a fixed progression in advance. Existing methods construct such curricula by sorting documents from a fixed corpus, but the resulting progression is limited by whatever structure the corpus already contains (Figure~\ref{fig:curriculum-concept}a). Synthetic data generation allows language models to generate and rewrite high-quality training data at massive scale \citep{maini-etal-2024-rephrasing,su-etal-2025-nemotron}. Rather than finding an order in existing data, we can generate data to follow a meaningful learning progression from the outset (Figure~\ref{fig:curriculum-concept}b). We call this generative curriculum learning and show that training on synthetic data in its intended progression improves performance over uniformly sampling the same examples. We test this primarily on school mathematics, and find that the result transfers to code.

\section{Related Work}\label{sec:related}

\subsection{Curriculum Learning and Data Ordering}

Curriculum learning as a process has largely sporadic results, where training on easy examples before hard ones works depending on how difficulty is measured and the rate at which various examples are introduced.  \citep{Elman1993LearningAD,Sanger1994NeuralNL,Avrahami01081997,bengio2009curriculum}. \citep{kocmi2017curriculum,zhang2018empirical,hacohen2019power,platanios2019competence,xu2020curriculum}. \citet{wu2020curricula} found that on standard image benchmarks curricula barely help unless training is short or labels are noisy.
Curricula for language-model pretraining take a corpus that already exists and decide the order of its documents. Most rank the documents by a difficulty score. For example, \citet{zhang2026beyond} use scores that need no trained model, such as length and compression ratio, and compare them under several schedules. Other methods involving models include the perplexity gap between a weak and a strong model \citep{zhang2025preference}. \citep{schoenegger2025influence}, and \citet{dai2026demystifying} study how to turn precomputed scores into a training order. SkyLadder \citep{zhu2026skyladder} orders the context length instead of the documents. It starts with a short window and lengthens it during training, like the two-stage short-to-long training of \citet{press2021shortformer}.

Whether a curriculum helps, however, depends on more than the order alone. In mathematical post-training, \citet{jia2026curriculum} find that forward ordering helps in some settings while reverse ordering works better in others. The learning-rate schedule also matters, for example, with learning-rate decay, data introduced later in training has less influence \citep{luo2026learning}, and changing the schedule alone can change which ordering performs best \citep{wen2026data}. Models may also forget examples encountered early in training \citep{kirkpatrick2017overcoming,toneva2018empirical}. Together, these findings suggest that a successful curriculum must account for when and how the model learns from each stage.

\subsection{Curricula in Reinforcement Learning}

Our approach draws on curriculum learning in reinforcement learning (RL), where tasks are selected or generated to match an agent's evolving capabilities \citep[see][for a survey]{portelas2020automatic}. Several methods use the agent's learning progress to determine what it should encounter next. \citet{graves2017automated} use a bandit to select tasks based on improvements in performance, while teacher--student curriculum learning \citep{matiisen2019teacher} measures progress through the slope of the student's learning curve, revisiting tasks the student is forgetting. Prioritized level replay \citep[PLR;][]{jiang2021prioritized} instead prioritizes levels where the agent's value estimates are inaccurate or that have not been encountered recently.

Other methods generate tasks suited to the agent's current abilities rather than selecting from a fixed set. Goal GAN \citep{florensa2018automatic} generates goals of intermediate difficulty, while PAIRED \citep{dennis2020emergent} constructs environments that expose weaknesses in the protagonist agent. Similarly, \citet{racaniere2019automated} train a setter to propose goals to a solver, and \citet{klink2022curriculum} progressively move from easier tasks toward target tasks. More recent work applies related principles to RL for language models by selecting prompts of intermediate difficulty \citep{bae2026online,gao2026prompt}, sampling problem categories based on learning progress \citep{chen2025self}, or simplifying problems that the model cannot yet solve \citep{zhang2025clpo}.

\subsection{Generated Pretraining Data and Generated Curricula}
Language models now write pretraining data as well as learn from it. Corpora generated for a target reader, such as short stories in a child's vocabulary \citep{eldan2023tinystories} or textbook-style exercises \citep{gunasekar2023textbooks}, can train small models from scratch, and rewriting web documents with a language model is a common way to improve a pretraining corpus \citep{maini-etal-2024-rephrasing,su-etal-2025-nemotron}. Beyond improving data quality, synthetic generation also allows us to explicitly control the difficulty and progression of training examples. Prior work has explored this possibility in several settings. \citet{feng2024child} generate child-directed dialogues conditioned on age but find no benefit from training in age order. \citet{tankala2025curll} generate data following a skill graph with prerequisite relationships across developmental stages, while \citet{lee2024instruction} order synthetically generated instruction-tuning data by difficulty. \citet{neema2025amateur} generate textbook-style content for continual pretraining and find that a staged schedule works best. Together, these studies demonstrate the possibility of constructing curricula through synthetic generation, although the benefits of training on the resulting data in a deliberate progression remain inconsistent across settings.

\section{Method}

\label{sec:schedules}
A curriculum has two parts: ordered groups of documents, $B_1,\ldots,B_K$, and a schedule that determines when the model sees each group. We form the groups by scoring an existing corpus (Section~\ref{sec:ordering-existing}) or by generating data for each stage of a progression (Section~\ref{sec:generating}). We fix both the groups and the schedule before training. This avoids the cost of repeatedly evaluating the model to choose its next training data. Across curricula, we keep the data the same and change only its order.

We use four schedules. The uniform schedule samples documents in random order without using the groups and serves as our baseline. The sequential schedule trains on each group once, in order, $B_1\rightarrow\cdots\rightarrow B_K$. We call the training period assigned to each group its phase. The reverse schedule follows the same phases in the opposite order, $B_K\rightarrow\cdots\rightarrow B_1$. Comparing the two tests whether direction matters beyond grouping similar documents together. The interleaved schedule repeats the progression over several shorter cycles. Each cycle uses new documents from every group, so individual documents do not repeat. Every group receives the same total share of training as under the sequential schedule.

A phase can include documents from groups other than its active group. With 95/5 mixing, 95\% of examples come from the active group and 5\% from the others. Equal phase lengths preserve each group's total share of training. Background mixing is intended to reduce overfitting to the active group and forgetting of earlier groups \citep{kirkpatrick2017overcoming}. Overfitting also motivates the interleaving used by \citet{zhang2026beyond}. RL curricula similarly revisit tasks, using the staleness term in prioritized level replay \citep{jiang2021prioritized} or returning to forgotten tasks in teacher--student curricula \citep{matiisen2019teacher}. Those methods evaluate the learner to decide what to revisit; our background mixture is fixed before training. We use 95/5 mixing for grade curricula unless stated otherwise. The score-based curricula follow their original methods and use only the active group (100/0). Section~\ref{sec:mixing} compares the two mixing settings for grade curricula. Appendix~\ref{app:baseline-implementations} gives the scoring rules and schedules for each method.

\subsection{Ordering Existing Data}
\label{sec:ordering-existing}
We assign each document a score, sort the corpus by that score, and divide it into $K$ groups. Documents are shuffled within each group. We use four scores, the first three from \citet{zhang2026beyond} and the fourth from \citet{zhang2025preference}:
\begin{itemize}
\item \textbf{Length.} The number of tokens in the document, shortest first.
\item \textbf{Compression.} The ratio of uncompressed to compressed text length, most compressible first.
\item \textbf{Perplexity.} The document's perplexity under a frozen reference model, lowest first.
\item \textbf{PDPC.} The perplexity-difference-based preference curriculum compares a weak and a strong reference model, $s(x)=1-\mathrm{PPL}_{\mathrm{strong}}(x)/\mathrm{PPL}_{\mathrm{weak}}(x)$, lowest first.
\end{itemize}
 Following \citet{zhang2026beyond}, we use $K=10$ groups, except for PDPC, which uses two.

\subsection{Generating Data for an Order}
\label{sec:generating}
\begin{figure}[t]
    \centering
    \includegraphics[width=\textwidth]{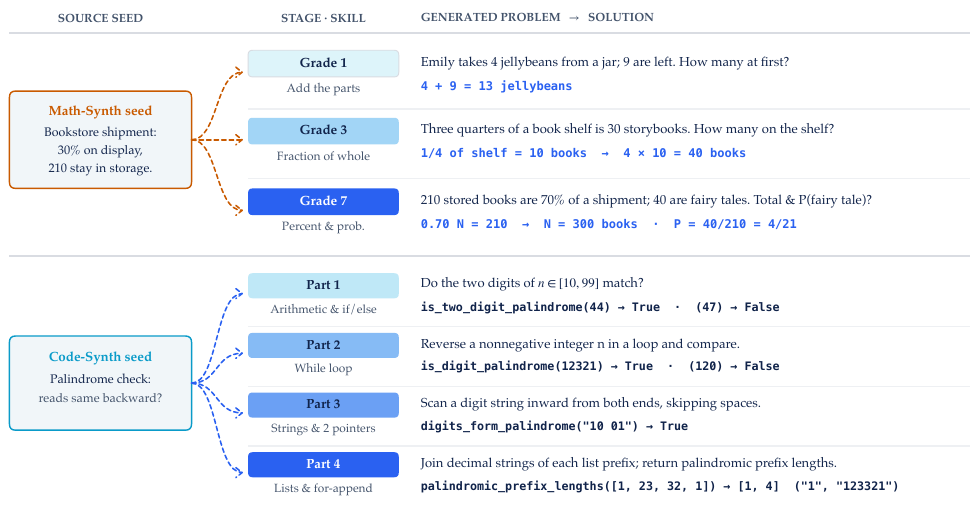}
    \caption{\textbf{One source rewritten for each stage.} A \mathsynth source problem rewritten for grades 1, 3 and 7 (top) and a \codesynth source function rewritten for parts 1 through 4 (bottom). Each row gives the skill the stage teaches and a condensed version of the generated problem and its solution.}
    \label{fig:seed-progression}
\end{figure}

In generative curriculum learning, we first choose the stages of a progression and write a specification $R_g$ for each stage $g$. A generator $p_\theta$ rewrites each source problem $x_i$ to fit that specification, $y_{i,g}\sim p_\theta(y\mid x_i,R_g)$. Group $B_g$ contains the outputs for stage $g$. This assigns each document to a stage during generation, rather than inferring its position from a score afterwards. Once the stages and specifications are chosen, we can compare schedules for presenting them during training. Figure~\ref{fig:seed-progression} shows one source problem rewritten for several stages.

\section{Experimental Setup}
\label{sec:setup-data}
We train \model{Qwen3-0.6B} and \model{Qwen3-1.7B} \citep{qwen3technicalreport} from scratch at two budgets, 1 billion tokens (1BT) and 10 billion tokens (10BT), with three seeds per setting. We use Zephon \citep{Bother2026Zephon}, a deterministic data loader that tokenizes, packs and mixes documents during training. A schedule is a set of sampling weights over the groups, and Zephon changes these weights as training proceeds. For a given seed it produces the same sequence of batches on any number of GPUs and across restarts, so two runs of a fixed curriculum differ only by seed. Table~\ref{tab:training-hyperparameters} documents the remaining training hyperparameters. We train on four corpora. On the first three we run the score-based curricula of Section~\ref{sec:ordering-existing}, on \mathsynth we also run the grade curricula, and on \codesynth we compare uniform sampling with sequential order.

\paragraph{General web text.} \dclm \citep{li2024datacomplm} is English web text from Common Crawl, deduplicated and filtered down to its highest-quality pages by a classifier. We sample about one billion tokens uniformly from it.

\paragraph{Mathematical web text.} We build \megamathpp from mathematical web corpora (MegaMath) and arXiv papers \citep{zhou2025megamath,allal2025smollm2smolgoesbig,paster2023openwebmath,olmo20242olmo2furious}. We deduplicate them and filter them for quality (Appendix~\ref{app:megamathpp}), then select about one billion tokens.

\paragraph{Synthetic mathematics.} We construct \mathsynth (Section~\ref{sec:generating}) as a synthetic mathematics corpus designed around a progression from grades 1 through 7. For each grade, we define a rubric specifying the mathematical concepts and presentation appropriate to that level. Using \model{GPT-OSS-20B} \citep{openai2025gptoss120bgptoss20bmodel}, we rewrite problems from \dataset{OpenMathInstruct-2} \citep{toshniwal2024openmathinstruct2} and \dataset{NuminaMath-1.5} \citep{numina_math_datasets}, generating a new problem and worked solution for each grade. For the 1BT experiments, we sample an equal number of tokens from each grade. Appendix~\ref{app:synthetic-generation} details the rubrics, Appendix~\ref{app:grade-range} motivates the choice of grades 1 through 7, and Appendix~\ref{app:data} describes data selection for both training budgets.

\paragraph{Synthetic code.} We construct \codesynth as a synthetic code corpus designed around a progression through four parts of an introductory programming course (P1 through P4). For each part, we define a rubric specifying the programming concepts appropriate to that level. Using \model{DeepSeek-V4.1-Flash} \citep{deepseekai2026deepseekv41flash}, we rewrite functions from \dataset{OpenCodeInstruct} \citep{ahmad2025opencodeinstruct}, generating a new problem and worked solution for each part. We sample an equal number of tokens from each part. Appendix~\ref{app:code-synth} details the rubrics.

\paragraph{Evaluation.}
\label{sec:reporting}
We measure mathematical reasoning on \dataset{GSM8K} \citep{cobbe2021gsm8k} and \dataset{MATH-500} \citep{lightman2024let,hendrycksmath2021}. We sample eight answers per problem and report avg@8, the fraction of sampled answers that are correct, and pass@8, the fraction of problems with at least one correct answer. Both use a 1-shot prompt, and we score the first answer in each completion, with flexible answer extraction on \dataset{GSM8K} and with Math-Verify \citep{kydlicek_math_verify_2025} on \dataset{MATH-500}. For \dclm we also report 5-shot accuracy on \dataset{ARC-Easy} \citep{clark2018think} and \dataset{PIQA} \citep{bisk2020piqa}. For \codesynth, we measure code generation on \dataset{HumanEval+} and \dataset{MBPP+} \citep{liu2023evalplus}, and on \dataset{HumanEval Pro} and \dataset{MBPP Pro} \citep{yu2024humanevalpro}, sampling 20 answers per problem and reporting pass@20. Appendix~\ref{app:evaluation} gives the sampling and scoring settings.

Each run makes one pass over its data, and the tables score its final checkpoint. For a given seed every method starts from the same initialization, so we subtract Uniform's score from the method's score seed by seed and report the mean and standard deviation of these differences.

\section{Results}

\subsection{Score-Based Curricula Have Different Effects on General and Mathematical Web Text}
\label{sec:dclm-results}
\paragraph{General web text.}
\begin{table}[t]
\centering
\definecolor{g7gain}{HTML}{78BD8A}
\definecolor{g7loss}{HTML}{E58C85}
\caption{\textbf{Score-based curricula on web text at the 1BT budget.} Top: \dclm. Bottom: \megamathpp. \dataset{ARC-Easy} and \dataset{PIQA} report 5-shot accuracy; on \dclm, \dataset{GSM8K} and \dataset{MATH-500} report pass@8. ``+ inter.'' interleaves the groups over ten cycles; ``Comp.'' interleaves compression groups for the first half of training and then samples uniformly; ``PPL + linear'' makes one pass over the perplexity groups; PDPC is the perplexity-difference preference curriculum. Uniform shows absolute scores and other rows differences from Uniform (see Section~\ref{sec:reporting} for more details). Full scores appear in Tables~\ref{tab:dclm-rc-full} and~\ref{tab:coremath-full}.}
\label{tab:dclm-rc-delta}\label{tab:coremath-delta}
\vspace{5pt}
\scriptsize
\setlength{\tabcolsep}{0.5pt}
\renewcommand{\arraystretch}{1.3}
\begin{tabular*}{\linewidth}{@{\extracolsep{\fill}}ccccccccc@{}}
\toprule
Method & \multicolumn{4}{c}{\model{Qwen3-0.6B}} & \multicolumn{4}{c}{\model{Qwen3-1.7B}} \\
\midrule
\textbf{\dclm} & \dataset{ARC-Easy} & \dataset{PIQA} & \dataset{GSM8K} & \dataset{MATH-500} & \dataset{ARC-Easy} & \dataset{PIQA} & \dataset{GSM8K} & \dataset{MATH-500} \\
\cmidrule(lr){2-5}\cmidrule(lr){6-9}
Uniform & \(46.2\)\sd{0.4} & \(61.5\)\sd{0.7} & \(12.7\)\sd{0.7} & \(10.9\)\sd{0.5} & \(49.3\)\sd{0.5} & \(63.4\)\sd{0.5} & \(12.5\)\sd{0.8} & \(9.5\)\sd{0.7} \\
\midrule
\multicolumn{9}{c}{\textit{$\Delta$ mean (pp) $\pm$ paired SD}} \\
\addlinespace[2pt]
Length + inter. & \cellcolor{g7gain!22.4}\(+1.8\)\sd{0.8} & \cellcolor{g7gain!18.8}\(+1.5\)\sd{0.7} & \cellcolor{g7loss!18.6}\(-1.5\)\sd{1.5} & \cellcolor{g7loss!20.8}\(-1.7\)\sd{1.3} & \cellcolor{g7loss!5.6}\(-0.4\)\sd{0.4} & \cellcolor{g7gain!8.2}\(+0.7\)\sd{0.8} & \cellcolor{g7loss!9.8}\(-0.8\)\sd{0.9} & \cellcolor{g7loss!6.7}\(-0.5\)\sd{0.6} \\
Comp. & \cellcolor{g7gain!2.5}\(+0.2\)\sd{0.5} & \cellcolor{g7gain!5.9}\(+0.5\)\sd{1.0} & \cellcolor{g7loss!22.1}\(-1.8\)\sd{0.8} & \cellcolor{g7loss!12.5}\(-1.0\)\sd{0.5} & \cellcolor{g7loss!11.0}\(-0.9\)\sd{0.4} & \cellcolor{g7loss!3.2}\(-0.3\)\sd{0.9} & \cellcolor{g7loss!15.8}\(-1.3\)\sd{0.8} & \cellcolor{g7gain!15.8}\(+1.3\)\sd{1.7} \\
Comp. + inter. & \cellcolor{g7loss!41.9}\(-3.4\)\sd{0.7} & \cellcolor{g7gain!16.8}\(+1.3\)\sd{1.2} & \cellcolor{g7loss!72.0}\(-5.8\)\sd{1.6} & \cellcolor{g7loss!50.0}\(-4.0\)\sd{2.1} & \cellcolor{g7loss!86.5}\(-6.9\)\sd{0.9} & \cellcolor{g7loss!13.6}\(-1.1\)\sd{0.8} & \cellcolor{g7loss!97.3}\(-7.8\)\sd{0.9} & \cellcolor{g7loss!18.3}\(-1.5\)\sd{2.2} \\
PPL + linear & \cellcolor{g7loss!31.9}\(-2.6\)\sd{0.4} & \cellcolor{g7gain!7.9}\(+0.6\)\sd{0.3} & \cellcolor{g7loss!17.7}\(-1.4\)\sd{1.1} & \cellcolor{g7loss!25.0}\(-2.0\)\sd{1.4} & \cellcolor{g7loss!37.7}\(-3.0\)\sd{1.3} & \cellcolor{g7gain!7.9}\(+0.6\)\sd{0.9} & \cellcolor{g7loss!15.8}\(-1.3\)\sd{1.1} & \cellcolor{g7loss!12.5}\(-1.0\)\sd{1.9} \\
PDPC & \cellcolor{g7gain!14.7}\(+1.2\)\sd{1.7} & \cellcolor{g7gain!12.0}\(+1.0\)\sd{0.8} & \cellcolor{g7loss!9.5}\(-0.8\)\sd{0.3} & \cellcolor{g7loss!10.0}\(-0.8\)\sd{1.1} & \cellcolor{g7gain!9.1}\(+0.7\)\sd{1.1} & \cellcolor{g7gain!6.8}\(+0.5\)\sd{0.7} & \cellcolor{g7loss!13.0}\(-1.0\)\sd{0.7} & \cellcolor{g7gain!15.0}\(+1.2\)\sd{1.8} \\
\midrule
\multirow{2}{*}{\textbf{\megamathpp}} & \multicolumn{2}{c}{\dataset{GSM8K}} & \multicolumn{2}{c}{\dataset{MATH-500}} & \multicolumn{2}{c}{\dataset{GSM8K}} & \multicolumn{2}{c}{\dataset{MATH-500}} \\
\cmidrule(lr){2-3}\cmidrule(lr){4-5}\cmidrule(lr){6-7}\cmidrule(lr){8-9}
& avg@8 & pass@8 & avg@8 & pass@8 & avg@8 & pass@8 & avg@8 & pass@8 \\
\cmidrule(lr){2-5}\cmidrule(lr){6-9}
Uniform & \(1.7\)\sd{0.1} & \(11.9\)\sd{0.3} & \(2.2\)\sd{0.1} & \(12.5\)\sd{0.7} & \(2.0\)\sd{0.1} & \(13.0\)\sd{0.6} & \(2.6\)\sd{0.2} & \(14.3\)\sd{1.0} \\
\midrule
\multicolumn{9}{c}{\textit{$\Delta$ mean (pp) $\pm$ paired SD}} \\
\addlinespace[2pt]
Length + inter. & \cellcolor{g7gain!8.5}\(+0.7\)\sd{0.3} & \cellcolor{g7gain!39.2}\(+3.1\)\sd{0.9} & \cellcolor{g7gain!15.6}\(+1.2\)\sd{0.1} & \cellcolor{g7gain!64.2}\(+5.1\)\sd{1.4} & \cellcolor{g7gain!9.8}\(+0.8\)\sd{0.4} & \cellcolor{g7gain!43.0}\(+3.4\)\sd{1.4} & \cellcolor{g7gain!14.9}\(+1.2\)\sd{0.3} & \cellcolor{g7gain!55.0}\(+4.4\)\sd{2.0} \\
Comp. & \cellcolor{g7gain!2.1}\(+0.2\)\sd{0.2} & \cellcolor{g7gain!11.4}\(+0.9\)\sd{1.3} & \cellcolor{g7gain!8.4}\(+0.7\)\sd{0.3} & \cellcolor{g7gain!42.5}\(+3.4\)\sd{1.6} & \cellcolor{g7gain!5.1}\(+0.4\)\sd{0.2} & \cellcolor{g7gain!19.3}\(+1.5\)\sd{0.8} & \cellcolor{g7gain!11.1}\(+0.9\)\sd{0.6} & \cellcolor{g7gain!41.7}\(+3.3\)\sd{2.2} \\
Comp. + inter. & \cellcolor{g7gain!15.2}\(+1.2\)\sd{0.1} & \cellcolor{g7gain!65.7}\(+5.3\)\sd{0.1} & \cellcolor{g7gain!26.0}\(+2.1\)\sd{0.4} & \cellcolor{g7gain!90.8}\(+7.3\)\sd{0.5} & \cellcolor{g7gain!18.9}\(+1.5\)\sd{0.5} & \cellcolor{g7gain!74.6}\(+6.0\)\sd{2.8} & \cellcolor{g7gain!25.3}\(+2.0\)\sd{0.3} & \cellcolor{g7gain!74.2}\(+5.9\)\sd{0.4} \\
PPL + linear & \cellcolor{g7gain!0.5}\(0.0\)\sd{0.1} & \cellcolor{g7gain!1.6}\(+0.1\)\sd{0.2} & \cellcolor{g7gain!5.8}\(+0.5\)\sd{0.3} & \cellcolor{g7gain!35.0}\(+2.8\)\sd{0.7} & \cellcolor{g7gain!0.9}\(+0.1\)\sd{0.2} & \cellcolor{g7gain!8.5}\(+0.7\)\sd{1.6} & \cellcolor{g7gain!2.6}\(+0.2\)\sd{0.6} & \cellcolor{g7gain!7.5}\(+0.6\)\sd{2.9} \\
PDPC & \cellcolor{g7gain!0.7}\(+0.1\)\sd{0.1} & \cellcolor{g7gain!1.3}\(+0.1\)\sd{0.8} & \cellcolor{g7gain!0.7}\(+0.1\)\sd{0.2} & \cellcolor{g7gain!8.3}\(+0.7\)\sd{2.5} & \cellcolor{g7gain!0.4}\(0.0\)\sd{0.1} & \cellcolor{g7gain!3.5}\(+0.3\)\sd{0.4} & \cellcolor{g7gain!2.2}\(+0.2\)\sd{0.1} & \cellcolor{g7gain!15.8}\(+1.3\)\sd{0.2} \\
\bottomrule
\end{tabular*}
\end{table}

On \dclm, none of the score-based curricula consistently outperforms uniform sampling across the evaluated benchmarks (Table~\ref{tab:dclm-rc-delta}, top). Every curriculum reduces average \dataset{GSM8K} performance at both model sizes. In particular, compression-based interleaving produces the largest reductions on \dataset{GSM8K} and \dataset{ARC-Easy}. At 1.7B, it reduces \dataset{GSM8K} pass@8 by 7.8~pp and \dataset{ARC-Easy} accuracy by 6.9~pp relative to Uniform. Some methods improve \dataset{ARC-Easy} or \dataset{PIQA} accuracy, but these gains are below 2~pp and do not extend consistently across benchmarks and model sizes. We hypothesize that, because \dclm contains diverse web text, sorting it by length or compressibility may primarily separate document types rather than establish a useful progression in difficulty.

\paragraph{Mathematical web text.}
\label{sec:coremath-results}
On \megamathpp, length-based and compression-based curricula improve mean performance on both mathematical benchmarks at both model sizes (Table~\ref{tab:coremath-delta}, bottom). Compression-based interleaving gives the highest mean pass@8 on both tasks across model scales, with gains of 5.3 to 7.3~pp over Uniform. One possible explanation for this result is that within a mathematical corpus, document length and compressibility correlate more closely with difficulty than they do across general web text. That said, these experiments do not directly measure that relationship.

The effect of compression-based interleaving therefore depends on the training corpus in our experiments. At 0.6B and 1.7B, it improves \dataset{GSM8K} pass@8 by 5.3 and 6.0~pp on \megamathpp, respectively, but reduces it by 5.8 and 7.8~pp on \dclm. The direction of each effect is consistent across all three seeds. These results suggest that the same document score and scheduling algorithm can have different effects across corpora.

\subsection{Naive Order Improves Performance on Generated Curriculum}
\label{sec:synthetic-results}
We generated \mathsynth using grade-specific rubrics, which specify increasingly advanced mathematical content. Our hypothesis is that a model benefits from training data whose difficulty matches its current capabilities. We compare grade order with uniform sampling and reverse grade order. We also test whether lower-grade data helps more than additional grade-7 data, and examine how performance changes during training.

\paragraph{At 1BT, forward grade order outperforms uniform which outperforms reverse grade order.}
\begin{table}[t]
\centering
\definecolor{g7gain}{HTML}{78BD8A}
\definecolor{g7loss}{HTML}{E58C85}
\caption{\textbf{\mathsynth at the 1BT budget.} Arrows indicate curriculum direction. Grade rows use 95/5 mixing (95\% of each phase from the active grade, 5\% from the others) unless marked 100/0, and run sequentially unless marked ``+ inter.''. ``+ inter.'' interleaves the groups over ten cycles; ``Comp.'' interleaves compression groups for the first half of training and then samples uniformly; ``PPL + linear'' makes one pass over the perplexity groups; ``Rev. comp.'' reverses the compression order. Uniform shows absolute scores and other rows differences from Uniform (see Section~\ref{sec:reporting} for more details). Absolute scores appear in Table~\ref{tab:g7-1bt-full}.}
\label{tab:g7-1bt-delta}
\vspace{5pt}
\scriptsize
\setlength{\tabcolsep}{0.5pt}
\renewcommand{\arraystretch}{1.3}
\begin{tabular*}{\linewidth}{@{\extracolsep{\fill}}ccccccccc@{}}
\toprule
\multirow{3}{*}{Method} & \multicolumn{4}{c}{\model{Qwen3-0.6B}} & \multicolumn{4}{c}{\model{Qwen3-1.7B}} \\
\cmidrule(lr){2-5}\cmidrule(lr){6-9}
& \multicolumn{2}{c}{\dataset{GSM8K}} & \multicolumn{2}{c}{\dataset{MATH-500}} & \multicolumn{2}{c}{\dataset{GSM8K}} & \multicolumn{2}{c}{\dataset{MATH-500}} \\
\cmidrule(lr){2-3}\cmidrule(lr){4-5}\cmidrule(lr){6-7}\cmidrule(lr){8-9}
& avg@8 & pass@8 & avg@8 & pass@8 & avg@8 & pass@8 & avg@8 & pass@8 \\
\midrule
Uniform & \(4.1\)\sd{0.7} & \(20.3\)\sd{2.1} & \(3.7\)\sd{0.2} & \(17.5\)\sd{1.2} & \(4.5\)\sd{0.7} & \(22.3\)\sd{1.8} & \(3.9\)\sd{0.3} & \(17.7\)\sd{1.6} \\
\midrule
\multicolumn{9}{c}{\textit{$\Delta$ mean (pp) $\pm$ paired SD}} \\
\addlinespace[2pt]
Length + inter. & \cellcolor{g7gain!4.9}\(+0.4\)\sd{1.7} & \cellcolor{g7gain!18.0}\(+1.4\)\sd{4.6} & \cellcolor{g7loss!2.1}\(-0.2\)\sd{0.2} & \cellcolor{g7loss!6.7}\(-0.5\)\sd{1.8} & \cellcolor{g7gain!23.7}\(+1.9\)\sd{1.3} & \cellcolor{g7gain!43.9}\(+3.5\)\sd{3.4} & \cellcolor{g7gain!16.0}\(+1.3\)\sd{0.4} & \cellcolor{g7gain!38.3}\(+3.1\)\sd{2.5} \\
Comp. & \cellcolor{g7gain!12.6}\(+1.0\)\sd{0.7} & \cellcolor{g7gain!42.0}\(+3.4\)\sd{1.3} & \cellcolor{g7loss!2.8}\(-0.2\)\sd{0.7} & \cellcolor{g7loss!20.0}\(-1.6\)\sd{2.9} & \cellcolor{g7gain!7.5}\(+0.6\)\sd{2.0} & \cellcolor{g7gain!19.9}\(+1.6\)\sd{6.0} & \cellcolor{g7gain!3.9}\(+0.3\)\sd{1.9} & \cellcolor{g7gain!5.8}\(+0.5\)\sd{5.3} \\
Comp. + inter. & \cellcolor{g7loss!7.1}\(-0.6\)\sd{3.3} & \cellcolor{g7loss!56.2}\(-4.5\)\sd{9.6} & \cellcolor{g7gain!1.4}\(+0.1\)\sd{0.8} & \cellcolor{g7loss!10.0}\(-0.8\)\sd{2.6} & \cellcolor{g7gain!27.2}\(+2.2\)\sd{0.8} & \cellcolor{g7gain!35.1}\(+2.8\)\sd{2.4} & \cellcolor{g7gain!13.3}\(+1.1\)\sd{0.1} & \cellcolor{g7gain!43.3}\(+3.5\)\sd{0.8} \\
Rev. comp. + inter. & \cellcolor{g7gain!4.0}\(+0.3\)\sd{2.1} & \cellcolor{g7gain!4.7}\(+0.4\)\sd{6.0} & \cellcolor{g7loss!0.2}\(0.0\)\sd{1.3} & \cellcolor{g7loss!12.5}\(-1.0\)\sd{4.8} & \cellcolor{g7gain!35.5}\(+2.8\)\sd{2.1} & \cellcolor{g7gain!67.0}\(+5.4\)\sd{5.5} & \cellcolor{g7gain!18.1}\(+1.4\)\sd{1.0} & \cellcolor{g7gain!71.7}\(+5.7\)\sd{3.0} \\
PPL + linear & \cellcolor{g7gain!4.6}\(+0.4\)\sd{0.6} & \cellcolor{g7gain!16.1}\(+1.3\)\sd{2.0} & \cellcolor{g7gain!6.9}\(+0.5\)\sd{1.0} & \cellcolor{g7gain!15.0}\(+1.2\)\sd{3.1} & \cellcolor{g7loss!1.7}\(-0.1\)\sd{0.2} & \cellcolor{g7loss!3.2}\(-0.3\)\sd{1.0} & \cellcolor{g7gain!6.5}\(+0.5\)\sd{0.7} & \cellcolor{g7gain!19.2}\(+1.5\)\sd{3.4} \\
\midrule
G1$\to$G7 & \cellcolor{g7gain!22.7}\(+1.8\)\sd{1.6} & \cellcolor{g7gain!64.8}\(+5.2\)\sd{4.0} & \cellcolor{g7gain!10.4}\(+0.8\)\sd{0.8} & \cellcolor{g7gain!30.0}\(+2.4\)\sd{1.4} & \cellcolor{g7gain!32.9}\(+2.6\)\sd{0.7} & \cellcolor{g7gain!71.4}\(+5.7\)\sd{1.9} & \cellcolor{g7gain!34.7}\(+2.8\)\sd{0.3} & \cellcolor{g7gain!90.0}\(+7.2\)\sd{0.7} \\
G7$\to$G1 & \cellcolor{g7gain!3.2}\(+0.3\)\sd{1.1} & \cellcolor{g7gain!16.4}\(+1.3\)\sd{3.0} & \cellcolor{g7loss!10.5}\(-0.8\)\sd{0.5} & \cellcolor{g7loss!38.3}\(-3.1\)\sd{1.6} & \cellcolor{g7gain!10.1}\(+0.8\)\sd{0.2} & \cellcolor{g7gain!23.7}\(+1.9\)\sd{0.7} & \cellcolor{g7loss!9.7}\(-0.8\)\sd{0.8} & \cellcolor{g7loss!31.7}\(-2.5\)\sd{2.7} \\
G1$\to$G7 + inter. & \cellcolor{g7gain!15.9}\(+1.3\)\sd{1.8} & \cellcolor{g7gain!35.7}\(+2.9\)\sd{5.3} & \(0.0\)\sd{1.2} & \cellcolor{g7loss!7.5}\(-0.6\)\sd{3.5} & \cellcolor{g7gain!46.1}\(+3.7\)\sd{1.5} & \cellcolor{g7gain!89.7}\(+7.2\)\sd{3.6} & \cellcolor{g7gain!26.4}\(+2.1\)\sd{1.5} & \cellcolor{g7gain!88.3}\(+7.1\)\sd{3.3} \\
G7$\to$G1 + inter. & \cellcolor{g7gain!6.1}\(+0.5\)\sd{2.2} & \cellcolor{g7gain!11.7}\(+0.9\)\sd{6.3} & \cellcolor{g7gain!4.9}\(+0.4\)\sd{0.3} & \cellcolor{g7gain!9.2}\(+0.7\)\sd{2.9} & \cellcolor{g7gain!5.6}\(+0.5\)\sd{0.6} & \cellcolor{g7gain!9.2}\(+0.7\)\sd{1.1} & \cellcolor{g7gain!12.4}\(+1.0\)\sd{0.3} & \cellcolor{g7gain!33.3}\(+2.7\)\sd{2.3} \\
\midrule
G1$\to$G7 (100/0) & \cellcolor{g7gain!26.3}\(+2.1\)\sd{0.9} & \cellcolor{g7gain!66.7}\(+5.3\)\sd{2.6} & \cellcolor{g7gain!29.1}\(+2.3\)\sd{0.6} & \cellcolor{g7gain!90.0}\(+7.2\)\sd{2.0} & \cellcolor{g7gain!38.3}\(+3.1\)\sd{1.9} & \cellcolor{g7gain!74.2}\(+5.9\)\sd{4.6} & \cellcolor{g7gain!28.1}\(+2.3\)\sd{1.4} & \cellcolor{g7gain!80.8}\(+6.5\)\sd{4.0} \\
G7$\to$G1 (100/0) & \cellcolor{g7loss!5.0}\(-0.4\)\sd{1.0} & \cellcolor{g7loss!23.1}\(-1.8\)\sd{4.0} & \cellcolor{g7loss!14.6}\(-1.2\)\sd{0.5} & \cellcolor{g7loss!59.2}\(-4.7\)\sd{1.7} & \cellcolor{g7loss!11.5}\(-0.9\)\sd{0.5} & \cellcolor{g7loss!49.9}\(-4.0\)\sd{2.2} & \cellcolor{g7loss!14.0}\(-1.1\)\sd{0.9} & \cellcolor{g7loss!47.5}\(-3.8\)\sd{3.5} \\
G1$\to$G7 + inter. (100/0) & \cellcolor{g7gain!9.8}\(+0.8\)\sd{0.6} & \cellcolor{g7gain!27.5}\(+2.2\)\sd{1.8} & \cellcolor{g7gain!10.6}\(+0.9\)\sd{1.1} & \cellcolor{g7gain!17.5}\(+1.4\)\sd{3.7} & \cellcolor{g7gain!5.0}\(+0.4\)\sd{1.5} & \cellcolor{g7gain!3.2}\(+0.3\)\sd{2.9} & \cellcolor{g7gain!12.6}\(+1.0\)\sd{0.9} & \cellcolor{g7gain!35.0}\(+2.8\)\sd{1.9} \\
G7$\to$G1 + inter. (100/0) & \cellcolor{g7gain!18.8}\(+1.5\)\sd{0.6} & \cellcolor{g7gain!48.6}\(+3.9\)\sd{1.7} & \cellcolor{g7gain!6.4}\(+0.5\)\sd{0.8} & \cellcolor{g7gain!0.8}\(+0.1\)\sd{3.5} & \cellcolor{g7gain!20.7}\(+1.7\)\sd{1.1} & \cellcolor{g7gain!51.8}\(+4.1\)\sd{2.9} & \cellcolor{g7gain!11.7}\(+0.9\)\sd{0.6} & \cellcolor{g7gain!40.0}\(+3.2\)\sd{2.3} \\
\bottomrule
\end{tabular*}
\end{table}

Sequential G1$\to$G7 improves mean pass@8 over Uniform on both tasks at both model sizes (Table~\ref{tab:g7-1bt-delta}). At 0.6B and 1.7B, respectively, the gains are 5.2 and 5.7~pp on \dataset{GSM8K}, and 2.4 and 7.2~pp on \dataset{MATH-500}. G7$\to$G1 uses the same documents, groups, and phase lengths, but reverses their order. It reduces mean \dataset{MATH-500} pass@8 relative to Uniform by 3.1 and 2.5~pp, and scores about 4~pp below G1$\to$G7 on \dataset{GSM8K} for every seed. Both directions group documents by grade, so these results suggest that the gain depends on the order of the groups.

\label{sec:mixing}Forward order also outperforms reverse order without the 5\% background mixing. With 100/0 phases, sequential G1$\to$G7 improves mean pass@8 over Uniform by 5.3 to 7.2~pp across the two tasks and model sizes, whereas sequential G7$\to$G1 reduces it by 1.8 to 4.7~pp. The effect of direction is less consistent when grades are interleaved over ten cycles: interleaved G7$\to$G1 has higher mean pass@8 than Uniform on both tasks at both sizes. This suggests that the effect of direction depends on how long the model trains on each grade before moving to the next. We use 95/5 mixing for the remaining experiments.

Ordering by compression ratio does not show the same advantage for forward order on \mathsynth. At 1.7B, compression-based interleaving improves mean \dataset{GSM8K} and \dataset{MATH-500} pass@8 by 2.8 and 3.5~pp, respectively, while reversing the compression order gives larger mean gains of 5.4 and 5.7~pp. At 0.6B, neither direction consistently improves mean performance on both tasks. These results suggest that compression order does not provide the same progression as the grade-specific rubrics in this setting.

\paragraph{Lower-grade data adds to training only on grade 7.}
At 0.6B and a 1BT budget, training only on grade-7 data gives a similar mean \dataset{MATH-500} gain to sequential G1$\to$G7: 2.7 versus 2.4~pp over Uniform (Table~\ref{tab:g7-only}). On \dataset{GSM8K}, however, grade-7-only training scores 1.1~pp below Uniform on average, whereas G1$\to$G7 gains 5.2~pp. This suggests that lower-grade data contributes to the \dataset{GSM8K} gain.
\begin{table}[t]
\begin{minipage}[t]{0.485\linewidth}\renewenvironment{table}[1][]{}{}\begin{table}[t]
\centering
\definecolor{gsevengain}{HTML}{78BD8A}
\definecolor{gsevenloss}{HTML}{E58C85}
\caption{\textbf{Grade 7 alone at 1BT.} \model{Qwen3-0.6B}. Grade 7 only trains on grade-7 \mathsynth data alone. The other rows use grades 1--7 with 95/5 mixing. Rows below Uniform are differences from it. Full scores appear in Table~\ref{tab:g7-only-full}.}
\label{tab:g7-only}
\vspace{5pt}
\scriptsize
\setlength{\tabcolsep}{0.5pt}
\renewcommand{\arraystretch}{1.3}
\begin{tabular*}{\linewidth}{@{\extracolsep{\fill}}ccccc@{}}
\toprule
\multirow{3}{*}{Method} & \multicolumn{2}{c}{\dataset{GSM8K}} & \multicolumn{2}{c}{\dataset{MATH-500}} \\
\cmidrule(lr){2-3}\cmidrule(lr){4-5}
& avg@8 & pass@8 & avg@8 & pass@8 \\
\midrule
Uniform & \(4.1\)\sd{0.7} & \(20.3\)\sd{2.1} & \(3.7\)\sd{0.2} & \(17.5\)\sd{1.2} \\
\midrule
\multicolumn{5}{c}{\textit{$\Delta$ mean (pp) $\pm$ paired SD}} \\
\addlinespace[2pt]
G1$\to$G7 & \cellcolor{gsevengain!22.7}\(+1.8\)\sd{1.6} & \cellcolor{gsevengain!64.8}\(+5.2\)\sd{4.0} & \cellcolor{gsevengain!10.4}\(+0.8\)\sd{0.8} & \cellcolor{gsevengain!30.0}\(+2.4\)\sd{1.4} \\
G1$\to$G7 + inter. & \cellcolor{gsevengain!15.9}\(+1.3\)\sd{1.8} & \cellcolor{gsevengain!35.7}\(+2.9\)\sd{5.3} & \cellcolor{gsevengain!0.0}\(0.0\)\sd{1.2} & \cellcolor{gsevenloss!7.5}\(-0.6\)\sd{3.5} \\
\midrule
Grade 7 only & \cellcolor{gsevenloss!3.9}\(-0.3\)\sd{1.6} & \cellcolor{gsevenloss!13.3}\(-1.1\)\sd{4.4} & \cellcolor{gsevengain!16.2}\(+1.3\)\sd{0.4} & \cellcolor{gsevengain!34.2}\(+2.7\)\sd{1.1} \\
\bottomrule
\end{tabular*}
\end{table}
\end{minipage}\hfill
\begin{minipage}[t]{0.485\linewidth}\renewenvironment{table}[1][]{}{}\begin{table}[t]
\centering
\definecolor{gsevengain}{HTML}{78BD8A}
\definecolor{gsevenloss}{HTML}{E58C85}
\caption{\textbf{Three ways to spend 2BT.} \model{Qwen3-0.6B}, three seeds. G1$\to$G6, then G7 is 1BT of grades 1--6 in order, then 1BT of grade 7 (each 95/5). Grade 7, seen twice is 1BT of grade-7 data for two epochs. Rows below the first are differences from it. Full scores appear in Table~\ref{tab:g7-2bt-full}.}
\label{tab:g7-2bt}
\vspace{5pt}
\scriptsize
\setlength{\tabcolsep}{0.5pt}
\renewcommand{\arraystretch}{1.3}
\begin{tabular*}{\linewidth}{@{\extracolsep{\fill}}ccccc@{}}
\toprule
\multirow{3}{*}{Method} & \multicolumn{2}{c}{\dataset{GSM8K}} & \multicolumn{2}{c}{\dataset{MATH-500}} \\
\cmidrule(lr){2-3}\cmidrule(lr){4-5}
& avg@8 & pass@8 & avg@8 & pass@8 \\
\midrule
2BT distinct grade 7 & \(8.6\)\sd{1.2} & \(32.5\)\sd{2.5} & \(9.7\)\sd{0.7} & \(31.9\)\sd{1.4} \\
\midrule
\multicolumn{5}{c}{\textit{$\Delta$ mean (pp) $\pm$ paired SD}} \\
\addlinespace[2pt]
G1$\to$G6, then G7 & \cellcolor{gsevengain!21.5}\(+1.7\)\sd{1.6} & \cellcolor{gsevengain!41.7}\(+3.3\)\sd{1.6} & \cellcolor{gsevenloss!1.5}\(-0.1\)\sd{0.1} & \cellcolor{gsevengain!2.5}\(+0.2\)\sd{2.2} \\
Grade 7, seen twice & \cellcolor{gsevenloss!6.8}\(-0.5\)\sd{1.9} & \cellcolor{gsevenloss!21.8}\(-1.7\)\sd{4.5} & \cellcolor{gsevenloss!16.9}\(-1.4\)\sd{0.6} & \cellcolor{gsevenloss!32.5}\(-2.6\)\sd{1.6} \\
\bottomrule
\end{tabular*}
\end{table}
\end{minipage}
\end{table}

We also compare three ways to use a 2BT budget at 0.6B (Table~\ref{tab:g7-2bt}): 2BT of distinct grade-7 data, 1BT of grade-7 data repeated twice, and 1BT of G1$\to$G6 followed by 1BT of grade 7. Compared with 2BT of distinct grade-7 data, the progression improves mean \dataset{GSM8K} pass@8 by 3.3~pp and gives a similar mean \dataset{MATH-500} score, with a difference of 0.2~pp. Repeating grade-7 data gives the lowest mean scores on both tasks. Together, these comparisons suggest that progressing through lower grades can improve \dataset{GSM8K} performance even when the alternative is additional distinct grade-7 data.

\paragraph{Gains transfer even when scaled up to 10BT.}
\begin{table}[t]
\centering
\definecolor{g7gain}{HTML}{78BD8A}
\definecolor{g7loss}{HTML}{E58C85}
\caption{\textbf{\mathsynth at the 10BT budget.} Both model sizes, after 8B tokens and at the end of training (10B). Grade schedules use 95/5 mixing; ``+ inter.'' interleaves over ten cycles. Uniform ending follows G1$\to$G7 for the first 8B tokens and samples uniformly for the last 2B (Section~\ref{sec:uniform-ending}). Uniform shows absolute scores and other rows differences from Uniform at the same point in training (see Section~\ref{sec:reporting} for more details). At 1.7B, Uniform and G1$\to$G7 use six seeds; all other cells use seeds 0--2. Scores for every seed appear in Tables~\ref{tab:g7-10bt-full} and~\ref{tab:g7-checkpoints-qwen06b-gsm8k}--\ref{tab:g7-checkpoints-qwen17b-math-500}.}
\label{tab:g7-10bt-delta}
\vspace{5pt}
\scriptsize
\setlength{\tabcolsep}{0.5pt}
\renewcommand{\arraystretch}{1.3}
\begin{tabular*}{\linewidth}{@{\extracolsep{\fill}}cccccccccc@{}}
\toprule
\multirow{3}{*}{Method} & \multirow{3}{*}{Tokens} & \multicolumn{4}{c}{\model{Qwen3-0.6B}} & \multicolumn{4}{c}{\model{Qwen3-1.7B}} \\
\cmidrule(lr){3-6}\cmidrule(lr){7-10}
& & \multicolumn{2}{c}{\dataset{GSM8K}} & \multicolumn{2}{c}{\dataset{MATH-500}} & \multicolumn{2}{c}{\dataset{GSM8K}} & \multicolumn{2}{c}{\dataset{MATH-500}} \\
\cmidrule(lr){3-4}\cmidrule(lr){5-6}\cmidrule(lr){7-8}\cmidrule(lr){9-10}
& & avg@8 & pass@8 & avg@8 & pass@8 & avg@8 & pass@8 & avg@8 & pass@8 \\
\midrule
\multirow{2}{*}{Uniform} & 8B & \(8.1\)\sd{2.4} & \(30.8\)\sd{5.6} & \(6.2\)\sd{1.9} & \(23.1\)\sd{4.5} & \(11.2\)\sd{3.5} & \(35.9\)\sd{5.0} & \(9.0\)\sd{0.8} & \(28.6\)\sd{1.5} \\
 & 10B & \(21.6\)\sd{1.2} & \(51.9\)\sd{1.6} & \(16.7\)\sd{1.4} & \(42.4\)\sd{3.0} & \(29.2\)\sd{1.6} & \(59.8\)\sd{1.3} & \(21.8\)\sd{1.0} & \(47.5\)\sd{1.9} \\
\midrule
\multicolumn{10}{c}{\textit{$\Delta$ mean (pp) $\pm$ paired SD}} \\
\addlinespace[2pt]
\multirow{2}{*}{Comp. + inter.} & 8B & \cellcolor{g7gain!48.0}\(+3.8\)\sd{3.5} & \cellcolor{g7gain!100.0}\(+8.1\)\sd{8.5} & \cellcolor{g7gain!34.8}\(+2.8\)\sd{3.0} & \cellcolor{g7gain!72.5}\(+5.8\)\sd{5.7} & \cellcolor{g7gain!40.8}\(+3.3\)\sd{1.2} & \cellcolor{g7gain!79.6}\(+6.4\)\sd{1.4} & \cellcolor{g7gain!12.0}\(+1.0\)\sd{0.9} & \cellcolor{g7gain!42.5}\(+3.4\)\sd{3.1} \\
 & 10B & \cellcolor{g7gain!65.5}\(+5.2\)\sd{2.3} & \cellcolor{g7gain!72.7}\(+5.8\)\sd{2.7} & \cellcolor{g7gain!22.6}\(+1.8\)\sd{3.0} & \cellcolor{g7gain!15.0}\(+1.2\)\sd{3.3} & \cellcolor{g7gain!13.2}\(+1.1\)\sd{4.6} & \cellcolor{g7gain!43.6}\(+3.5\)\sd{3.0} & \cellcolor{g7gain!9.0}\(+0.7\)\sd{0.4} & \cellcolor{g7gain!34.2}\(+2.7\)\sd{1.1} \\
\midrule
\multirow{2}{*}{G1$\to$G7} & 8B & \cellcolor{g7gain!32.5}\(+2.6\)\sd{4.8} & \cellcolor{g7gain!52.1}\(+4.2\)\sd{9.9} & \cellcolor{g7gain!46.1}\(+3.7\)\sd{2.3} & \cellcolor{g7gain!90.0}\(+7.2\)\sd{4.5} & \cellcolor{g7gain!31.6}\(+2.5\)\sd{4.0} & \cellcolor{g7gain!48.8}\(+3.9\)\sd{5.8} & \cellcolor{g7gain!33.2}\(+2.7\)\sd{0.8} & \cellcolor{g7gain!50.0}\(+4.0\)\sd{1.8} \\
 & 10B & \cellcolor{g7gain!5.6}\(+0.4\)\sd{5.1} & \cellcolor{g7gain!36.3}\(+2.9\)\sd{2.3} & \cellcolor{g7gain!39.3}\(+3.1\)\sd{1.9} & \cellcolor{g7gain!75.0}\(+6.0\)\sd{2.9} & \cellcolor{g7gain!28.2}\(+2.3\)\sd{1.9} & \cellcolor{g7gain!43.9}\(+3.5\)\sd{1.6} & \cellcolor{g7gain!40.3}\(+3.2\)\sd{1.1} & \cellcolor{g7gain!63.3}\(+5.1\)\sd{2.4} \\
\addlinespace[3pt]
\multirow{2}{*}{G1$\to$G7 + inter.} & 8B & \cellcolor{g7gain!40.5}\(+3.2\)\sd{2.3} & \cellcolor{g7gain!59.4}\(+4.8\)\sd{5.9} & \cellcolor{g7gain!27.0}\(+2.2\)\sd{2.9} & \cellcolor{g7gain!85.0}\(+6.8\)\sd{6.2} & \cellcolor{g7gain!23.1}\(+1.8\)\sd{2.3} & \cellcolor{g7gain!36.6}\(+2.9\)\sd{2.6} & \cellcolor{g7gain!36.1}\(+2.9\)\sd{0.7} & \cellcolor{g7gain!85.0}\(+6.8\)\sd{0.9} \\
 & 10B & \cellcolor{g7gain!50.5}\(+4.0\)\sd{2.4} & \cellcolor{g7gain!54.3}\(+4.3\)\sd{1.3} & \cellcolor{g7gain!27.9}\(+2.2\)\sd{2.8} & \cellcolor{g7gain!25.0}\(+2.0\)\sd{4.6} & \cellcolor{g7gain!35.7}\(+2.9\)\sd{4.3} & \cellcolor{g7gain!51.5}\(+4.1\)\sd{3.3} & \cellcolor{g7gain!34.0}\(+2.7\)\sd{1.1} & \cellcolor{g7gain!49.2}\(+3.9\)\sd{0.7} \\
\midrule
\multirow{2}{*}{Uniform ending} & 8B & \cellcolor{g7gain!62.1}\(+5.0\)\sd{3.0} & \cellcolor{g7gain!100.0}\(+8.1\)\sd{6.8} & \cellcolor{g7gain!57.7}\(+4.6\)\sd{3.3} & \cellcolor{g7gain!100.0}\(+11.3\)\sd{4.5} & \cellcolor{g7gain!49.5}\(+4.0\)\sd{2.4} & \cellcolor{g7gain!70.4}\(+5.6\)\sd{5.3} & \cellcolor{g7gain!47.1}\(+3.8\)\sd{1.4} & \cellcolor{g7gain!100.0}\(+8.1\)\sd{2.7} \\
 & 10B & \cellcolor{g7gain!53.9}\(+4.3\)\sd{0.8} & \cellcolor{g7gain!60.3}\(+4.8\)\sd{0.5} & \cellcolor{g7gain!30.8}\(+2.5\)\sd{1.1} & \cellcolor{g7gain!21.7}\(+1.7\)\sd{3.5} & \cellcolor{g7gain!53.0}\(+4.2\)\sd{1.5} & \cellcolor{g7gain!46.1}\(+3.7\)\sd{0.9} & \cellcolor{g7gain!35.0}\(+2.8\)\sd{1.4} & \cellcolor{g7gain!45.8}\(+3.7\)\sd{3.1} \\
\bottomrule
\end{tabular*}
\end{table}

\citet{wu2020curricula} found curriculum benefits mainly in short training runs or settings with noisy labels. To test whether the gains in our 1BT experiments persist with more training, we increase the budget to 10BT (Table~\ref{tab:g7-10bt-delta}). At 0.6B, sequential G1$\to$G7 improves mean pass@8 over Uniform by 6.0~pp on \dataset{MATH-500} and 2.9~pp on \dataset{GSM8K}. At 1.7B, it outperforms Uniform on both tasks in all six seeds, with mean gains of 5.1~pp on \dataset{MATH-500} and 3.5~pp on \dataset{GSM8K} (Figure~\ref{fig:grade1-to7-training-curves}). Mean \dataset{MATH-500} performance also improves at each evaluated difficulty level (Table~\ref{tab:math500-levels}).

The benefit appears late in sequential training (Figure~\ref{fig:grade1-to7-training-curves}, right). At 1.7B, G1$\to$G7 has lower mean \dataset{MATH-500} pass@8 than Uniform at 2B, 4B, and 6B tokens: 14.6\% versus 20.6\% at 2B, and 24.9\% versus 28.7\% at 6B. It is 4.0~pp ahead at 8B and 5.1~pp ahead at 10B. The 0.6B model follows a similar pattern (Tables~\ref{tab:g7-checkpoints-qwen06b-gsm8k}--\ref{tab:g7-checkpoints-qwen17b-math-500}). One possible explanation for this pattern is that sequential training delays exposure to advanced material: the model sees little data above grade 4 for more than half of training, whereas Uniform includes grade-7 problems from the start. Interleaved G1$\to$G7 has higher mean performance than Uniform at every evaluated checkpoint at both sizes, but gives smaller final \dataset{MATH-500} gains of 2.0 and 3.9~pp at 0.6B and 1.7B, respectively.

Which schedule performs best also depends on the benchmark. At 10BT, every evaluated schedule improves mean \dataset{GSM8K} pass@8 over Uniform, and compression-based interleaving gives the largest mean gain at 0.6B. The advantage of sequential grade order is more pronounced on \dataset{MATH-500}: compression-based interleaving gains 1.2 and 2.7~pp at 0.6B and 1.7B, respectively, while sequential G1$\to$G7 gains 6.0 and 5.1~pp.

\paragraph{A uniform ending retains the benefit of grade order.}
\label{sec:uniform-ending}
Sequential G1$\to$G7 ends with a phase focused on grade 7, so its final performance may partly depend on the data it sees last. To test this, we reserve an equal share of every grade, run G1$\to$G7 for the first 80\% of training, and use the reserved uniform mixture for the last 20\% (Appendix~\ref{app:10bt}). This is the Uniform ending row of Table~\ref{tab:g7-10bt-delta}.

With a uniform ending, the mean \dataset{GSM8K} gains over Uniform are 4.8 and 3.7~pp at 0.6B and 1.7B, compared with 2.9~pp for sequential G1$\to$G7 at both sizes on the same three seeds. Thus, ending on grade 7 is not necessary for the observed \dataset{GSM8K} gain. On \dataset{MATH-500}, the mean gain decreases from 6.7 to 3.7~pp at 1.7B on the three shared seeds, retaining about half of the improvement after 2BT of uniform training. At 0.6B, it decreases from 6.0 to 1.7~pp, and the remaining gain is small relative to variation across seeds. These results suggest that the final grade-7 phase contributes to the \dataset{MATH-500} advantage, while some benefit of the earlier progression remains at 1.7B. The control also shortens the grade-ordered phases, so the reduction cannot be attributed to recency alone.

\subsection{Grade Order Improves Performance in a Web-Text and Synthetic Mathematics Mixed Corpus}
\label{sec:dclm-mix}
Prior work reports particularly large benefits from rewriting mathematics and code \citep{roberts2026rewriting}. To test grade order when generated mathematics is only part of the training corpus, we train on equal parts \mathsynth and \dclm at a 1BT budget. We distribute \dclm documents uniformly over training and change only the order of the mathematical half (Table~\ref{tab:dclm-mix}). Sequential G1$\to$G7 improves mean \dataset{MATH-500} pass@8 over uniform sampling of the mixture by 2.9~pp at 0.6B and 5.2~pp at 1.7B. Mean gains are smaller on \dataset{GSM8K} (1.8 and 0.6~pp), and range from 0.0 to 1.3~pp on \dataset{ARC-Easy} and \dataset{PIQA}. At 1.7B, the \dataset{MATH-500} improvement is 5.2~pp, compared with 7.2~pp when the full 1BT corpus is \mathsynth. Thus, grade order still improves \dataset{MATH-500} performance in this 50/50 mixture, despite using half as many mathematical tokens.

\subsection{Sequential Order Also Improves Performance on \texorpdfstring{\codesynth}{Code-Synth}}
\label{sec:code-results}
\begin{table}[t]
\centering
\definecolor{codegain}{HTML}{78BD8A}
\definecolor{codeloss}{HTML}{E58C85}
\caption{\textbf{\codesynth at the 0.72BT budget.} All columns report pass@20. Both sequential schedules present the four parts in order; the first uses 80/20 mixing, and the second uses 95/5 mixing with a linear transition between consecutive parts. Uniform shows absolute scores and other rows differences from Uniform (see Section~\ref{sec:reporting} for more details). Scores for every seed appear in Table~\ref{tab:code-synth-full}.}
\label{tab:code-synth}
\vspace{5pt}
\scriptsize
\setlength{\tabcolsep}{0.5pt}
\renewcommand{\arraystretch}{1.3}
\begin{tabular*}{\linewidth}{@{\extracolsep{\fill}}ccccccccc@{}}
\toprule
\multirow{2}{*}{Method} & \multicolumn{4}{c}{\model{Qwen3-0.6B}} & \multicolumn{4}{c}{\model{Qwen3-1.7B}} \\
\cmidrule(lr){2-5}\cmidrule(lr){6-9}
& \dataset{HumanEval+} & \dataset{MBPP+} & \dataset{HumanEval Pro} & \dataset{MBPP Pro} & \dataset{HumanEval+} & \dataset{MBPP+} & \dataset{HumanEval Pro} & \dataset{MBPP Pro} \\
\midrule
Uniform & \(26.4\)\sd{1.9} & \(32.8\)\sd{1.6} & \(9.9\)\sd{1.2} & \(13.7\)\sd{1.4} & \(28.3\)\sd{1.3} & \(34.3\)\sd{2.4} & \(14.1\)\sd{2.6} & \(15.4\)\sd{0.3} \\
\midrule
\multicolumn{9}{c}{\textit{$\Delta$ mean (pp) $\pm$ paired SD}} \\
\addlinespace[2pt]
P1$\to$P4 (80/20) & \cellcolor{codeloss!20.0}\(-1.6\)\sd{2.5} & \cellcolor{codegain!27.5}\(+2.2\)\sd{0.3} & \cellcolor{codegain!46.2}\(+3.7\)\sd{1.2} & \cellcolor{codegain!41.2}\(+3.3\)\sd{4.5} & \cellcolor{codegain!25.0}\(+2.0\)\sd{0.4} & \cellcolor{codegain!25.0}\(+2.0\)\sd{2.4} & \cellcolor{codegain!7.5}\(+0.6\)\sd{3.2} & \cellcolor{codegain!68.8}\(+5.5\)\sd{0.9} \\
P1$\to$P4, linear (95/5) & \cellcolor{codeloss!25.0}\(-2.0\)\sd{0.4} & \cellcolor{codegain!31.2}\(+2.5\)\sd{2.5} & \cellcolor{codegain!48.8}\(+3.9\)\sd{1.9} & \cellcolor{codegain!61.3}\(+4.9\)\sd{1.2} & \cellcolor{codegain!35.0}\(+2.8\)\sd{0.9} & \cellcolor{codegain!32.5}\(+2.6\)\sd{3.0} & \cellcolor{codegain!26.2}\(+2.1\)\sd{3.2} & \cellcolor{codegain!52.5}\(+4.2\)\sd{0.5} \\
\bottomrule
\end{tabular*}
\end{table}

To test whether the benefit of sequential order extends beyond mathematics, we train on \codesynth at a 0.72BT budget, presenting its four parts either uniformly or in sequential order, P1$\to$P4. We test two sequential schedules: one with 80/20 mixing, and one with 95/5 mixing and a linear transition between consecutive parts (Appendix~\ref{app:code-schedules}). Both improve mean pass@20 over Uniform on most benchmarks at both model sizes (Table~\ref{tab:code-synth}). The gains are largest on \dataset{HumanEval Pro} and \dataset{MBPP Pro}, where the model must use a function it has written to solve a harder problem. Thus, the benefit of generating data along a progression and training on it in sequential order is not specific to mathematics.

\section{Discussion and Conclusion}
Our results suggest that document scores do not always provide a useful curriculum order. On \mathsynth, we can compare these scores with the grades used during generation. Length, compression ratio, perplexity, and PDPC do not reliably recover the grade progression (Appendix~\ref{app:grade-scores}). Length is most closely related to grade, while perplexity shows little relationship. One possible explanation for the different results on \dclm and \megamathpp is that the same score reflects different properties of each corpus. The score distributions alone do not tell us whether an order will improve training.

This suggests that curriculum learning depends on how the data is organized as well as how it is scheduled. Since \citet{bengio2009curriculum}, much work has focused on scores and schedules for existing corpora. Generative curriculum learning instead specifies a progression and generates data for each stage. In our experiments, sequential grade order improves average performance over uniform sampling of the same data at both 1BT and 10BT, across both model sizes. At 1BT, reversing the sequential order reduces \dataset{MATH-500} performance below Uniform. These comparisons suggest that the specified progression provides a useful training order.

The results also suggest a role for synthetic data beyond improving quality \citep{maini-etal-2024-rephrasing,su-etal-2025-nemotron}: controlling the level of the training material. At 0.6B and a 2BT budget, using 1BT of grades 1--6 followed by 1BT of grade 7 gives a similar mean \dataset{MATH-500} score to 2BT of distinct grade-7 data, and improves \dataset{GSM8K} by 3.3~pp. This suggests that generating material leading up to the target level can be useful, even when more data at the target level is available.

Our approach uses a fixed schedule to approximate the idea of matching data to the learner's ability. RL curricula evaluate the learner to decide what it sees next \citep{gao2026prompt,zhang2025clpo,jiang2021prioritized}. We instead use training progress to determine the active grade, with equal phase lengths fixed before training. The gains at 10BT motivate testing more flexible schedules. Offline estimates of learning progress could help set phase lengths, and occasional model evaluations could guide which data to generate next.

As synthetic data becomes a larger part of pretraining, its generation offers an opportunity to design both content and order. School mathematics and introductory programming provide two examples. Other subjects with established teaching progressions are natural settings to test the same approach: specify the stages, generate data for each, and evaluate whether their order improves learning.

\section{Limitations}
\label{sec:limitations}
We tested two progressions, school mathematics and introductory programming, on models up to 1.7B parameters in size and 10B training tokens. Curriculum effects vary across models \citep{jia2026curriculum}, so the approach needs testing on larger models and other domains. We also use fixed schedules, and how best to schedule a given progression, including dynamic curricula that adapt during training, remains an open problem.

\section*{Acknowledgments}
We would like to thank Arya Gupta for help with writing and exposition. We would also like to thank the entire DatologyAI team.

\bibliography{iclr2027_conference}
\bibliographystyle{colm2026_conference}

\appendix
\clearpage

    \section{\texorpdfstring{\mathsynth}{Math-Synth} Construction}
\label{app:synthetic-generation}
    We build \mathsynth by generating new problems and solutions from existing math examples, with a target grade specified in the prompt. The grade is part of generation; we do not assign grades to an existing set of examples afterward.
    \subsection{Source Corpora}

    We draw seed examples from two math corpora, \dataset{OpenMathInstruct-2} and \dataset{NuminaMath-1.5} \citep{numina_math_datasets}. They differ in what the generator sees.
    \paragraph{\dataset{OpenMathInstruct-2}.}
    We use the question-only \dataset{MATH} subset of \dataset{OpenMathInstruct-2}, released as \verb|ai2-adapt-dev/openmath-2-math| with 11,402,286 rows. For each example, we keep the first user turn. Each seed is stored as
    \begin{quote}
    \small
    \texttt{Question: <question>}
    \end{quote}
    The generator receives the source question but not its reference answer or solution. For example, a row may contain

    \begin{quote}
    \small
    \texttt{Question: Find the sum of all three-digit positive integers whose cubes end}\
    \texttt{with the digits 125.}
    \end{quote}
    \paragraph{\dataset{NuminaMath-1.5}.}
    \dataset{NuminaMath-1.5} contains 863,787 rows. For this corpus, we use the full \verb|text| field as the seed. It contains a math problem followed by its reference solution, so the generator sees both.

    Here is an example row from NuminaMath-1.5:

    \begin{quote}
    \small
    \texttt{Question: Solve for \(x\) if \(16^x \cdot 16^x \cdot 16^x \cdot 16^x = 256^{10}\).}\\[0.5em]
    \texttt{The equation \(16^x \cdot 16^x \cdot 16^x \cdot 16^x = 256^{10}\) simplifies to}\\
    \texttt{\(16^{4x} = 256^{10}\).}\\[0.5em]
    \texttt{Since \(256 = 16^2\), we can rewrite \(256^{10}\) as \((16^2)^{10}\), which}\\
    \texttt{simplifies further to \(16^{20}\).}\\[0.5em]
    \texttt{The equation now is \(16^{4x} = 16^{20}\). From the law of exponents, since}\\
    \texttt{the bases are equal, the exponents must be equal too:}\\
    \texttt{\(4x = 20\)}\\
    \texttt{\(x = \frac{20}{4}\)}\\
    \texttt{\(x = \boxed{5}\)}
    \end{quote}
    \dataset{OpenMathInstruct-2} provides only a problem statement; \dataset{NuminaMath-1.5} provides a problem and its worked solution. We pass the full stored seed from each corpus to the same grade-conditioned generation procedure, described next.

    \subsection{Grade-Conditioned Construction}

    We generate examples with \verb|openai/gpt-oss-20b|. For each source example $x_i$ and target grade $G_g \in \mathcal{G}=\{G_1,\ldots,G_7\}$, the model receives the source seed and instructions for that grade. It then produces a \emph{new} math question and a complete solution. The source offers a starting point, and the grade instructions guide the new example. We denote the output by $y_{i,g}$.

    We write this as $y_{i,g} \sim p_{\theta}\!\left(y \mid x_i,R_g\right)$, where $\theta$ is the generator and $R_g$ is the rubric for grade $g$. Keeping $x_i$ fixed and changing $R_g$ gives a new version of the example for a different grade. Because the grade rubric is supplied before generation, it specifies the example's intended grade from the start.

    Each grade rubric has three fields: a \texttt{description}, a
    \texttt{question\_instruction}, and an
    \texttt{answer\_instruction}. For a target grade $g$, these fields are inserted into the following instruction template:

    \begin{quote}
    \small\ttfamily
    You are a mathematics education expert. Create a new mathematical question at the\\
    \{grade\} difficulty level, adapting concepts from the original question.\\[0.5em]
    Level Description: \{description\}\\
    Task: \{question instruction\}\\
    Solution Requirements: \{answer instruction\}
    \end{quote}

    The source seed is supplied separately in the user message:

    \begin{quote}
    \small\ttfamily
    Original Question: \{seed text\}
    \end{quote}

    The prompt includes the rubric before generation. Its three fields guide different parts of the output.

    The \texttt{description} lists the math topics and content for the target grade, such as number ranges, operations, and algebra or geometry concepts. The \texttt{question\_instruction} says what kind of problem to create. The \texttt{answer\_instruction} says how detailed the solution should be and how it should be presented.

    \subsection{Grade Rubrics}
\label{app:grade-rubrics}

    Each grade condition is specified by three fields: a description of the mathematical content associated with the level, an instruction defining the type of question to generate, and requirements for the generated solution. Here, we share the descriptions used for grades 1--7 verbatim below.

    \begin{graderubric}{Grade 1}
    Elementary operations with numbers 1-20: single-digit addition and subtraction, counting objects, understanding place value (tens and ones), comparing numbers using $<$, $>$, $=$. Basic measurement (length, time to hour/half-hour). Simple shapes and their attributes. Problems use concrete, everyday contexts (toys, fruits, animals).
    \end{graderubric}
    \begin{graderubric}{Grade 2}
    Two-digit operations up to 100: addition and subtraction with regrouping, skip counting by 5s/10s/100s, understanding place value to hundreds. Introduction to multiplication as repeated addition (arrays with up to 5 rows and 5 columns), recognizing even/odd numbers. Measurement: length in standard units, telling time, working with money. Simple data representation.
    \end{graderubric}
    \begin{graderubric}{Grade 3}
    Multiplication and division foundations: multiplication/division within 100 (know all products of single-digit numbers), understanding multiplication as equal groups and division as partitioning. Introduction to fractions: unit fractions and fractions with denominators 2, 3, 4, 6, 8 using area and length models. Basic geometry: perimeter, area concepts, understanding quadrilaterals. Rounding to nearest 10 or 100.
    \end{graderubric}
    \begin{graderubric}{Grade 4}
    Multi-digit operations: multiplication of up to 4-digit by 1-digit numbers and 2-digit by 2-digit numbers, long division. Fractions: equivalent fractions, comparing/ordering fractions with denominators 2, 3, 4, 5, 6, 8, 10, 12, 100, adding/subtracting fractions with like denominators, multiplying fractions by whole numbers. Decimals: understanding tenths and hundredths, comparing decimals. Measurement: unit conversions, perimeter, area. Factors and multiples, prime and composite numbers. Basic angle measurement.
    \end{graderubric}
    \begin{graderubric}{Grade 5}
    Fraction operations: adding/subtracting fractions with unlike denominators, multiplying fractions (including by fractions), dividing unit fractions by whole numbers and vice versa. Decimal operations: all operations with decimals to hundredths. Place value to millions and thousandths. Volume of rectangular prisms (V = l × w × h). Coordinate plane graphing. Order of operations with parentheses. Multiplying multi-digit whole numbers, dividing by 2-digit divisors.
    \end{graderubric}
    \begin{graderubric}{Grade 6}
    Ratios and proportional relationships: understanding ratios, rates, unit rates, percent. Division of fractions by fractions. Integer operations: all four operations with positive and negative numbers, absolute value, rational numbers on the number line, coordinate plane (all four quadrants). Introduction to expressions and equations: variable expressions, one-step equations and inequalities, dependent and independent variables. Area, surface area, volume. Greatest common factor, least common multiple. Statistical measures: mean, median, mode, range. Data displays.
    \end{graderubric}
    \begin{graderubric}{Grade 7}
    Proportional relationships: recognizing and representing proportional relationships, solving percent problems (tax, tips, discounts, simple interest), scale drawings and scale factors. Operations with rational numbers: all operations with positive and negative fractions and decimals. Multi-step linear equations: solving equations in form p(x + q) = r, writing and solving linear inequalities. Probability: theoretical and experimental probability, compound events, probability models. Geometry: angle relationships (vertical, complementary, supplementary, angles formed by transversals), area and circumference of circles, surface area and volume of prisms, pyramids, cylinders. Sampling and inference.
    \end{graderubric}

    \subsection{Generation Configuration Details}
    We combine the grade instructions and source seed using the run-time chat template and tokenizer for \verb|openai/gpt-oss-20b|. The grade instructions go in the model's system-side \verb|model_identity| field, and the source example is the user message. We enable generation prompting and set reasoning effort to \verb|medium|.

    We tokenize each rendered prompt before generation and truncate inputs longer than 4,096 tokens to that limit. We serve \verb|openai/gpt-oss-20b| with vLLM and MXFP4 quantization. Sampling uses $\text{temperature}=0.8$, $\text{top-}p=1.0$, and $\text{top-}k=128$. We set the maximum completion length to $\texttt{max\_tokens}=8192$ and the maximum model length to $\texttt{max\_model\_len}=16384$. After generation, we keep only the text after the model's \verb|assistantfinal| marker and discard the analysis channel. The stored example is the final response, containing the new question and its solution.

\subsection{Choice of Grade Range}
\label{app:grade-range}
\begin{figure}[ht]
    \centering
    \includegraphics[width=\linewidth]{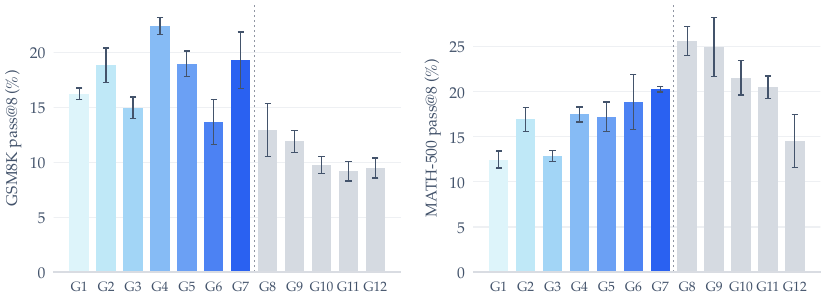}
    \caption{
    \textbf{Standalone performance by synthetic grade level.}
    We train a separate \model{Qwen3-0.6B} model for about 1B tokens on each of grades 1--12 and report pass@8 on \dataset{GSM8K} (left) and \dataset{MATH-500} (right). Bars show the mean and whiskers one sample SD over three training seeds. \dataset{GSM8K} peaks at grade 4 (22.42) and falls beyond grade 7, while \dataset{MATH-500} peaks at grades 8 and 9 (25.60 and 24.93). Grades left of the dashed line are those used in the main experiments.
    }
    \label{fig:standalone-grade}
\end{figure}

Our experiments use grades 1--7 ($G_1,\ldots,G_7$), a range chosen through a standalone grade-level ablation. We trained a separate \model{Qwen3-0.6B} model for about 1B tokens on each of grades 1--12, with three seeds each, and evaluated it on \dataset{GSM8K} and \dataset{MATH-500} using pass@8 (Figure~\ref{fig:standalone-grade}). On \dataset{GSM8K}, models trained on grades 1--7 score 13.67 to 22.42 and models trained on grades 8--12 score 9.17 to 12.91. On \dataset{MATH-500}, models trained on grades 8 and 9 score highest (25.60 and 24.93), above every model trained on grades 1--7 (12.47 to 20.27). We chose grades 1--7 on \dataset{GSM8K}, which matches its grade-school focus.

\subsection{Document Scores Across Grades}
\label{app:grade-scores}
\begin{figure}[t]
\centering
\includegraphics[width=\linewidth]{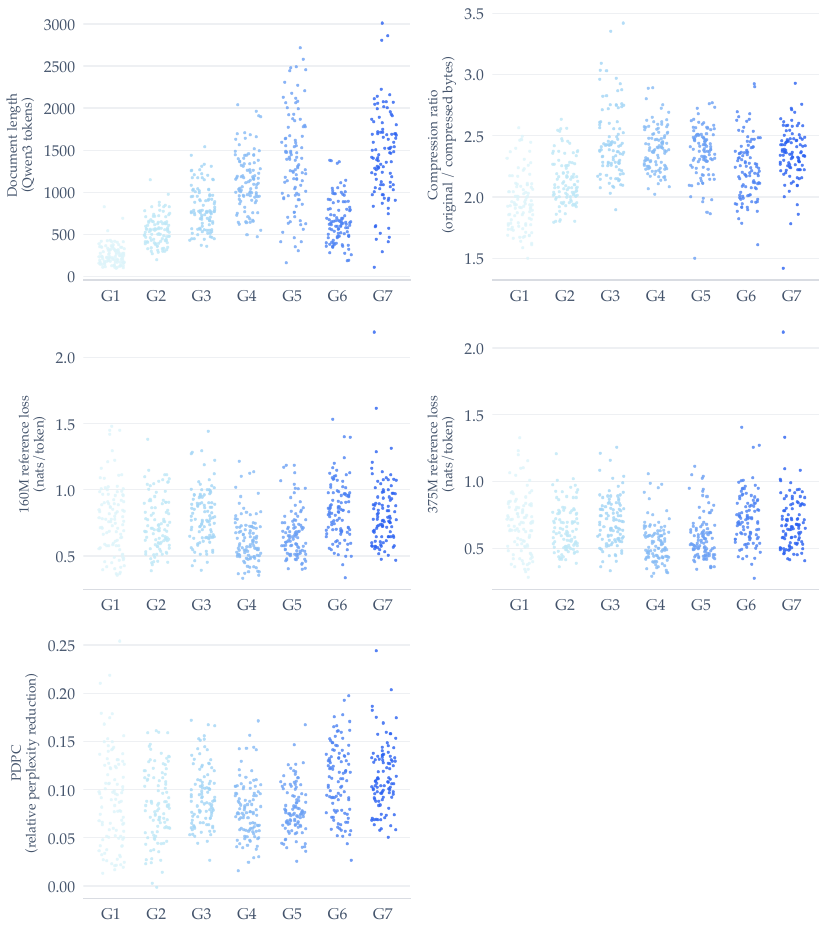}
\caption{\textbf{Document scores do not follow the grade order.} Five scores for 100 documents sampled from each grade, one panel per score with its unit on the y-axis. Each dot is one document, coloured by grade.}
\label{fig:grade-scores}
\end{figure}

\begin{figure}[t]
\centering
\includegraphics[width=\linewidth]{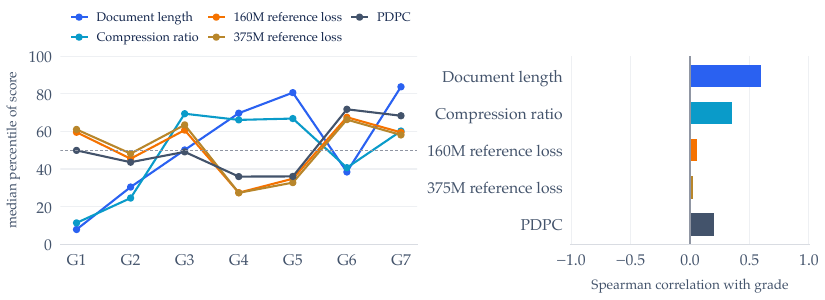}
\caption{\textbf{Agreement between document scores and grade.} Same 700 documents as Figure~\ref{fig:grade-scores}. Left: median percentile of each score within the sample, by grade; a score that followed the grade order would rise steadily from grade 1 to grade 7, and the dashed line marks the 50th percentile. Right: Spearman correlation between each score and grade over all 700 documents (length 0.60, compression ratio 0.35, PDPC 0.21, 160M loss 0.06, 375M loss 0.02). Colours match across panels.}
\label{fig:grade-score-corr}
\end{figure}

We sampled 100 documents from each grade (700 in total); Figure~\ref{fig:grade-scores} shows five document scores for them. None of the scores increases monotonically with grade. Median length increases from grade 1 to grade 5, falls at grade 6 and rises again at grade 7; median compression ratio increases up to grade 3 and changes little afterwards; and both reference-model losses and the PDPC score are lowest at grades 4 and 5. Figure~\ref{fig:grade-score-corr} summarizes how well each score follows the grades, using the Spearman correlation between score and grade over all 700 documents. Length agrees most with the grade order (0.60), followed by compression ratio (0.35) and the PDPC score (0.21), while the two reference losses are nearly uncorrelated with grade (0.06 and 0.02). Ordering \mathsynth by any of these scores would therefore give an order different from the grades. Figure~\ref{fig:grade-examples} shows one document each from grades 1, 3, 5 and 7 with its scores; the grade 5 example has lower reference losses than the grade 3 example.

\begin{figure}[t]
\centering
\newcommand{\gradebox}[2]{\begin{tcolorbox}[title={\textbf{Grade #1}\hfill #2}]}
\begin{tcbraster}[raster columns=2, raster equal height=rows, raster column skip=6pt, raster row skip=6pt,
  colback=white, colframe=black!45, coltitle=black, colbacktitle=black!8, fonttitle=\scriptsize, fontupper=\scriptsize,
  left=3pt, right=3pt, top=2pt, bottom=2pt, boxrule=0.4pt, arc=1pt]
\begin{tcolorbox}[title={\textbf{Grade 1}\hfill 184 tok.\ $\cdot$ CR 1.94 $\cdot$ loss 0.43/0.37 $\cdot$ PDPC 0.05}]
\textit{Problem:}\\
There are three shapes on the table:\\
-- a triangle that has \textbf{3 sides},\\
-- a square that has \textbf{4 sides},\\
-- a pentagon that has \textbf{5 sides}.\\[2pt]
\textbf{How many sides do all the shapes have together?}\\[3pt]
\textbf{Step-by-step solution}\\
1.~\textbf{Add the sides of the triangle and the square first}
\[3\;(\text{sides of triangle})\;+\;4\;(\text{sides of square})\;=\;7\]
2.~\textbf{Add the sides of the pentagon to that total}
\[7\;+\;5\;(\text{sides of pentagon})\;=\;12\]
\textbf{Answer:} The three shapes together have \textbf{12 sides}.
\end{tcolorbox}
\begin{tcolorbox}[title={\textbf{Grade 3}\hfill 636 tok.\ $\cdot$ CR 2.43 $\cdot$ loss 0.78/0.65 $\cdot$ PDPC 0.13}]
A rectangle ABCD has a length of 20 cm and a width of 10 cm. The perimeter of the rectangle is 60 cm.\\[2pt]
Point E is the midpoint of side AB and point F is the midpoint of the opposite side CD. The line segment EF cuts the rectangle into two quadrilaterals: AEFD and EBCF.\\[2pt]
\textit{What is the ratio of the area of quadrilateral AEFD to the area of quadrilateral EBCF?}\\[3pt]
\textbf{Step-by-step solution}\\
1.~\textbf{Check the perimeter}
\[2(\text{length})+2(\text{width})=2(20)+2(10)=40+20=60\;\text{cm}\]
The given perimeter is correct.\\
2.~\textbf{Find the total area of the rectangle}
\[\text{Area}_{\text{whole}}=\text{length}\times\text{width}=20\;\text{cm}\times10\;\text{cm}=200\;\text{cm}^2\]
{[\ldots]}
\[\boxed{1:1}\]
\end{tcolorbox}
\begin{tcolorbox}[title={\textbf{Grade 5}\hfill 991 tok.\ $\cdot$ CR 2.30 $\cdot$ loss 0.55/0.46 $\cdot$ PDPC 0.09}]
A school cafeteria is filling a big bowl with fruit juice. Let\\
-- \(x\) = the amount of orange juice in the bowl (in liters)\\
-- \(y\) = the amount of apple juice in the bowl (in liters)\\[2pt]
The following facts are known:\\
1.~The \textbf{total} volume of juice in the bowl is \textbf{10.5 L}. \quad \(x + y = 10.5\)\\
2.~The amount of orange juice is \(\tfrac{3}{2}\) times the amount of apple juice. \quad \(x = \tfrac{3}{2}\,y\)\\[2pt]
\textbf{Find the amount of orange juice, \(x\), in liters.} Show all your work (use fraction notation, align decimals, and give a quick reasonableness check).\\[3pt]
\textbf{Solution}\\
\textbf{Step 1 -- Write the two equations.}
\[\begin{cases} x + y = 10.5 \quad &(1)\\ x = \dfrac{3}{2}\,y \quad &(2)\end{cases}\]
\textbf{Step 2 -- Substitute (2) into (1).} Replace \(x\) in (1) by \(\tfrac{3}{2}y\):
\[\tfrac{3}{2}y \;+\; y \;=\; 10.5\]
{[\ldots]}
\[\boxed{x = 6.3 \text{ liters}}\]
\end{tcolorbox}
\begin{tcolorbox}[title={\textbf{Grade 7}\hfill 1{,}094 tok.\ $\cdot$ CR 2.33 $\cdot$ loss 1.01/0.88 $\cdot$ PDPC 0.12}]
A straight-line function \(f(x)\) has a graph that passes through the point \((5,\;9)\). A new function \(g(x)\) is defined by
\[\boxed{g(x)=2\,f(3x)+1}.\]
\textbf{(a)} Find a point that must lie on the graph of \(g\).\\
\textbf{(b)} What is the sum of the coordinates of that point?\\
\textbf{(c)} Describe, in words, what the transformation from \(f\) to \(g\) does to a point on the graph. \textit{(Hint: think about stretching/compressing the \(x\)-axis, stretching the \(y\)-axis, and shifting.)}\\[3pt]
\textbf{Solution}\\
\textbf{Step 1 -- How to use the known point \((5,9)\) for the new function}\\
To find a point on the graph of \(g\), we need a value of \(x\) such that the inside of \(f\) equals the known \(x\)-value of the point on \(f\), i.e.\ \(3x=5\).
\[\text{Set } 3x=5\quad\Longrightarrow\quad x=\frac{5}{3}.\]
{[\ldots]}
\[\boxed{\left(\,\dfrac{5}{3},\, 19\right)}\]
\end{tcolorbox}
\end{tcbraster}
\caption{\textbf{Example \mathsynth documents.} One document each from grades 1, 3, 5 and 7, from the sample in Figure~\ref{fig:grade-scores}, with the Markdown rendered. Long documents are shortened; [\ldots] marks omitted text. Headers give the length in Qwen3 tokens, the compression ratio (CR), the 160M and 375M reference losses in nats per token, and the PDPC score.}
\label{fig:grade-examples}
\end{figure}

\clearpage
\section{\texorpdfstring{\codesynth}{Code-Synth} Construction}
\label{app:code-synth}
We build \codesynth by generating new programming exercises from existing code, with a target part specified in the prompt. The part is part of generation; we do not assign parts to an existing set of examples afterward.

\subsection{Source Corpus}
We draw seed examples from \dataset{OpenCodeInstruct} \citep{ahmad2025opencodeinstruct}. For each example, we extract the Python functions in its response and use one function as the seed.

\subsection{Part-Conditioned Construction}
We generate examples with \verb|deepseek-ai/DeepSeek-V4.1-Flash|. For each source function $x_i$ and target part $P_g \in \{P_1,\ldots,P_4\}$, the model receives the source function and instructions for that part. It then produces a \emph{new} exercise with three sections: \textbf{Problem}, which gives a function signature, its valid inputs, and example calls; \textbf{Approach}, which works through one example call step by step; and \textbf{Solution}, which gives the complete code. As in Section~\ref{sec:generating}, we write this as $y_{i,g} \sim p_{\theta}(y \mid x_i,R_g)$, where $R_g$ is the rubric for part $g$.

\subsection{Part Rubrics}
Each part is specified by the concepts it teaches, an instruction defining the type of exercise to generate, and a target difficulty. We share the concept descriptions used for parts 1--4 below.

\begin{graderubric}{Part 1}
Names, arithmetic operators, text values, type conversion, comparisons, if and else, and defining functions with parameters and return values, including small helper functions that one function calls.
\end{graderubric}
\begin{graderubric}{Part 2}
Elif chains, conditions combined with and, or and not, while loops with break and continue, and tracking a value that changes.
\end{graderubric}
\begin{graderubric}{Part 3}
String indexing and slicing, string methods, and nested loops.
\end{graderubric}
\begin{graderubric}{Part 4}
Lists and list methods, for loops and range, built-ins over lists such as sum, min, max, and sorted, and splitting and joining strings, with explicit loops and accumulation before shorter forms.
\end{graderubric}

\subsection{Example Exercises}
Figure~\ref{fig:code-examples} shows one exercise from each part.

\begin{figure}[ht]
\centering
\begin{tcbraster}[raster columns=2, raster equal height=rows, raster column skip=6pt, raster row skip=6pt,
  colback=white, colframe=black!45, coltitle=black, colbacktitle=black!8, fonttitle=\scriptsize, fontupper=\scriptsize, before upper=\raggedright,
  left=3pt, right=3pt, top=2pt, bottom=2pt, boxrule=0.4pt, arc=1pt]
\begin{tcolorbox}[title={\textbf{Part 1}}]
\textbf{Problem:} Write a function named \texttt{middle\_position(left, right)}. It returns the middle position of the inclusive range from \texttt{left} to \texttt{right}, defined as the greatest integer less than or equal to \texttt{(left + right) / 2}. If \texttt{left > right}, the range is empty, so return \texttt{-1}. {[\ldots]}\\
Examples:\\
-- \texttt{middle\_position(0, 6)} returns \texttt{3}\\
-- \texttt{middle\_position(2, 2)} returns \texttt{2}\\
-- \texttt{middle\_position(5, 4)} returns \texttt{-1}\\[3pt]
\textbf{Approach:} A function is a named block of code that takes inputs called parameters and gives back a result called a return value. {[\ldots]} Work through \texttt{middle\_position(1, 8)}: {[\ldots]}\\
5.~\texttt{left + right} becomes \texttt{1 + 8}, which is \texttt{9}.\\
6.~\texttt{9 // 2} uses floor division. It divides and rounds down to the nearest integer, so \texttt{9 // 2} is \texttt{4}.\\
7.~\texttt{return 4} sends \texttt{4} back to the caller. {[\ldots]}\\[3pt]
\textbf{Solution:}\\
\texttt{def middle\_position(left, right):}\\
\hspace*{1.2em}\texttt{if left > right:}\\
\hspace*{1.2em}\hspace*{1.2em}\texttt{return -1}\\
\hspace*{1.2em}\texttt{else:}\\
\hspace*{1.2em}\hspace*{1.2em}\texttt{return (left + right) // 2}
\end{tcolorbox}
\begin{tcolorbox}[title={\textbf{Part 2}}]
\textbf{Problem:} Write a function \texttt{sum\_even\_numbers(n)} that returns the sum of all even natural numbers from \texttt{1} through \texttt{n}, inclusive. {[\ldots]} Valid inputs are integers \texttt{n >= 0}. {[\ldots]}\\
Example calls:\\
-- \texttt{sum\_even\_numbers(6)} returns \texttt{12}\\
-- \texttt{sum\_even\_numbers(10)} returns \texttt{30}\\
-- \texttt{sum\_even\_numbers(0)} returns \texttt{0}\\[3pt]
\textbf{Approach:} This exercise uses a \textbf{while loop with \texttt{continue}} and a running total. \texttt{continue} skips the rest of the current loop iteration and jumps back to the loop condition. {[\ldots]} Trace \texttt{sum\_even\_numbers(6)}:\\
-- Start: \texttt{total = 0}, \texttt{current = 1}\\
-- \texttt{current = 1}: odd, so \texttt{current} becomes \texttt{2}, then \texttt{continue} skips the addition.\\
-- \texttt{current = 2}: even, so \texttt{total = 0 + 2 = 2}, then \texttt{current = 3}. {[\ldots]}\\[3pt]
\textbf{Solution:}\\
\texttt{def sum\_even\_numbers(n):}\\
\hspace*{1.2em}\texttt{total = 0}\\
\hspace*{1.2em}\texttt{current = 1}\\[2pt]
\hspace*{1.2em}\texttt{while current <= n:}\\
\hspace*{1.2em}\hspace*{1.2em}\texttt{if current \% 2 != 0:}\\
\hspace*{1.2em}\hspace*{1.2em}\hspace*{1.2em}\texttt{current += 1}\\
\hspace*{1.2em}\hspace*{1.2em}\hspace*{1.2em}\texttt{continue}\\[2pt]
\hspace*{1.2em}\hspace*{1.2em}\texttt{total += current}\\
\hspace*{1.2em}\hspace*{1.2em}\texttt{current += 1}\\[2pt]
\hspace*{1.2em}\texttt{return total}
\end{tcolorbox}
\begin{tcolorbox}[title={\textbf{Part 3}}]
\textbf{Problem:} Write a function \texttt{round\_decimal\_string(text)} that rounds a non-negative decimal string to the nearest integer, with halves rounded up, without using \texttt{round}. {[\ldots]} Examples: \texttt{round\_decimal\_string("0.4")} returns \texttt{0}; \texttt{round\_decimal\_string("0.5")} returns \texttt{1}; \texttt{round\_decimal\_string("27.68")} returns \texttt{28}. {[\ldots]}\\[3pt]
\textbf{Approach:} Use string indexing and slicing, which are new in part 3. For \texttt{round\_decimal\_string("27.68")}, \texttt{text.find(\textquotesingle{}.\textquotesingle{})} returns \texttt{2}, the position of the decimal point. The slice \texttt{text[:2]} gives \texttt{"27"}, the whole-number part. The slice \texttt{text[3:]} gives \texttt{"68"}, the fractional part. {[\ldots]} Since \texttt{6 >= 5}, return \texttt{27 + 1}, which is \texttt{28}. {[\ldots]}\\[3pt]
\textbf{Solution:}\\
\texttt{def round\_decimal\_string(text):}\\
\hspace*{1.2em}\texttt{dot\_position = text.find(\textquotesingle{}.\textquotesingle{})}\\
\hspace*{1.2em}\texttt{whole\_text = text[:dot\_position]}\\
\hspace*{1.2em}\texttt{fraction\_text = text[dot\_position + 1:]}\\
\hspace*{1.2em}\texttt{first\_fraction\_digit = fraction\_text[0]}\\
\hspace*{1.2em}\texttt{whole\_number = int(whole\_text)}\\[2pt]
\hspace*{1.2em}\texttt{if int(first\_fraction\_digit) >= 5:}\\
\hspace*{1.2em}\hspace*{1.2em}\texttt{return whole\_number + 1}\\
\hspace*{1.2em}\texttt{else:}\\
\hspace*{1.2em}\hspace*{1.2em}\texttt{return whole\_number}
\end{tcolorbox}
\begin{tcolorbox}[title={\textbf{Part 4}}]
\textbf{Problem:} Write a function \texttt{inversion\_profile(arr)} that returns a new list. For each position \texttt{i} in \texttt{arr}, the new list contains the number of later elements that are strictly smaller than \texttt{arr[i]}. {[\ldots]}\\
Examples:\\
-- \texttt{inversion\_profile([3, 1, 2])} returns \texttt{[2, 0, 0]}\\
-- \texttt{inversion\_profile([2, 2, 1])} returns \texttt{[1, 1, 0]}\\
-- \texttt{inversion\_profile([5, 4, 3, 2, 1])} returns \texttt{[4, 3, 2, 1, 0]}\\[3pt]
\textbf{Approach:} This uses the Part 4 ideas of a \texttt{for} loop with \texttt{range(start, stop)}, building a list with \texttt{list.append}, and \texttt{len} of a list. It also reuses \texttt{continue} from Part 2. {[\ldots]} Trace \texttt{inversion\_profile([3, 1, 2])}: {[\ldots]}\\[3pt]
\textbf{Solution:}\\
\texttt{def count\_later\_smaller(arr, start):}\\
\hspace*{1.2em}\texttt{count = 0}\\
\hspace*{1.2em}\texttt{for j in range(start + 1, len(arr)):}\\
\hspace*{1.2em}\hspace*{1.2em}\texttt{if arr[start] <= arr[j]:}\\
\hspace*{1.2em}\hspace*{1.2em}\hspace*{1.2em}\texttt{continue}\\
\hspace*{1.2em}\hspace*{1.2em}\texttt{count += 1}\\
\hspace*{1.2em}\texttt{return count}\\[2pt]
\texttt{def inversion\_profile(arr):}\\
\hspace*{1.2em}\texttt{result = []}\\
\hspace*{1.2em}\texttt{for i in range(len(arr)):}\\
\hspace*{1.2em}\hspace*{1.2em}\texttt{result.append(count\_later\_smaller(arr, i))}\\
\hspace*{1.2em}\texttt{return result}
\end{tcolorbox}
\end{tcbraster}
\caption{\textbf{Example \codesynth documents.} One document each from parts 1 through 4, with the Markdown rendered. Long documents are shortened; [\ldots] marks omitted text.}
\label{fig:code-examples}
\end{figure}

\subsection{Filtering}
We retain exercises that pass safety and pedagogy judging by \verb|deepseek-ai/DeepSeek-V4.1-Flash| and \verb|meta-models/Muse-Glimmer-30B|, and we decontaminate the corpus against code benchmarks. The final corpus contains 887,400 exercises and 718M tokens.

\FloatBarrier
\section{Training Hyperparameters}
We describe the training hyperparameters in Table~\ref{tab:training-hyperparameters}. The \codesynth runs use the same hyperparameters.

\begin{table}[ht]
\centering
\caption{\textbf{Training hyperparameters.} Target models start from random initialization. Primary comparisons use the final checkpoint from each run.}
\label{tab:training-hyperparameters}
\small
\begin{tabular}{ccc}
\toprule
Setting & 1BT & 10BT \\
\midrule
Reported model sizes & 0.6B, 1.7B & 0.6B, 1.7B \\
Context length & 4,096 & 4,096 \\
Global batch (sequences) & 32 & 32 \\
Optimizer updates & 8,000 & 76,294 \\
Training positions & 1,048,576,000 & 10,000,007,168 \\
Optimizer & AdamW & AdamW \\
Peak learning rate & $10^{-3}$ & $10^{-3}$ \\
Weight decay & 0.1 & 0.1 \\
Gradient clipping norm & 1.0 & 1.0 \\
LR warmup (updates) & 100 & 100 \\
LR decay & Final 20\%, cosine & Final 20\%, cosine \\
Final learning rate & $10^{-4}$ & $10^{-4}$ \\
Training seeds & 0, 1, 2 & 0--2; 0--5 for Uniform and G1$\to$G7 at 1.7B \\
Hardware per run & Eight H100 GPUs & Eight H100 GPUs \\
\bottomrule
\end{tabular}
\end{table}
\section{Training Data}
\label{app:data}

\subsection{Existing Corpora}
We use \dclm for general web text and
\megamathpp (Appendix~\ref{app:megamathpp}) for mathematical web text. From each
corpus, we select about one billion content tokens before
applying any curriculum. Every method, model size, and training
seed uses the same selected documents. Curriculum scores change
the order of those documents, not which documents are selected.

\subsection{\texorpdfstring{\megamathpp}{MegaMath++}}
\label{app:megamathpp}
We constructed \megamathpp, the mathematical corpus used in \S\ref{sec:coremath-results}, primarily from \dataset{MegaMath-Web} \citep{zhou2025megamath}, supplemented with sources such as \dataset{FineMath-3+} \citep{allal2025smollm2smolgoesbig}, \dataset{OpenWebMath} \citep{paster2023openwebmath} and the arXiv portion of \dataset{OLMo-mix-1124} \citep{olmo20242olmo2furious}.
The documents are decontaminated, merged, deduplicated (exact and near-duplicate) and quality-filtered.
The retained corpus is split into subsets that are rewritten by \model{GPT-OSS-120B} \citep{openai2025gptoss120bgptoss20bmodel} or \model{Qwen3-235B-A22B-Instruct-2507} \citep{qwen3technicalreport} and then recombined.
The rewriting prompt asks the model to keep the key facts, details, numbers and concepts, remove irrelevant material, and reorganize the content into structured, information-dense text of roughly the original length.
It specifies no grade or progression.
We select the training subset once and use the same documents for every curriculum and seed.

\subsection{Synthetic Training Subsets}
Appendix~\ref{app:synthetic-generation} describes how we create
\mathsynth. For the 1BT comparison, we select enough
documents from each of grades 1--7 to provide about one seventh
of the content-token budget. All curricula, model sizes, and
training seeds use the same selected subset. The 10BT comparison
uses a larger shared subset from the same corpus.

Before training, we decontaminated the training data using 10-gram
overlap with the evaluation data.
\section{Baseline Implementations}
\label{app:baseline-implementations}

This section gives the scoring and training procedures for the baselines cited in the main text. In the tables, ``+ inter.'' marks interleaved schedules, ``PPL + linear'' is a single pass over the perplexity groups with linear pacing, and ``Comp.'' interleaves compression groups for the first half of training and then samples uniformly. We note where our
implementation differs from the cited method.

\subsection{Document Statistics and Perplexity}
For the 1BT experiments, we calculate length, compression, and
perplexity scores before target-model training. We rank the
documents by each score and split them into ten groups of roughly
equal size. We use the same scores and group assignments for
every training seed.

We measure length with the Qwen tokenizer and order documents
from shortest to longest. For compression, we use
\[
s_{\mathrm{comp}}(x)
=
\frac{\lvert \mathrm{UTF8}(x)\rvert}
     {\lvert \mathrm{zlib}_{6}(\mathrm{UTF8}(x))\rvert},
\]
where $\lvert\cdot\rvert$ denotes byte length and the subscript
indicates compression level 6. We order documents from highest
to lowest $s_{\mathrm{comp}}$, or from most to least compressible.
The reverse-compression control uses the opposite order.

We score documents with a frozen reference language model and
order them from lower to higher perplexity.

For length and compression interleaving, training goes through
the ten groups over ten cycles, spending the same amount of training
time on each group in every cycle. The perplexity baseline goes
through the groups once, again spending equal time on each.
This is the linear pacing function of \citet{zhang2026beyond}, which splits the data into $N=10$ difficulty groups and gives each group the same share $T/N$ of the training budget $T$, so the difficulty level rises at a constant rate; ``PPL + linear'' in our tables refers to this schedule.
During a phase, examples come from the group being used in that
phase.

The compression-to-uniform baseline (``Comp.'' in our tables) goes through the compression
groups over ten cycles during the first half of training, then samples
uniformly during the second half. This fixed halfway switch
adapts the curriculum-warmup-then-random-sampling method of
\citet{zhang2026beyond}.

\subsection{Preference Curriculum}
PDPC scores each document using
frozen weak and strong reference models:
\[
s_{\mathrm{PDPC}}(x)
=
1-
\frac{\mathrm{PPL}_{\mathrm{strong}}(x)}
     {\mathrm{PPL}_{\mathrm{weak}}(x)}.
\]
We use 160M- and 375M-parameter reference models and keep
negative scores. We split the ranked documents into two groups
of roughly equal size. At update $t$, the probability of drawing
from the lower-scoring group is
\[
p_{\mathrm{low}}(t)
=
\frac{1}{1+\exp\!\left(10(t/T-1/2)\right)},
\]
where $T$ is the total number of updates. The higher-scoring
group is sampled with probability $1-p_{\mathrm{low}}(t)$.

We evaluate PDPC on \dclm and \megamathpp. For each corpus, we use its own
reference models and document scores. The reference models for
\megamathpp do not score \dclm documents.

\subsection{Grade Schedules}
For grade-based curricula, the seven generation labels define
the order. Sequential training goes from grade 1 to grade 7
once; interleaved training repeats that progression over ten cycles.
In the 1BT experiments, each phase draws 95\% of examples
from the active grade and splits the remaining 5\% equally
among the other six grades. Each grade is active for the same number of updates. Reverse-grade conditions use the
opposite grade order with the same phase lengths and mixture.

\subsection{Code Schedules}
\label{app:code-schedules}
For \codesynth, the four generation labels define the groups, and training is divided into four equal phases. With 80/20 mixing, 80\% of the examples in a phase come from its active part and 20\% come equally from the other three. With 95/5 mixing and a linear transition, the share of the outgoing part decreases linearly to its background share around each phase boundary while the share of the incoming part increases linearly, over a window of 10\% of the phase length centered on the boundary.

\subsection{The 10BT Comparison}
\label{app:10bt}
The 10BT experiments compare uniform sampling, compression
interleaving, sequential grade order, grade interleaving, and sequential grade order with a uniform ending.
Both interleaved schedules repeat their groups over ten cycles. Grade
schedules go from grade 1 to grade 7 and aim to draw 95\% of
examples from the active grade and 5\% from the others.

The uniform-ending schedule sets aside an equal share of each grade's data, one fifth of the data in total. For the first 61,035 of 76,294 updates it follows the 95/5 sequential schedule over the remaining data; for the final 15,259 updates it samples the reserved data uniformly at random. The learning rate decays over the same final 20\% of updates.

For compression interleaving, we calculate the ratio of each training example's UTF-8 byte length to its length after zlib level-6 compression. We divide the examples into seven ordered groups and use that order over ten cycles. Grade
schedules allocate the 5\% background share subject to finite
capacity, so every example is used once rather than reused.

\subsection{Randomness}
We calculate ordering scores once and reuse them across target
training seeds. The training seed shuffles examples within each
group and also sets the target model's initialization. Changing
the seed therefore does not change the selected document pool.

\section{Evaluation Protocol}
\label{app:evaluation}

\subsection{Tasks and Generation}
We evaluate mathematical reasoning on the \dataset{GSM8K} test split (1,319 problems) and on \dataset{MATH-500} (500 problems). For each problem, we generate eight answers using temperature 0.8, top-$p$ 0.95, and a maximum of 1,024 generated tokens per continuation. Both tasks use a 1-shot prompt, and on both we score the first answer the model gives. These models often keep writing further answer blocks until they reach the token limit, so the last answer in a completion is frequently not the one the model reasoned its way to.

For \dataset{GSM8K}, we use a 1-shot prompt. It contains one fixed worked example, followed by an instruction that the next question is unrelated and should be answered using only its own numbers, and it ends with ``Answer: Let me work through this step by step.'' The prompt is shown below with a placeholder for the test question. We take the first ``Answer: $\langle$number$\rangle$'' line in the generated completion as the answer, and fall back to the last number in the completion if there is no such line. Only the generated completion is scored; the worked example's answer is never extracted. Generation stops when the model writes ``Question:''.

\begin{quote}\small\ttfamily\raggedright
Question: There are 15 trees in the grove. Grove workers will plant trees in the grove today. After they are done, there will be 21 trees. How many trees did the grove workers plant today?\\[0.5em]
Answer: Let me work through this step by step.\\
1. Trees at the start: 15\\
2. Trees at the end: 21\\
3. Trees planted = 21 - 15 = 6\\[0.5em]
Answer: 6\\[0.5em]
Those were worked examples. They are finished.\\
Now answer a new and unrelated question. Use only the numbers that appear in it; the numbers in the examples above have nothing to do with it.\\[0.5em]
Question: [test question]\\[0.5em]
Answer: Let me work through this step by step.
\end{quote}

The \dataset{MATH-500} prompt has the same form. It contains one worked example from the MATH training set and the same instruction, and it ends with ``Solution: Let me work through this step by step.'' We cut the completion after its first \texttt{\textbackslash boxed\{\}} expression and score it against the reference with Math-Verify \citep{kydlicek_math_verify_2025}, version 0.9.0. Generation stops when the model writes ``Problem:'' or ``Question:''.

\begin{quote}\small\ttfamily\raggedright
Problem: If \$\textbackslash det \textbackslash mathbf\{A\} = 2\$ and \$\textbackslash det \textbackslash mathbf\{B\} = 12,\$ then find \$\textbackslash det (\textbackslash mathbf\{A\} \textbackslash mathbf\{B\}).\$\\[0.5em]
Solution: Let me work through this step by step.\\
1. The determinant of a product is the product of the determinants: \$\textbackslash det (\textbackslash mathbf\{A\} \textbackslash mathbf\{B\}) = (\textbackslash det \textbackslash mathbf\{A\})(\textbackslash det \textbackslash mathbf\{B\})\$.\\
2. Substitute the given values: \$(2)(12) = 24\$.\\[0.5em]
The final answer is \$\textbackslash boxed\{24\}\$.\\[0.5em]
Those were worked examples. They are finished.\\
Now answer a new and unrelated question. Use only the numbers that appear in it; the numbers in the examples above have nothing to do with it.\\[0.5em]
Problem: [test problem]\\[0.5em]
Solution: Let me work through this step by step.
\end{quote}

For \dclm, we also report \dataset{ARC-Easy} and \dataset{PIQA} as 5-shot ranked classification. \dataset{ARC-Easy} is scored on its test split (2,376 questions) and \dataset{PIQA} on its validation split (1,838 questions). Every question uses the same five demonstrations, the first five in a fixed demonstration set for each task. The prompt contains the demonstrations and the test question but not the answer options; the model scores each option as a continuation of the prompt, and we choose the option with the highest log-likelihood divided by its length in characters. We report the accuracy of this choice.

The \dataset{ARC-Easy} prompt is shown below with a placeholder for the test question; the \dataset{PIQA} prompt has the same form, with ``Goal:'' in place of ``Question:''.

\begin{quote}\small\ttfamily\raggedright
Question: Lichens are symbiotic organisms made of green algae and fungi. What do the green algae supply to the fungi in this symbiotic relationship?\\
Answer: food\\[0.5em]
Question: When a switch is used in an electrical circuit, the switch can\\
Answer: stop and start the flow of current.\\[0.5em]
Question: Which of the following is an example of an assistive device?\\
Answer: contact lens\\[0.5em]
Question: Rocks are classified as igneous, metamorphic, or sedimentary according to\\
Answer: how they formed\\[0.5em]
Question: A chewable calcium carbonate tablet is a common treatment for stomach discomfort. Calcium carbonate is most likely used as this type of medicine because calcium carbonate\\
Answer: neutralizes digestive acid.\\[0.5em]
Question: [test question]\\
Answer:
\end{quote}

\begin{quote}\small\ttfamily\raggedright
Goal: how do you stab something?\\
Answer: stick a sharp object through it.\\[0.5em]
Goal: how do you shake something?\\
Answer: move it up and down and side to side quickly.\\[0.5em]
Goal: Clean tires\\
Answer: Pour water, scrape off caked on dirt. Use a steel wool to clean out crevices and narrow spaces.\\[0.5em]
Goal: how do you taste something?\\
Answer: place it in your mouth to taste.\\[0.5em]
Goal: To create a makeshift ice pack,\\
Answer: take a sponge and soak it in water. Put the sponge in a refrigerator and let it freeze. Once frozen, take it out and put it in a ziploc bag. You can now use it as an ice pack.\\[0.5em]
Goal: [test goal]\\
Answer:
\end{quote}

For a prompt $P$ and an answer option $c_j$, which is appended with a leading space, the score is

\[
s_j=\frac{\log p_\theta(c_j\mid P)}{|c_j|},
\]
where $\log p_\theta(c_j\mid P)$ sums the log-probabilities of the option's tokens and $|c_j|$ is its length in characters, including the leading space. The prediction is the option with the highest $s_j$, and accuracy is the fraction of questions for which it is the gold option.

\subsection{Mathematical Reasoning Metrics}
For a benchmark with $N$ problems, let $c_{ij}\in\{0,1\}$ be
1 if the grader accepts answer $j$ to problem $i$, and 0
otherwise. We sample eight answers per problem and calculate
\[
\mathrm{Avg@8}
=
\frac{1}{8N}
\sum_{i=1}^{N}\sum_{j=1}^{8}c_{ij},
\qquad
\mathrm{pass@8}
=
\frac{1}{N}
\sum_{i=1}^{N}
\mathbf{1}\!\left\{\sum_{j=1}^{8}c_{ij}>0\right\}.
\]
We multiply scores by 100 to report percentages. Avg@8 is the
fraction of sampled answers accepted by the grader; pass@8 is
the fraction of problems with at least one accepted answer.
We calculate both metrics separately for each training seed.

\subsection{Code Generation}
We evaluate code generation on \dataset{HumanEval+} and \dataset{MBPP+} \citep{liu2023evalplus}, the EvalPlus versions of \dataset{HumanEval} \citep{chen2021codex} and \dataset{MBPP} \citep{austin2021mbpp} with many more tests per problem, and on \dataset{HumanEval Pro} and \dataset{MBPP Pro} \citep{yu2024humanevalpro}, which pair each original problem with a harder one whose solution must call the original function. We score all 164 \dataset{HumanEval+} problems, all 378 \dataset{MBPP+} problems, 161 of the 164 \dataset{HumanEval Pro} problems (three have no function stub for the new problem), and all 378 \dataset{MBPP Pro} problems. For each problem, we generate 20 answers using temperature 0.8, top-$p$ 0.95, a fixed sampling seed per answer, and a maximum of 1,024 generated tokens. Generation stops at the closing code fence.

We pose every problem zero-shot in the format of a training document: the problem statement, the function to write and its example calls, followed by the opening of the \textbf{Solution} code block, the function's signature line, and the first indentation of its body. The indentation is three spaces and not four: the Qwen3 tokenizer splits a four-space indent followed by a keyword into three spaces and a token that begins with a space, so a prompt that ends with three spaces ends on a token boundary. For \dataset{HumanEval+}, the statement and examples come from the docstring:

\begin{quote}\small\ttfamily\raggedright
**Problem:** Check if in given list of numbers, are any two numbers closer to each other than given threshold.\\[0.5em]
Write a function \textasciigrave{}has\_close\_elements(numbers: List[float], threshold: float) -> bool\textasciigrave{}.\\[0.5em]
Example calls:\\
- \textasciigrave{}has\_close\_elements([1.0, 2.0, 3.0], 0.5)\textasciigrave{} returns \textasciigrave{}False\textasciigrave{}\\
- \textasciigrave{}has\_close\_elements([1.0, 2.8, 3.0, 4.0, 5.0, 2.0], 0.3)\textasciigrave{} returns \textasciigrave{}True\textasciigrave{}\\[0.5em]
**Solution:**\\
\textasciigrave{}\textasciigrave{}\textasciigrave{}python\\
def has\_close\_elements(numbers: List[float], threshold: float) -> bool:
\end{quote}

\noindent For \dataset{MBPP+}, the statement is the original task text, the signature is taken from the reference solution, and the example calls are the original three \dataset{MBPP} assertions:

\begin{quote}\small\ttfamily\raggedright
**Problem:** Write a function to find the shared elements from the given two lists.\\[0.5em]
Write a function \textasciigrave{}similar\_elements(test\_tup1, test\_tup2)\textasciigrave{}.\\[0.5em]
Example calls:\\
- \textasciigrave{}assert set(similar\_elements((3, 4, 5, 6),(5, 7, 4, 10))) == set((4, 5))\textasciigrave{}\\
- \textasciigrave{}assert set(similar\_elements((1, 2, 3, 4),(5, 4, 3, 7))) == set((3, 4))\textasciigrave{}\\
- \textasciigrave{}assert set(similar\_elements((11, 12, 14, 13),(17, 15, 14, 13))) == set((13, 14))\textasciigrave{}\\[0.5em]
**Solution:**\\
\textasciigrave{}\textasciigrave{}\textasciigrave{}python\\
def similar\_elements(test\_tup1, test\_tup2):
\end{quote}

\noindent For \dataset{HumanEval Pro} and \dataset{MBPP Pro}, the new problem is posed as the task and the original function as a helper to write first. The prompt ends with the helper's signature, and the example calls shown for the new function are the assertions used to score it:

\begin{quote}\small\ttfamily\raggedright
**Problem:** Given a list of lists, write a function to find the shared elements across all the lists.\\[0.5em]
Write a function \textasciigrave{}shared\_elements(lists)\textasciigrave{}. First write a helper \textasciigrave{}similar\_elements(test\_tup1, test\_tup2)\textasciigrave{}: Write a function to find the shared elements from the given two lists.\\[0.5em]
Example calls:\\
- \textasciigrave{}shared\_elements([[1, 2, 3], [2, 3, 4], [3, 4, 5]])\textasciigrave{} returns \textasciigrave{}(3,)\textasciigrave{}\\
- \textasciigrave{}shared\_elements([[1, 2], [2, 3], [3, 4]])\textasciigrave{} returns \textasciigrave{}()\textasciigrave{}\\
- \textasciigrave{}shared\_elements([[1, 2, 3], [2, 3, 4], [3, 4, 5], [2, 3]])\textasciigrave{} returns \textasciigrave{}(3,)\textasciigrave{}\\
- \textasciigrave{}shared\_elements([[1, 2, 3], [1, 2, 3], [1, 2, 3]])\textasciigrave{} returns \textasciigrave{}(1, 2, 3)\textasciigrave{}\\
- \textasciigrave{}shared\_elements([])\textasciigrave{} returns \textasciigrave{}()\textasciigrave{}\\[0.5em]
**Solution:**\\
\textasciigrave{}\textasciigrave{}\textasciigrave{}python\\
def similar\_elements(test\_tup1, test\_tup2):
\end{quote}

The program we execute is the prompt's signature line and indentation followed by the generated completion. For \dataset{HumanEval+} and \dataset{MBPP+}, we keep the leading imports and the first top-level function and run the EvalPlus tests. For the Pro tasks, we keep everything up to the end of the last top-level function or class and run the benchmark's assertions on the new function. We execute each program in a sandbox with a 20-second timeout, and accept an answer if every test passes. pass@20 is defined as pass@8 above, with 20 answers per problem.

\subsection{Aggregation and Checkpoint Selection}
Our primary comparisons use the final checkpoint from each run.
Uniform rows show the mean and sample standard deviation of the absolute score across training seeds. Every method starts from the same initialization as Uniform for a given seed, so other rows in the main tables show paired differences: for each seed we subtract Uniform's score from the method's score, and report the mean $\pm$ sample standard deviation of these differences across seeds. Most conditions use three seeds (0--2).  Table colors show the mean difference on a shared scale from \textminus{}8 to +8 percentage points. The full tables (Appendix~\ref{app:full-tables}) give absolute scores for every seed.

\FloatBarrier
\section{Full Results Tables}\label{app:full-tables}
\begin{table}[p]
\centering
\caption{\textbf{Full results on \dclm.} Final-checkpoint scores (\%) are given for each training seed (0, 1 and 2) and as mean $\pm$ sample SD across seeds.}
\label{tab:dclm-rc-full}
\vspace{5pt}
\scriptsize
\setlength{\tabcolsep}{1pt}
\renewcommand{\arraystretch}{1.15}
\begin{tabular*}{\linewidth}{@{\extracolsep{\fill}}cccccccccc@{}}
\toprule
\multirow{2}{*}{Method} & \multirow{2}{*}{Seed} & \multicolumn{4}{c}{\model{Qwen3-0.6B}} & \multicolumn{4}{c}{\model{Qwen3-1.7B}} \\
\cmidrule(lr){3-6}\cmidrule(lr){7-10}
& & \dataset{ARC-Easy} & \dataset{PIQA} & \dataset{GSM8K} & \dataset{MATH-500} & \dataset{ARC-Easy} & \dataset{PIQA} & \dataset{GSM8K} & \dataset{MATH-500} \\
\midrule
\multirow{4}{*}{Uniform} & 0 & 46.5 & 61.0 & 12.2 & 10.6 & 49.7 & 62.9 & 13.3 & 8.8 \\
 & 1 & 45.8 & 61.3 & 13.5 & 10.6 & 48.8 & 63.5 & 11.7 & 10.2 \\
 & 2 & 46.4 & 62.3 & 12.3 & 11.4 & 49.5 & 63.8 & 12.6 & 9.4 \\
 & mean & \(46.2\)\sd{0.4} & \(61.5\)\sd{0.7} & \(12.7\)\sd{0.7} & \(10.9\)\sd{0.5} & \(49.3\)\sd{0.5} & \(63.4\)\sd{0.5} & \(12.5\)\sd{0.8} & \(9.5\)\sd{0.7} \\
\midrule
\multirow{4}{*}{Length + inter.} & 0 & 47.4 & 63.3 & 11.7 & 10.4 & 48.8 & 64.4 & 12.3 & 8.6 \\
 & 1 & 47.9 & 62.5 & 10.3 & 8.4 & 48.6 & 63.9 & 11.8 & 10.0 \\
 & 2 & 48.9 & 63.3 & 11.5 & 8.8 & 49.2 & 63.9 & 11.1 & 8.2 \\
 & mean & \(48.0\)\sd{0.8} & \(63.0\)\sd{0.5} & \(11.2\)\sd{0.7} & \(9.2\)\sd{1.1} & \(48.9\)\sd{0.3} & \(64.1\)\sd{0.3} & \(11.7\)\sd{0.6} & \(8.9\)\sd{0.9} \\
\addlinespace[3pt]
\multirow{4}{*}{Comp.} & 0 & 46.3 & 62.5 & 11.3 & 10.2 & 48.4 & 63.5 & 11.2 & 12.0 \\
 & 1 & 46.6 & 61.7 & 11.1 & 9.4 & 48.4 & 62.4 & 10.5 & 10.2 \\
 & 2 & 46.4 & 61.8 & 10.3 & 10.0 & 48.5 & 63.6 & 12.1 & 10.0 \\
 & mean & \(46.4\)\sd{0.2} & \(62.0\)\sd{0.4} & \(10.9\)\sd{0.5} & \(9.9\)\sd{0.4} & \(48.4\)\sd{0.1} & \(63.2\)\sd{0.7} & \(11.2\)\sd{0.8} & \(10.7\)\sd{1.1} \\
\addlinespace[3pt]
\multirow{4}{*}{Comp. + inter.} & 0 & 43.3 & 63.0 & 7.8 & 5.8 & 43.1 & 62.7 & 6.2 & 9.8 \\
 & 1 & 43.1 & 63.3 & 8.2 & 5.0 & 42.6 & 62.1 & 3.0 & 7.8 \\
 & 2 & 42.3 & 62.2 & 4.7 & 9.8 & 41.6 & 62.2 & 5.0 & 6.4 \\
 & mean & \(42.9\)\sd{0.6} & \(62.9\)\sd{0.6} & \(6.9\)\sd{1.9} & \(6.9\)\sd{2.6} & \(42.4\)\sd{0.7} & \(62.3\)\sd{0.3} & \(4.7\)\sd{1.6} & \(8.0\)\sd{1.7} \\
\addlinespace[3pt]
\multirow{4}{*}{PPL + linear} & 0 & 44.3 & 61.5 & 10.7 & 7.2 & 45.9 & 64.3 & 11.1 & 8.6 \\
 & 1 & 43.0 & 62.3 & 11.0 & 8.6 & 47.3 & 64.4 & 11.7 & 7.0 \\
 & 2 & 43.8 & 62.7 & 12.1 & 10.8 & 45.7 & 63.4 & 10.9 & 9.8 \\
 & mean & \(43.7\)\sd{0.7} & \(62.2\)\sd{0.6} & \(11.2\)\sd{0.7} & \(8.9\)\sd{1.8} & \(46.3\)\sd{0.8} & \(64.1\)\sd{0.5} & \(11.2\)\sd{0.4} & \(8.5\)\sd{1.4} \\
\addlinespace[3pt]
\multirow{4}{*}{PDPC} & 0 & 46.3 & 62.2 & 11.1 & 10.6 & 49.2 & 63.9 & 11.8 & 11.8 \\
 & 1 & 48.9 & 62.8 & 12.9 & 10.2 & 50.5 & 64.5 & 11.4 & 9.6 \\
 & 2 & 47.1 & 62.4 & 11.8 & 9.4 & 50.4 & 63.5 & 11.2 & 10.6 \\
 & mean & \(47.4\)\sd{1.3} & \(62.5\)\sd{0.3} & \(11.9\)\sd{0.9} & \(10.1\)\sd{0.6} & \(50.1\)\sd{0.7} & \(64.0\)\sd{0.5} & \(11.5\)\sd{0.3} & \(10.7\)\sd{1.1} \\
\bottomrule
\end{tabular*}
\end{table}

\begin{table}[p]
\centering
\caption{\textbf{Ordering signals and schedules on \megamathpp.} Final-checkpoint scores (\%) are given for each training seed (0, 1 and 2) and as mean $\pm$ sample SD across seeds.}
\label{tab:coremath-full}
\vspace{5pt}
\scriptsize
\setlength{\tabcolsep}{1pt}
\renewcommand{\arraystretch}{1.15}
\begin{tabular*}{\linewidth}{@{\extracolsep{\fill}}cccccccccc@{}}
\toprule
\multirow{3}{*}{Method} & \multirow{3}{*}{Seed} & \multicolumn{4}{c}{\model{Qwen3-0.6B}} & \multicolumn{4}{c}{\model{Qwen3-1.7B}} \\
\cmidrule(lr){3-6}\cmidrule(lr){7-10}
& & \multicolumn{2}{c}{\dataset{GSM8K}} & \multicolumn{2}{c}{\dataset{MATH-500}} & \multicolumn{2}{c}{\dataset{GSM8K}} & \multicolumn{2}{c}{\dataset{MATH-500}} \\
\cmidrule(lr){3-4}\cmidrule(lr){5-6}\cmidrule(lr){7-8}\cmidrule(lr){9-10}
& & avg@8 & pass@8 & avg@8 & pass@8 & avg@8 & pass@8 & avg@8 & pass@8 \\
\midrule
\multirow{4}{*}{Uniform} & 0 & 1.7 & 11.8 & 2.3 & 13.2 & 1.9 & 12.8 & 2.5 & 14.0 \\
 & 1 & 1.8 & 12.2 & 2.2 & 11.8 & 2.1 & 13.6 & 2.9 & 15.4 \\
 & 2 & 1.6 & 11.8 & 2.1 & 12.6 & 2.0 & 12.4 & 2.5 & 13.4 \\
 & mean & \(1.7\)\sd{0.1} & \(11.9\)\sd{0.3} & \(2.2\)\sd{0.1} & \(12.5\)\sd{0.7} & \(2.0\)\sd{0.1} & \(13.0\)\sd{0.6} & \(2.6\)\sd{0.2} & \(14.3\)\sd{1.0} \\
\midrule
\multirow{4}{*}{Length + inter.} & 0 & 2.3 & 14.1 & 3.6 & 16.8 & 3.1 & 17.9 & 4.0 & 18.4 \\
 & 1 & 2.3 & 15.1 & 3.5 & 18.0 & 2.8 & 16.5 & 3.7 & 17.8 \\
 & 2 & 2.6 & 15.9 & 3.3 & 18.2 & 2.4 & 14.8 & 3.7 & 19.8 \\
 & mean & \(2.4\)\sd{0.2} & \(15.0\)\sd{0.9} & \(3.5\)\sd{0.2} & \(17.7\)\sd{0.8} & \(2.8\)\sd{0.3} & \(16.4\)\sd{1.6} & \(3.8\)\sd{0.2} & \(18.7\)\sd{1.0} \\
\addlinespace[3pt]
\multirow{4}{*}{Comp.} & 0 & 1.9 & 13.6 & 2.8 & 15.6 & 2.5 & 14.3 & 3.8 & 18.2 \\
 & 1 & 2.2 & 13.7 & 3.2 & 17.0 & 2.3 & 14.5 & 3.1 & 16.2 \\
 & 2 & 1.6 & 11.1 & 2.8 & 15.2 & 2.4 & 14.8 & 3.7 & 18.4 \\
 & mean & \(1.9\)\sd{0.3} & \(12.8\)\sd{1.4} & \(2.9\)\sd{0.3} & \(15.9\)\sd{0.9} & \(2.4\)\sd{0.1} & \(14.5\)\sd{0.3} & \(3.5\)\sd{0.4} & \(17.6\)\sd{1.2} \\
\addlinespace[3pt]
\multirow{4}{*}{Comp. + inter.} & 0 & 3.0 & 17.1 & 4.0 & 20.2 & 3.5 & 18.7 & 4.3 & 19.8 \\
 & 1 & 3.0 & 17.5 & 4.5 & 19.6 & 3.1 & 16.8 & 5.2 & 21.8 \\
 & 2 & 2.9 & 16.9 & 4.5 & 19.6 & 3.9 & 21.3 & 4.4 & 19.0 \\
 & mean & \(3.0\)\sd{0.1} & \(17.2\)\sd{0.3} & \(4.3\)\sd{0.3} & \(19.8\)\sd{0.3} & \(3.5\)\sd{0.4} & \(18.9\)\sd{2.2} & \(4.7\)\sd{0.5} & \(20.2\)\sd{1.4} \\
\addlinespace[3pt]
\multirow{4}{*}{PPL + linear} & 0 & 1.8 & 12.1 & 3.1 & 16.8 & 1.7 & 11.7 & 2.9 & 15.4 \\
 & 1 & 1.8 & 12.3 & 2.5 & 14.2 & 2.3 & 15.0 & 2.4 & 12.8 \\
 & 2 & 1.8 & 11.7 & 2.5 & 15.0 & 2.1 & 14.3 & 3.3 & 16.4 \\
 & mean & \(1.8\)\sd{0.0} & \(12.0\)\sd{0.3} & \(2.7\)\sd{0.4} & \(15.3\)\sd{1.3} & \(2.1\)\sd{0.3} & \(13.6\)\sd{1.7} & \(2.8\)\sd{0.5} & \(14.9\)\sd{1.9} \\
\addlinespace[3pt]
\multirow{4}{*}{PDPC} & 0 & 1.8 & 12.1 & 2.1 & 11.2 & 2.0 & 12.7 & 2.8 & 15.0 \\
 & 1 & 1.8 & 11.4 & 2.4 & 14.8 & 2.2 & 13.9 & 3.0 & 16.8 \\
 & 2 & 1.8 & 12.5 & 2.3 & 13.6 & 1.9 & 13.1 & 2.6 & 14.8 \\
 & mean & \(1.8\)\sd{0.0} & \(12.0\)\sd{0.5} & \(2.3\)\sd{0.1} & \(13.2\)\sd{1.8} & \(2.0\)\sd{0.2} & \(13.2\)\sd{0.7} & \(2.8\)\sd{0.2} & \(15.5\)\sd{1.1} \\
\bottomrule
\end{tabular*}
\end{table}

\begin{table}[p]
\centering
\caption{\textbf{Ordering signals and schedules on \mathsynth (1BT).} Final-checkpoint scores (\%) are given for each training seed (0, 1 and 2) and as mean $\pm$ sample SD across seeds.}
\label{tab:g7-1bt-full}
\vspace{5pt}
\scriptsize
\setlength{\tabcolsep}{1pt}
\renewcommand{\arraystretch}{1.15}
\begin{tabular*}{\linewidth}{@{\extracolsep{\fill}}cccccccccc@{}}
\toprule
\multirow{3}{*}{Method} & \multirow{3}{*}{Seed} & \multicolumn{4}{c}{\model{Qwen3-0.6B}} & \multicolumn{4}{c}{\model{Qwen3-1.7B}} \\
\cmidrule(lr){3-6}\cmidrule(lr){7-10}
& & \multicolumn{2}{c}{\dataset{GSM8K}} & \multicolumn{2}{c}{\dataset{MATH-500}} & \multicolumn{2}{c}{\dataset{GSM8K}} & \multicolumn{2}{c}{\dataset{MATH-500}} \\
\cmidrule(lr){3-4}\cmidrule(lr){5-6}\cmidrule(lr){7-8}\cmidrule(lr){9-10}
& & avg@8 & pass@8 & avg@8 & pass@8 & avg@8 & pass@8 & avg@8 & pass@8 \\
\midrule
\multirow{4}{*}{Uniform} & 0 & 3.3 & 18.0 & 3.5 & 18.0 & 4.2 & 21.3 & 3.6 & 16.0 \\
 & 1 & 4.5 & 21.7 & 3.8 & 16.2 & 4.0 & 21.3 & 4.2 & 19.2 \\
 & 2 & 4.5 & 21.4 & 3.8 & 18.4 & 5.4 & 24.4 & 3.9 & 17.8 \\
 & mean & \(4.1\)\sd{0.7} & \(20.3\)\sd{2.1} & \(3.7\)\sd{0.2} & \(17.5\)\sd{1.2} & \(4.5\)\sd{0.7} & \(22.3\)\sd{1.8} & \(3.9\)\sd{0.3} & \(17.7\)\sd{1.6} \\
\midrule
\multirow{4}{*}{Length + inter.} & 0 & 4.9 & 22.5 & 3.5 & 17.2 & 7.5 & 28.7 & 5.3 & 21.8 \\
 & 1 & 3.0 & 17.9 & 3.5 & 17.6 & 4.7 & 22.7 & 5.0 & 20.0 \\
 & 2 & 5.6 & 24.9 & 3.7 & 16.2 & 7.0 & 26.2 & 5.2 & 20.4 \\
 & mean & \(4.5\)\sd{1.4} & \(21.8\)\sd{3.6} & \(3.5\)\sd{0.1} & \(17.0\)\sd{0.7} & \(6.4\)\sd{1.5} & \(25.9\)\sd{3.0} & \(5.2\)\sd{0.1} & \(20.7\)\sd{0.9} \\
\addlinespace[3pt]
\multirow{4}{*}{Comp.} & 0 & 5.0 & 22.3 & 3.9 & 18.0 & 6.4 & 27.4 & 5.2 & 20.2 \\
 & 1 & 5.5 & 25.6 & 3.8 & 16.4 & 5.3 & 25.1 & 5.3 & 22.0 \\
 & 2 & 4.8 & 23.2 & 2.9 & 13.4 & 3.7 & 19.3 & 2.0 & 12.2 \\
 & mean & \(5.1\)\sd{0.4} & \(23.7\)\sd{1.7} & \(3.5\)\sd{0.6} & \(15.9\)\sd{2.3} & \(5.1\)\sd{1.4} & \(23.9\)\sd{4.2} & \(4.2\)\sd{1.9} & \(18.1\)\sd{5.2} \\
\addlinespace[3pt]
\multirow{4}{*}{Comp. + inter.} & 0 & 6.5 & 24.3 & 4.0 & 18.2 & 6.5 & 25.3 & 4.7 & 20.2 \\
 & 1 & 2.4 & 13.5 & 4.5 & 17.4 & 7.0 & 25.7 & 5.3 & 22.8 \\
 & 2 & 1.7 & 9.7 & 3.0 & 14.6 & 6.7 & 24.4 & 4.9 & 20.4 \\
 & mean & \(3.5\)\sd{2.6} & \(15.8\)\sd{7.6} & \(3.8\)\sd{0.7} & \(16.7\)\sd{1.9} & \(6.7\)\sd{0.2} & \(25.1\)\sd{0.7} & \(5.0\)\sd{0.3} & \(21.1\)\sd{1.4} \\
\addlinespace[3pt]
\multirow{4}{*}{Rev. comp. + inter.} & 0 & 5.0 & 22.3 & 4.5 & 18.6 & 8.9 & 31.9 & 5.7 & 24.2 \\
 & 1 & 5.9 & 25.0 & 4.1 & 19.0 & 7.3 & 27.1 & 6.1 & 25.8 \\
 & 2 & 2.3 & 14.9 & 2.4 & 12.0 & 6.0 & 24.1 & 4.2 & 20.2 \\
 & mean & \(4.4\)\sd{1.9} & \(20.7\)\sd{5.3} & \(3.7\)\sd{1.1} & \(16.5\)\sd{3.9} & \(7.4\)\sd{1.4} & \(27.7\)\sd{3.9} & \(5.3\)\sd{1.0} & \(23.4\)\sd{2.9} \\
\addlinespace[3pt]
\multirow{4}{*}{PPL + linear} & 0 & 3.8 & 20.6 & 4.7 & 20.6 & 4.3 & 22.1 & 4.9 & 21.4 \\
 & 1 & 5.4 & 24.0 & 4.9 & 19.6 & 3.8 & 20.3 & 4.0 & 18.0 \\
 & 2 & 4.2 & 20.3 & 3.2 & 16.0 & 5.1 & 23.8 & 4.4 & 18.2 \\
 & mean & \(4.5\)\sd{0.9} & \(21.6\)\sd{2.0} & \(4.3\)\sd{0.9} & \(18.7\)\sd{2.4} & \(4.4\)\sd{0.7} & \(22.1\)\sd{1.7} & \(4.4\)\sd{0.5} & \(19.2\)\sd{1.9} \\
\midrule
\multirow{4}{*}{G1$\to$G7} & 0 & 6.9 & 27.7 & 4.8 & 21.6 & 7.5 & 28.9 & 6.2 & 24.0 \\
 & 1 & 5.5 & 24.6 & 3.8 & 17.0 & 5.9 & 25.0 & 7.3 & 25.8 \\
 & 2 & 5.3 & 24.2 & 5.1 & 21.2 & 8.1 & 30.3 & 6.5 & 24.8 \\
 & mean & \(5.9\)\sd{0.9} & \(25.5\)\sd{1.9} & \(4.5\)\sd{0.7} & \(19.9\)\sd{2.5} & \(7.2\)\sd{1.1} & \(28.1\)\sd{2.7} & \(6.7\)\sd{0.6} & \(24.9\)\sd{0.9} \\
\addlinespace[3pt]
\multirow{4}{*}{G7$\to$G1} & 0 & 4.8 & 22.7 & 3.1 & 16.4 & 5.2 & 24.0 & 3.1 & 13.4 \\
 & 1 & 3.8 & 20.5 & 2.7 & 13.4 & 5.0 & 23.0 & 2.5 & 14.0 \\
 & 2 & 4.5 & 21.8 & 2.8 & 13.6 & 5.9 & 25.7 & 3.8 & 18.0 \\
 & mean & \(4.4\)\sd{0.5} & \(21.7\)\sd{1.1} & \(2.9\)\sd{0.3} & \(14.5\)\sd{1.7} & \(5.3\)\sd{0.5} & \(24.2\)\sd{1.3} & \(3.1\)\sd{0.6} & \(15.1\)\sd{2.5} \\
\addlinespace[3pt]
\multirow{4}{*}{G1$\to$G7 + inter.} & 0 & 6.3 & 25.8 & 4.4 & 18.0 & 8.7 & 31.1 & 5.2 & 24.2 \\
 & 1 & 5.9 & 25.2 & 4.2 & 18.8 & 8.7 & 30.0 & 7.9 & 28.8 \\
 & 2 & 3.8 & 18.7 & 2.5 & 14.0 & 7.3 & 27.4 & 5.0 & 21.2 \\
 & mean & \(5.4\)\sd{1.3} & \(23.2\)\sd{4.0} & \(3.7\)\sd{1.1} & \(16.9\)\sd{2.6} & \(8.2\)\sd{0.8} & \(29.5\)\sd{1.9} & \(6.0\)\sd{1.7} & \(24.7\)\sd{3.8} \\
\addlinespace[3pt]
\multirow{4}{*}{G7$\to$G1 + inter.} & 0 & 6.0 & 25.4 & 4.2 & 17.6 & 5.1 & 23.1 & 4.8 & 21.0 \\
 & 1 & 4.9 & 22.2 & 4.2 & 20.2 & 4.6 & 22.1 & 4.8 & 19.6 \\
 & 2 & 2.8 & 16.2 & 3.9 & 17.0 & 5.2 & 24.0 & 5.0 & 20.4 \\
 & mean & \(4.6\)\sd{1.6} & \(21.3\)\sd{4.7} & \(4.1\)\sd{0.2} & \(18.3\)\sd{1.7} & \(5.0\)\sd{0.3} & \(23.1\)\sd{0.9} & \(4.9\)\sd{0.1} & \(20.3\)\sd{0.7} \\
\midrule
\multirow{4}{*}{G1$\to$G7 (100/0)} & 0 & 6.2 & 25.7 & 5.7 & 25.8 & 8.5 & 30.6 & 7.1 & 26.6 \\
 & 1 & 6.8 & 27.3 & 6.8 & 25.0 & 8.0 & 29.2 & 5.0 & 21.8 \\
 & 2 & 5.6 & 24.0 & 5.6 & 23.4 & 6.3 & 25.1 & 6.4 & 24.0 \\
 & mean & \(6.2\)\sd{0.6} & \(25.7\)\sd{1.6} & \(6.0\)\sd{0.7} & \(24.7\)\sd{1.2} & \(7.6\)\sd{1.2} & \(28.3\)\sd{2.8} & \(6.2\)\sd{1.1} & \(24.1\)\sd{2.4} \\
\addlinespace[3pt]
\multirow{4}{*}{G7$\to$G1 (100/0)} & 0 & 4.1 & 20.4 & 2.9 & 12.6 & 2.8 & 14.9 & 2.4 & 11.4 \\
 & 1 & 3.8 & 19.3 & 2.4 & 13.4 & 3.5 & 19.4 & 2.2 & 12.4 \\
 & 2 & 3.3 & 15.8 & 2.3 & 12.4 & 4.6 & 20.7 & 3.8 & 17.8 \\
 & mean & \(3.7\)\sd{0.4} & \(18.5\)\sd{2.4} & \(2.5\)\sd{0.3} & \(12.8\)\sd{0.5} & \(3.6\)\sd{0.9} & \(18.3\)\sd{3.0} & \(2.8\)\sd{0.9} & \(13.9\)\sd{3.4} \\
\addlinespace[3pt]
\multirow{4}{*}{G1$\to$G7 + inter. (100/0)} & 0 & 4.7 & 22.1 & 5.2 & 20.6 & 5.4 & 23.3 & 5.2 & 20.2 \\
 & 1 & 4.7 & 22.3 & 5.1 & 20.6 & 5.3 & 23.2 & 5.7 & 22.8 \\
 & 2 & 5.2 & 23.2 & 3.4 & 15.6 & 4.1 & 21.3 & 3.9 & 18.4 \\
 & mean & \(4.9\)\sd{0.3} & \(22.5\)\sd{0.6} & \(4.6\)\sd{1.0} & \(18.9\)\sd{2.9} & \(4.9\)\sd{0.8} & \(22.6\)\sd{1.1} & \(4.9\)\sd{0.9} & \(20.5\)\sd{2.2} \\
\addlinespace[3pt]
\multirow{4}{*}{G7$\to$G1 + inter. (100/0)} & 0 & 5.3 & 22.7 & 4.9 & 21.6 & 6.5 & 27.4 & 5.2 & 21.8 \\
 & 1 & 6.2 & 26.7 & 3.7 & 16.2 & 6.4 & 26.8 & 4.5 & 20.6 \\
 & 2 & 5.3 & 23.4 & 4.0 & 15.0 & 5.7 & 25.2 & 4.7 & 20.2 \\
 & mean & \(5.6\)\sd{0.5} & \(24.2\)\sd{2.2} & \(4.2\)\sd{0.6} & \(17.6\)\sd{3.5} & \(6.2\)\sd{0.4} & \(26.5\)\sd{1.1} & \(4.8\)\sd{0.4} & \(20.9\)\sd{0.8} \\
\bottomrule
\end{tabular*}
\end{table}

\begin{table}[p]
\centering
\caption{\textbf{Full scores on \mathsynth at 10BT, both model sizes.} Final-checkpoint scores (\%) are given for each training seed and as mean $\pm$ sample SD across seeds. Seeds 0--2 cover every method; for Uniform and G1$\to$G7 at \model{Qwen3-1.7B}, seeds 3--5 add both avg@8 and pass@8, so those means use six seeds.}
\label{tab:g7-10bt-full}
\vspace{5pt}
\scriptsize
\setlength{\tabcolsep}{1pt}
\renewcommand{\arraystretch}{1.15}
\begin{tabular*}{\linewidth}{@{\extracolsep{\fill}}cccccccccc@{}}
\toprule
\multirow{3}{*}{Method} & \multirow{3}{*}{Seed} & \multicolumn{4}{c}{\model{Qwen3-0.6B}} & \multicolumn{4}{c}{\model{Qwen3-1.7B}} \\
\cmidrule(lr){3-6}\cmidrule(lr){7-10}
& & \multicolumn{2}{c}{\dataset{GSM8K}} & \multicolumn{2}{c}{\dataset{MATH-500}} & \multicolumn{2}{c}{\dataset{GSM8K}} & \multicolumn{2}{c}{\dataset{MATH-500}} \\
\cmidrule(lr){3-4}\cmidrule(lr){5-6}\cmidrule(lr){7-8}\cmidrule(lr){9-10}
& & avg@8 & pass@8 & avg@8 & pass@8 & avg@8 & pass@8 & avg@8 & pass@8 \\
\midrule
\multirow{7}{*}{Uniform} & 0 & 21.1 & 52.5 & 16.5 & 43.4 & 29.1 & 59.4 & 21.7 & 46.6 \\
 & 1 & 23.0 & 53.1 & 18.2 & 44.8 & 29.5 & 60.0 & 21.7 & 48.2 \\
 & 2 & 20.7 & 50.0 & 15.3 & 39.0 & 27.2 & 57.8 & 19.9 & 44.4 \\
 & 3 & -- & -- & -- & -- & 28.7 & 61.1 & 21.7 & 48.4 \\
 & 4 & -- & -- & -- & -- & 28.8 & 59.4 & 22.7 & 50.0 \\
 & 5 & -- & -- & -- & -- & 32.0 & 61.3 & 22.8 & 47.6 \\
 & mean & \(21.6\)\sd{1.2} & \(51.9\)\sd{1.6} & \(16.7\)\sd{1.4} & \(42.4\)\sd{3.0} & \(29.2\)\sd{1.6} & \(59.8\)\sd{1.3} & \(21.8\)\sd{1.0} & \(47.5\)\sd{1.9} \\
\midrule
\multirow{4}{*}{Comp. + inter.} & 0 & 25.2 & 56.9 & 15.9 & 42.8 & 34.0 & 65.3 & 22.0 & 48.4 \\
 & 1 & 26.7 & 57.3 & 19.1 & 44.0 & 31.9 & 64.4 & 22.7 & 50.6 \\
 & 2 & 28.6 & 58.9 & 20.5 & 44.0 & 23.1 & 57.9 & 20.7 & 48.4 \\
 & mean & \(26.8\)\sd{1.7} & \(57.7\)\sd{1.0} & \(18.5\)\sd{2.4} & \(43.6\)\sd{0.7} & \(29.7\)\sd{5.8} & \(62.5\)\sd{4.0} & \(21.8\)\sd{1.0} & \(49.1\)\sd{1.3} \\
\midrule
\multirow{7}{*}{G1$\to$G7} & 0 & 26.4 & 58.0 & 21.1 & 49.2 & 27.6 & 60.0 & 25.9 & 54.4 \\
 & 1 & 23.8 & 55.6 & 19.1 & 48.0 & 32.5 & 63.0 & 26.2 & 54.2 \\
 & 2 & 15.9 & 50.9 & 19.3 & 48.0 & 30.2 & 62.8 & 22.7 & 50.8 \\
 & 3 & -- & -- & -- & -- & 32.1 & 65.7 & 25.4 & 53.6 \\
 & 4 & -- & -- & -- & -- & 31.4 & 62.5 & 24.2 & 50.8 \\
 & 5 & -- & -- & -- & -- & 35.0 & 66.0 & 25.4 & 51.8 \\
 & mean & \(22.0\)\sd{5.5} & \(54.8\)\sd{3.6} & \(19.8\)\sd{1.1} & \(48.4\)\sd{0.7} & \(31.5\)\sd{2.4} & \(63.3\)\sd{2.2} & \(25.0\)\sd{1.3} & \(52.6\)\sd{1.7} \\
\addlinespace[3pt]
\multirow{4}{*}{G1$\to$G7 + inter.} & 0 & 27.6 & 58.2 & 20.0 & 45.4 & 30.9 & 61.3 & 24.5 & 49.8 \\
 & 1 & 26.8 & 57.5 & 17.2 & 42.2 & 37.0 & 67.9 & 25.4 & 52.8 \\
 & 2 & 22.4 & 53.1 & 19.6 & 45.6 & 26.5 & 60.3 & 21.5 & 48.4 \\
 & mean & \(25.6\)\sd{2.8} & \(56.3\)\sd{2.8} & \(18.9\)\sd{1.5} & \(44.4\)\sd{1.9} & \(31.5\)\sd{5.3} & \(63.2\)\sd{4.1} & \(23.8\)\sd{2.0} & \(50.3\)\sd{2.2} \\
\midrule
\multirow{4}{*}{Uniform ending} & 0 & 24.5 & 56.9 & 18.5 & 44.2 & 31.8 & 63.1 & 24.4 & 51.4 \\
 & 1 & 27.9 & 58.5 & 19.9 & 43.6 & 33.8 & 64.5 & 23.1 & 48.4 \\
 & 2 & 25.3 & 54.8 & 19.0 & 44.6 & 33.0 & 60.7 & 24.2 & 50.4 \\
 & mean & \(25.9\)\sd{1.8} & \(56.7\)\sd{1.9} & \(19.2\)\sd{0.7} & \(44.1\)\sd{0.5} & \(32.8\)\sd{1.0} & \(62.7\)\sd{2.0} & \(23.9\)\sd{0.7} & \(50.1\)\sd{1.5} \\
\bottomrule
\end{tabular*}
\end{table}

\begin{table}[p]
\centering
\caption{\textbf{Intermediate-checkpoint scores on \mathsynth: \model{Qwen3-0.6B}, GSM8K.} Absolute avg@8 and pass@8 (\%) for each seed and mean $\pm$ sample SD. avg@8 is the mean correctness across eight responses per problem. GSM8K uses flexible matching; MATH-500 uses Math-Verify. The 2/4/6/8BT columns use steps 15,259/30,518/45,776/61,035. Uniform ending uses the nearest retained checkpoints, at 2.032/3.998/6.029/8.000BT (steps 15,500/30,500/46,000/61,035). All methods use seeds 0--2. Final 10BT scores appear in Table~\ref{tab:g7-10bt-full}.}
\label{tab:g7-checkpoints-qwen06b-gsm8k}
\vspace{5pt}
\scriptsize
\setlength{\tabcolsep}{1pt}
\renewcommand{\arraystretch}{1.15}
\begin{tabular*}{\linewidth}{@{\extracolsep{\fill}}cccccccccc@{}}
\toprule
\multirow{2}{*}{Method} & \multirow{2}{*}{Seed} & \multicolumn{2}{c}{2BT} & \multicolumn{2}{c}{4BT} & \multicolumn{2}{c}{6BT} & \multicolumn{2}{c}{8BT} \\
\cmidrule(lr){3-4}\cmidrule(lr){5-6}\cmidrule(lr){7-8}\cmidrule(lr){9-10}
& & avg@8 & pass@8 & avg@8 & pass@8 & avg@8 & pass@8 & avg@8 & pass@8 \\
\midrule
\multirow{4}{*}{Uniform} & 0 & 3.6 & 19.7 & 5.8 & 24.9 & 8.7 & 31.3 & 8.5 & 32.0 \\
 & 1 & 5.0 & 22.4 & 7.4 & 28.8 & 9.9 & 33.1 & 10.2 & 35.6 \\
 & 2 & 4.5 & 20.8 & 8.5 & 31.2 & 7.0 & 29.2 & 5.5 & 24.7 \\
 & mean & \(4.4\)\sd{0.7} & \(21.0\)\sd{1.3} & \(7.2\)\sd{1.4} & \(28.3\)\sd{3.2} & \(8.5\)\sd{1.4} & \(31.2\)\sd{2.0} & \(8.1\)\sd{2.4} & \(30.8\)\sd{5.6} \\
\midrule
\multirow{4}{*}{Comp. + inter.} & 0 & 4.2 & 20.8 & 10.9 & 37.6 & 12.4 & 37.6 & 11.8 & 37.5 \\
 & 1 & 4.8 & 24.3 & 13.1 & 39.0 & 12.5 & 37.2 & 10.8 & 36.9 \\
 & 2 & 2.3 & 14.5 & 11.1 & 34.7 & 8.6 & 31.7 & 13.0 & 42.3 \\
 & mean & \(3.7\)\sd{1.3} & \(19.8\)\sd{5.0} & \(11.7\)\sd{1.2} & \(37.1\)\sd{2.2} & \(11.1\)\sd{2.2} & \(35.5\)\sd{3.3} & \(11.9\)\sd{1.1} & \(38.9\)\sd{2.9} \\
\midrule
\multirow{4}{*}{G1$\to$G7} & 0 & 4.0 & 20.1 & 3.3 & 18.5 & 7.7 & 31.2 & 6.8 & 28.0 \\
 & 1 & 4.4 & 19.9 & 5.4 & 22.5 & 9.1 & 30.8 & 12.0 & 37.0 \\
 & 2 & 4.7 & 21.2 & 7.2 & 25.5 & 5.7 & 26.2 & 13.2 & 39.9 \\
 & mean & \(4.4\)\sd{0.3} & \(20.4\)\sd{0.7} & \(5.3\)\sd{2.0} & \(22.2\)\sd{3.5} & \(7.5\)\sd{1.7} & \(29.4\)\sd{2.8} & \(10.6\)\sd{3.4} & \(35.0\)\sd{6.2} \\
\midrule
\multirow{4}{*}{G1$\to$G7 + inter.} & 0 & 6.7 & 27.5 & 8.2 & 29.6 & 13.5 & 42.2 & 11.2 & 33.4 \\
 & 1 & 6.5 & 26.0 & 9.5 & 31.2 & 12.8 & 39.3 & 11.4 & 36.8 \\
 & 2 & 3.8 & 19.6 & 7.6 & 29.0 & 13.0 & 36.8 & 11.3 & 36.3 \\
 & mean & \(5.7\)\sd{1.6} & \(24.4\)\sd{4.2} & \(8.4\)\sd{1.0} & \(30.0\)\sd{1.1} & \(13.1\)\sd{0.3} & \(39.4\)\sd{2.7} & \(11.3\)\sd{0.1} & \(35.5\)\sd{1.8} \\
\midrule
\multirow{4}{*}{Uniform ending} & 0 & 4.1 & 18.6 & 5.6 & 24.9 & 8.4 & 31.1 & 13.7 & 39.9 \\
 & 1 & 3.8 & 18.2 & 5.0 & 23.8 & 5.8 & 25.6 & 12.0 & 37.0 \\
 & 2 & 4.9 & 22.3 & 7.9 & 29.0 & 7.8 & 30.1 & 13.4 & 39.7 \\
 & mean & \(4.2\)\sd{0.5} & \(19.7\)\sd{2.3} & \(6.2\)\sd{1.5} & \(25.9\)\sd{2.8} & \(7.3\)\sd{1.3} & \(28.9\)\sd{2.9} & \(13.0\)\sd{0.9} & \(38.8\)\sd{1.6} \\
\bottomrule
\end{tabular*}
\end{table}

\begin{table}[p]
\centering
\caption{\textbf{Intermediate-checkpoint scores on \mathsynth: \model{Qwen3-0.6B}, MATH-500.} Absolute avg@8 and pass@8 (\%) for each seed and mean $\pm$ sample SD. avg@8 is the mean correctness across eight responses per problem. GSM8K uses flexible matching; MATH-500 uses Math-Verify. The 2/4/6/8BT columns use steps 15,259/30,518/45,776/61,035. Uniform ending uses the nearest retained checkpoints, at 2.032/3.998/6.029/8.000BT (steps 15,500/30,500/46,000/61,035). All methods use seeds 0--2. Final 10BT scores appear in Table~\ref{tab:g7-10bt-full}.}
\label{tab:g7-checkpoints-qwen06b-math-500}
\vspace{5pt}
\scriptsize
\setlength{\tabcolsep}{1pt}
\renewcommand{\arraystretch}{1.15}
\begin{tabular*}{\linewidth}{@{\extracolsep{\fill}}cccccccccc@{}}
\toprule
\multirow{2}{*}{Method} & \multirow{2}{*}{Seed} & \multicolumn{2}{c}{2BT} & \multicolumn{2}{c}{4BT} & \multicolumn{2}{c}{6BT} & \multicolumn{2}{c}{8BT} \\
\cmidrule(lr){3-4}\cmidrule(lr){5-6}\cmidrule(lr){7-8}\cmidrule(lr){9-10}
& & avg@8 & pass@8 & avg@8 & pass@8 & avg@8 & pass@8 & avg@8 & pass@8 \\
\midrule
\multirow{4}{*}{Uniform} & 0 & 2.5 & 13.8 & 4.1 & 19.8 & 5.3 & 22.2 & 7.5 & 27.0 \\
 & 1 & 2.7 & 14.6 & 6.2 & 23.2 & 6.4 & 23.0 & 7.0 & 24.2 \\
 & 2 & 3.8 & 18.6 & 5.3 & 21.8 & 7.4 & 26.0 & 4.0 & 18.2 \\
 & mean & \(3.0\)\sd{0.7} & \(15.7\)\sd{2.6} & \(5.2\)\sd{1.0} & \(21.6\)\sd{1.7} & \(6.4\)\sd{1.1} & \(23.7\)\sd{2.0} & \(6.2\)\sd{1.9} & \(23.1\)\sd{4.5} \\
\midrule
\multirow{4}{*}{Comp. + inter.} & 0 & 4.0 & 19.4 & 7.4 & 26.8 & 8.3 & 30.2 & 9.6 & 29.4 \\
 & 1 & 5.4 & 21.6 & 8.0 & 25.2 & 8.9 & 28.4 & 7.2 & 26.8 \\
 & 2 & 3.7 & 18.8 & 9.0 & 30.6 & 9.1 & 27.4 & 10.0 & 30.6 \\
 & mean & \(4.4\)\sd{0.9} & \(19.9\)\sd{1.5} & \(8.1\)\sd{0.8} & \(27.5\)\sd{2.8} & \(8.8\)\sd{0.4} & \(28.7\)\sd{1.4} & \(8.9\)\sd{1.5} & \(28.9\)\sd{1.9} \\
\midrule
\multirow{4}{*}{G1$\to$G7} & 0 & 2.5 & 13.2 & 2.9 & 14.6 & 5.4 & 22.8 & 9.7 & 30.2 \\
 & 1 & 2.4 & 12.6 & 2.8 & 14.0 & 5.5 & 19.4 & 9.6 & 30.6 \\
 & 2 & 2.4 & 14.2 & 3.1 & 13.6 & 5.5 & 20.2 & 10.3 & 30.2 \\
 & mean & \(2.4\)\sd{0.1} & \(13.3\)\sd{0.8} & \(2.9\)\sd{0.2} & \(14.1\)\sd{0.5} & \(5.5\)\sd{0.1} & \(20.8\)\sd{1.8} & \(9.8\)\sd{0.4} & \(30.3\)\sd{0.2} \\
\midrule
\multirow{4}{*}{G1$\to$G7 + inter.} & 0 & 4.0 & 20.0 & 5.8 & 23.0 & 8.7 & 30.2 & 8.3 & 30.6 \\
 & 1 & 3.6 & 17.0 & 6.6 & 26.2 & 8.1 & 28.8 & 7.2 & 27.0 \\
 & 2 & 3.0 & 16.8 & 7.8 & 25.6 & 7.5 & 27.4 & 9.4 & 32.2 \\
 & mean & \(3.5\)\sd{0.5} & \(17.9\)\sd{1.8} & \(6.7\)\sd{1.0} & \(24.9\)\sd{1.7} & \(8.1\)\sd{0.6} & \(28.8\)\sd{1.4} & \(8.3\)\sd{1.1} & \(29.9\)\sd{2.7} \\
\midrule
\multirow{4}{*}{Uniform ending} & 0 & 3.2 & 18.2 & 3.2 & 14.6 & 6.8 & 23.4 & 10.6 & 34.4 \\
 & 1 & 2.4 & 14.0 & 3.4 & 15.6 & 6.3 & 25.0 & 9.4 & 34.4 \\
 & 2 & 2.2 & 13.4 & 4.9 & 18.4 & 9.0 & 27.8 & 12.4 & 34.4 \\
 & mean & \(2.6\)\sd{0.5} & \(15.2\)\sd{2.6} & \(3.8\)\sd{0.9} & \(16.2\)\sd{2.0} & \(7.3\)\sd{1.4} & \(25.4\)\sd{2.2} & \(10.8\)\sd{1.5} & \(34.4\)\sd{0.0} \\
\bottomrule
\end{tabular*}
\end{table}

\begin{table}[p]
\centering
\caption{\textbf{Intermediate-checkpoint scores on \mathsynth: \model{Qwen3-1.7B}, GSM8K.} Absolute avg@8 and pass@8 (\%) for each seed and mean $\pm$ sample SD. avg@8 is the mean correctness across eight responses per problem. GSM8K uses flexible matching; MATH-500 uses Math-Verify. The 2/4/6/8BT columns use steps 15,259/30,518/45,776/61,035. Uniform ending uses the nearest retained checkpoints, at 2.032/3.998/6.029/8.000BT (steps 15,500/30,500/46,000/61,035). Uniform and G1$\to$G7 include seeds 0--5; other methods use seeds 0--2. Final 10BT scores appear in Table~\ref{tab:g7-10bt-full}.}
\label{tab:g7-checkpoints-qwen17b-gsm8k}
\vspace{5pt}
\scriptsize
\setlength{\tabcolsep}{1pt}
\renewcommand{\arraystretch}{1.15}
\begin{tabular*}{\linewidth}{@{\extracolsep{\fill}}cccccccccc@{}}
\toprule
\multirow{2}{*}{Method} & \multirow{2}{*}{Seed} & \multicolumn{2}{c}{2BT} & \multicolumn{2}{c}{4BT} & \multicolumn{2}{c}{6BT} & \multicolumn{2}{c}{8BT} \\
\cmidrule(lr){3-4}\cmidrule(lr){5-6}\cmidrule(lr){7-8}\cmidrule(lr){9-10}
& & avg@8 & pass@8 & avg@8 & pass@8 & avg@8 & pass@8 & avg@8 & pass@8 \\
\midrule
\multirow{7}{*}{Uniform} & 0 & 6.3 & 26.4 & 8.3 & 29.6 & 11.0 & 35.7 & 11.5 & 37.3 \\
 & 1 & 7.6 & 28.4 & 11.6 & 37.7 & 13.1 & 37.5 & 13.9 & 40.9 \\
 & 2 & 6.4 & 24.8 & 8.8 & 32.2 & 9.2 & 34.5 & 8.6 & 32.3 \\
 & 3 & 6.7 & 26.5 & 9.5 & 32.4 & 14.8 & 41.0 & 5.8 & 27.9 \\
 & 4 & 6.9 & 28.0 & 9.3 & 31.3 & 11.1 & 35.7 & 12.3 & 36.2 \\
 & 5 & 7.2 & 27.4 & 9.4 & 31.9 & 12.6 & 39.7 & 15.4 & 40.6 \\
 & mean & \(6.9\)\sd{0.5} & \(26.9\)\sd{1.3} & \(9.5\)\sd{1.2} & \(32.5\)\sd{2.7} & \(12.0\)\sd{2.0} & \(37.4\)\sd{2.6} & \(11.2\)\sd{3.5} & \(35.9\)\sd{5.0} \\
\midrule
\multirow{4}{*}{Comp. + inter.} & 0 & 7.4 & 26.9 & 13.9 & 40.2 & 8.9 & 34.3 & 13.4 & 43.0 \\
 & 1 & 6.5 & 25.8 & 11.8 & 38.1 & 17.7 & 45.2 & 17.6 & 46.4 \\
 & 2 & 3.4 & 19.9 & 12.3 & 37.1 & 9.3 & 33.8 & 12.8 & 40.3 \\
 & mean & \(5.8\)\sd{2.1} & \(24.2\)\sd{3.7} & \(12.7\)\sd{1.1} & \(38.4\)\sd{1.6} & \(12.0\)\sd{5.0} & \(37.8\)\sd{6.4} & \(14.6\)\sd{2.6} & \(43.2\)\sd{3.1} \\
\midrule
\multirow{7}{*}{G1$\to$G7} & 0 & 4.6 & 20.7 & 4.5 & 23.0 & 12.3 & 38.7 & 14.0 & 38.9 \\
 & 1 & 4.2 & 19.7 & 6.3 & 26.8 & 11.9 & 35.6 & 14.1 & 41.9 \\
 & 2 & 4.1 & 21.0 & 5.6 & 25.0 & 7.8 & 28.6 & 9.9 & 35.4 \\
 & 3 & 5.1 & 22.3 & 5.3 & 23.8 & 13.5 & 38.0 & 16.0 & 43.1 \\
 & 4 & 6.4 & 25.6 & 8.4 & 30.3 & 14.6 & 39.3 & 14.1 & 40.0 \\
 & 5 & 6.5 & 27.0 & 7.6 & 29.5 & 18.9 & 45.4 & 14.4 & 39.3 \\
 & mean & \(5.2\)\sd{1.1} & \(22.7\)\sd{2.9} & \(6.3\)\sd{1.5} & \(26.4\)\sd{3.0} & \(13.2\)\sd{3.6} & \(37.6\)\sd{5.5} & \(13.8\)\sd{2.0} & \(39.8\)\sd{2.7} \\
\midrule
\multirow{4}{*}{G1$\to$G7 + inter.} & 0 & 8.6 & 31.5 & 8.9 & 33.3 & 15.7 & 41.1 & 15.3 & 41.4 \\
 & 1 & 9.1 & 32.3 & 16.2 & 44.0 & 11.6 & 39.7 & 13.3 & 40.9 \\
 & 2 & 7.6 & 28.9 & 11.8 & 39.0 & 11.5 & 37.0 & 10.9 & 37.1 \\
 & mean & \(8.4\)\sd{0.7} & \(30.9\)\sd{1.8} & \(12.3\)\sd{3.7} & \(38.8\)\sd{5.4} & \(12.9\)\sd{2.4} & \(39.3\)\sd{2.1} & \(13.2\)\sd{2.2} & \(39.8\)\sd{2.4} \\
\midrule
\multirow{4}{*}{Uniform ending} & 0 & 5.5 & 22.6 & 10.6 & 35.0 & 13.5 & 40.6 & 16.9 & 45.9 \\
 & 1 & 5.5 & 23.7 & 7.1 & 28.5 & 12.7 & 36.8 & 15.1 & 40.4 \\
 & 2 & 6.1 & 25.4 & 8.9 & 30.6 & 10.1 & 34.5 & 13.9 & 41.2 \\
 & mean & \(5.7\)\sd{0.4} & \(23.9\)\sd{1.4} & \(8.9\)\sd{1.8} & \(31.3\)\sd{3.3} & \(12.1\)\sd{1.8} & \(37.3\)\sd{3.1} & \(15.3\)\sd{1.5} & \(42.5\)\sd{3.0} \\
\bottomrule
\end{tabular*}
\end{table}

\begin{table}[p]
\centering
\caption{\textbf{Intermediate-checkpoint scores on \mathsynth: \model{Qwen3-1.7B}, MATH-500.} Absolute avg@8 and pass@8 (\%) for each seed and mean $\pm$ sample SD. avg@8 is the mean correctness across eight responses per problem. GSM8K uses flexible matching; MATH-500 uses Math-Verify. The 2/4/6/8BT columns use steps 15,259/30,518/45,776/61,035. Uniform ending uses the nearest retained checkpoints, at 2.032/3.998/6.029/8.000BT (steps 15,500/30,500/46,000/61,035). Uniform and G1$\to$G7 include seeds 0--5; other methods use seeds 0--2. Final 10BT scores appear in Table~\ref{tab:g7-10bt-full}.}
\label{tab:g7-checkpoints-qwen17b-math-500}
\vspace{5pt}
\scriptsize
\setlength{\tabcolsep}{1pt}
\renewcommand{\arraystretch}{1.15}
\begin{tabular*}{\linewidth}{@{\extracolsep{\fill}}cccccccccc@{}}
\toprule
\multirow{2}{*}{Method} & \multirow{2}{*}{Seed} & \multicolumn{2}{c}{2BT} & \multicolumn{2}{c}{4BT} & \multicolumn{2}{c}{6BT} & \multicolumn{2}{c}{8BT} \\
\cmidrule(lr){3-4}\cmidrule(lr){5-6}\cmidrule(lr){7-8}\cmidrule(lr){9-10}
& & avg@8 & pass@8 & avg@8 & pass@8 & avg@8 & pass@8 & avg@8 & pass@8 \\
\midrule
\multirow{7}{*}{Uniform} & 0 & 3.3 & 15.0 & 5.5 & 20.6 & 7.8 & 27.6 & 8.6 & 27.6 \\
 & 1 & 6.0 & 24.2 & 6.4 & 23.4 & 7.3 & 27.4 & 8.9 & 28.6 \\
 & 2 & 5.3 & 20.6 & 6.8 & 26.0 & 8.3 & 27.4 & 8.1 & 28.4 \\
 & 3 & 4.9 & 20.6 & 6.3 & 23.2 & 9.3 & 29.0 & 8.7 & 27.0 \\
 & 4 & 5.8 & 22.0 & 5.7 & 23.0 & 8.2 & 29.2 & 9.0 & 28.6 \\
 & 5 & 5.0 & 21.2 & 7.1 & 25.0 & 10.3 & 31.6 & 10.4 & 31.4 \\
 & mean & \(5.1\)\sd{1.0} & \(20.6\)\sd{3.1} & \(6.3\)\sd{0.6} & \(23.5\)\sd{1.9} & \(8.5\)\sd{1.1} & \(28.7\)\sd{1.6} & \(9.0\)\sd{0.8} & \(28.6\)\sd{1.5} \\
\midrule
\multirow{4}{*}{Comp. + inter.} & 0 & 5.0 & 20.6 & 8.9 & 28.8 & 11.1 & 33.4 & 9.8 & 33.0 \\
 & 1 & 6.4 & 24.6 & 8.7 & 28.4 & 10.6 & 32.0 & 8.8 & 28.4 \\
 & 2 & 4.3 & 21.0 & 9.4 & 27.8 & 8.6 & 29.2 & 9.8 & 33.4 \\
 & mean & \(5.2\)\sd{1.1} & \(22.1\)\sd{2.2} & \(9.0\)\sd{0.3} & \(28.3\)\sd{0.5} & \(10.1\)\sd{1.3} & \(31.5\)\sd{2.1} & \(9.5\)\sd{0.5} & \(31.6\)\sd{2.8} \\
\midrule
\multirow{7}{*}{G1$\to$G7} & 0 & 2.6 & 14.0 & 3.7 & 18.8 & 8.5 & 24.6 & 12.3 & 34.8 \\
 & 1 & 2.7 & 14.8 & 3.0 & 14.2 & 7.5 & 24.2 & 11.2 & 31.4 \\
 & 2 & 1.8 & 12.0 & 2.9 & 14.6 & 6.4 & 22.4 & 10.9 & 31.8 \\
 & 3 & 3.0 & 16.8 & 3.5 & 18.8 & 8.5 & 26.6 & 11.1 & 31.4 \\
 & 4 & 3.9 & 16.6 & 4.8 & 19.0 & 6.6 & 25.0 & 12.2 & 32.8 \\
 & 5 & 2.7 & 13.6 & 4.7 & 20.6 & 8.5 & 26.6 & 12.0 & 33.4 \\
 & mean & \(2.8\)\sd{0.7} & \(14.6\)\sd{1.8} & \(3.7\)\sd{0.8} & \(17.7\)\sd{2.6} & \(7.7\)\sd{1.0} & \(24.9\)\sd{1.6} & \(11.6\)\sd{0.6} & \(32.6\)\sd{1.3} \\
\midrule
\multirow{4}{*}{G1$\to$G7 + inter.} & 0 & 5.8 & 20.8 & 7.1 & 27.0 & 10.0 & 31.6 & 11.0 & 34.8 \\
 & 1 & 6.7 & 27.4 & 10.2 & 31.4 & 10.8 & 33.2 & 11.4 & 36.0 \\
 & 2 & 6.0 & 25.2 & 10.4 & 32.2 & 9.0 & 30.4 & 11.8 & 34.2 \\
 & mean & \(6.2\)\sd{0.5} & \(24.5\)\sd{3.4} & \(9.2\)\sd{1.9} & \(30.2\)\sd{2.8} & \(9.9\)\sd{0.9} & \(31.7\)\sd{1.4} & \(11.4\)\sd{0.4} & \(35.0\)\sd{0.9} \\
\midrule
\multirow{4}{*}{Uniform ending} & 0 & 2.5 & 14.0 & 6.2 & 23.4 & 10.1 & 31.4 & 12.4 & 36.8 \\
 & 1 & 3.6 & 18.0 & 5.3 & 22.0 & 9.3 & 31.4 & 11.3 & 33.6 \\
 & 2 & 3.6 & 16.8 & 4.6 & 17.8 & 11.0 & 31.4 & 13.2 & 38.4 \\
 & mean & \(3.2\)\sd{0.7} & \(16.3\)\sd{2.1} & \(5.4\)\sd{0.8} & \(21.1\)\sd{2.9} & \(10.1\)\sd{0.9} & \(31.4\)\sd{0.0} & \(12.3\)\sd{0.9} & \(36.3\)\sd{2.4} \\
\bottomrule
\end{tabular*}
\end{table}

\begin{table}[p]
\centering
\caption{\textbf{Grade order raises \dataset{MATH-500} pass@8 at every difficulty level, at both sizes.} Final checkpoint of the 10BT runs (76,294 updates). Math-Verify pass@8 (\%) by \dataset{MATH-500} difficulty level, for each training seed (0, 1 and 2) and as mean $\pm$ sample SD across seeds; $n$ is the number of problems per level. G1$\to$G7 uses the 95/5 schedule; Uniform ending is described in Section~\ref{sec:uniform-ending}.}
\label{tab:math500-levels}
\vspace{5pt}
\scriptsize
\setlength{\tabcolsep}{1pt}
\renewcommand{\arraystretch}{1.15}
\begin{tabular*}{\linewidth}{@{\extracolsep{\fill}}ccccccccc@{}}
\toprule
\multirow{2}{*}{Model} & \multirow{2}{*}{Method} & \multirow{2}{*}{Seed} & Level 1 & Level 2 & Level 3 & Level 4 & Level 5 & Overall \\
& & & ($n=43$) & ($n=90$) & ($n=105$) & ($n=128$) & ($n=134$) & ($n=500$) \\
\midrule
\multirow{12}{*}{\model{Qwen3-0.6B}} & \multirow{4}{*}{Uniform} & 0 & 72.1 & 58.9 & 57.1 & 37.5 & 18.7 & 43.4 \\
 &  & 1 & 79.1 & 57.8 & 51.4 & 40.6 & 23.9 & 44.8 \\
 &  & 2 & 74.4 & 53.3 & 48.6 & 29.7 & 19.4 & 39.0 \\
 &  & mean & \(75.2\)\sd{3.6} & \(56.7\)\sd{2.9} & \(52.4\)\sd{4.4} & \(35.9\)\sd{5.6} & \(20.6\)\sd{2.8} & \(42.4\)\sd{3.0} \\
\addlinespace[3pt]
 & \multirow{4}{*}{G1$\to$G7} & 0 & 83.7 & 64.4 & 58.1 & 46.9 & 23.1 & 49.2 \\
 &  & 1 & 83.7 & 68.9 & 52.4 & 43.8 & 23.1 & 48.0 \\
 &  & 2 & 76.7 & 65.6 & 53.3 & 43.0 & 27.6 & 48.0 \\
 &  & mean & \(81.4\)\sd{4.0} & \(66.3\)\sd{2.3} & \(54.6\)\sd{3.1} & \(44.5\)\sd{2.1} & \(24.6\)\sd{2.6} & \(48.4\)\sd{0.7} \\
\addlinespace[3pt]
 & \multirow{4}{*}{Uniform ending} & 0 & 83.7 & 63.3 & 52.4 & 35.9 & 20.1 & 44.2 \\
 &  & 1 & 74.4 & 62.2 & 49.5 & 39.8 & 20.1 & 43.6 \\
 &  & 2 & 69.8 & 60.0 & 50.5 & 39.8 & 26.1 & 44.6 \\
 &  & mean & \(76.0\)\sd{7.1} & \(61.9\)\sd{1.7} & \(50.8\)\sd{1.5} & \(38.5\)\sd{2.3} & \(22.1\)\sd{3.4} & \(44.1\)\sd{0.5} \\
\midrule
\multirow{12}{*}{\model{Qwen3-1.7B}} & \multirow{4}{*}{Uniform} & 0 & 81.4 & 64.4 & 54.3 & 42.2 & 21.6 & 46.6 \\
 &  & 1 & 86.0 & 65.6 & 57.1 & 40.6 & 24.6 & 48.2 \\
 &  & 2 & 74.4 & 57.8 & 60.0 & 39.1 & 18.7 & 44.4 \\
 &  & mean & \(80.6\)\sd{5.9} & \(62.6\)\sd{4.2} & \(57.1\)\sd{2.9} & \(40.6\)\sd{1.6} & \(21.6\)\sd{3.0} & \(46.4\)\sd{1.9} \\
\addlinespace[3pt]
 & \multirow{4}{*}{G1$\to$G7} & 0 & 88.4 & 77.8 & 63.8 & 51.6 & 23.1 & 54.4 \\
 &  & 1 & 86.0 & 70.0 & 61.0 & 50.8 & 31.3 & 54.2 \\
 &  & 2 & 83.7 & 66.7 & 55.2 & 50.0 & 26.9 & 50.8 \\
 &  & mean & \(86.0\)\sd{2.3} & \(71.5\)\sd{5.7} & \(60.0\)\sd{4.4} & \(50.8\)\sd{0.8} & \(27.1\)\sd{4.1} & \(53.1\)\sd{2.0} \\
\addlinespace[3pt]
 & \multirow{4}{*}{Uniform ending} & 0 & 81.4 & 70.0 & 59.0 & 45.3 & 29.1 & 51.4 \\
 &  & 1 & 81.4 & 64.4 & 53.3 & 47.7 & 23.9 & 48.4 \\
 &  & 2 & 88.4 & 70.0 & 59.0 & 44.5 & 23.9 & 50.4 \\
 &  & mean & \(83.7\)\sd{4.0} & \(68.1\)\sd{3.2} & \(57.1\)\sd{3.3} & \(45.8\)\sd{1.6} & \(25.6\)\sd{3.0} & \(50.1\)\sd{1.5} \\
\bottomrule
\end{tabular*}
\end{table}

\begin{table}[t]
\centering
\definecolor{mixgain}{HTML}{78BD8A}
\definecolor{mixloss}{HTML}{E58C85}
\caption{\textbf{\mathsynth mixed with \dclm.} \mathsynth and \dclm mixed in equal proportions at 1BT; the \dclm documents are interspersed uniformly and only the order of the mathematical data changes. \dataset{ARC-Easy} and \dataset{PIQA} report 5-shot accuracy; \dataset{GSM8K} and \dataset{MATH-500} report pass@8. Uniform shows absolute scores and the G1$\to$G7 row the difference from Uniform (see Section~\ref{sec:reporting} for more details). Full scores appear in Table~\ref{tab:dclm-mix-full}.}
\label{tab:dclm-mix}
\vspace{5pt}
\scriptsize
\setlength{\tabcolsep}{0.5pt}
\renewcommand{\arraystretch}{1.3}
\begin{tabular*}{\linewidth}{@{\extracolsep{\fill}}ccccccccc@{}}
\toprule
\multirow{2}{*}{Method} & \multicolumn{4}{c}{\model{Qwen3-0.6B}} & \multicolumn{4}{c}{\model{Qwen3-1.7B}} \\
\cmidrule(lr){2-5}\cmidrule(lr){6-9}
& \dataset{ARC-Easy} & \dataset{PIQA} & \dataset{GSM8K} & \dataset{MATH-500} & \dataset{ARC-Easy} & \dataset{PIQA} & \dataset{GSM8K} & \dataset{MATH-500} \\
\midrule
Uniform & \(41.8\)\sd{0.5} & \(59.2\)\sd{0.8} & \(11.2\)\sd{1.7} & \(11.5\)\sd{1.6} & \(42.6\)\sd{0.1} & \(60.9\)\sd{0.6} & \(11.4\)\sd{1.2} & \(11.1\)\sd{0.8} \\
\midrule
\multicolumn{9}{c}{\textit{$\Delta$ mean (pp) $\pm$ paired SD}} \\
\addlinespace[2pt]
G1$\to$G7 & \cellcolor{mixloss!0.5}\(0.0\)\sd{0.7} & \cellcolor{mixgain!14.5}\(+1.2\)\sd{1.3} & \cellcolor{mixgain!22.4}\(+1.8\)\sd{1.6} & \cellcolor{mixgain!35.8}\(+2.9\)\sd{2.8} & \cellcolor{mixgain!15.8}\(+1.3\)\sd{0.5} & \cellcolor{mixgain!2.5}\(+0.2\)\sd{0.5} & \cellcolor{mixgain!7.6}\(+0.6\)\sd{1.0} & \cellcolor{mixgain!65.0}\(+5.2\)\sd{0.7} \\
\bottomrule
\end{tabular*}
\end{table}

\begin{table}[p]
\centering
\caption{\textbf{Full results for \mathsynth mixed with \dclm.} Final-checkpoint scores (\%) are given for each training seed (0, 1 and 2) and as mean $\pm$ sample SD across seeds.}
\label{tab:dclm-mix-full}
\vspace{5pt}
\scriptsize
\setlength{\tabcolsep}{1pt}
\renewcommand{\arraystretch}{1.15}
\begin{tabular*}{\linewidth}{@{\extracolsep{\fill}}cccccccccc@{}}
\toprule
\multirow{2}{*}{Method} & \multirow{2}{*}{Seed} & \multicolumn{4}{c}{\model{Qwen3-0.6B}} & \multicolumn{4}{c}{\model{Qwen3-1.7B}} \\
\cmidrule(lr){3-6}\cmidrule(lr){7-10}
& & \dataset{ARC-Easy} & \dataset{PIQA} & \dataset{GSM8K} & \dataset{MATH-500} & \dataset{ARC-Easy} & \dataset{PIQA} & \dataset{GSM8K} & \dataset{MATH-500} \\
\midrule
\multirow{4}{*}{Uniform} & 0 & 42.3 & 60.0 & 12.3 & 12.0 & 42.7 & 61.4 & 10.1 & 11.8 \\
 & 1 & 41.8 & 59.1 & 12.1 & 9.8 & 42.6 & 60.2 & 12.1 & 11.2 \\
 & 2 & 41.3 & 58.3 & 9.3 & 12.8 & 42.6 & 61.1 & 12.1 & 10.2 \\
 & mean & \(41.8\)\sd{0.5} & \(59.2\)\sd{0.8} & \(11.2\)\sd{1.7} & \(11.5\)\sd{1.6} & \(42.6\)\sd{0.1} & \(60.9\)\sd{0.6} & \(11.4\)\sd{1.2} & \(11.1\)\sd{0.8} \\
\midrule
\multirow{4}{*}{G1$\to$G7} & 0 & 41.6 & 59.8 & 12.8 & 15.4 & 44.6 & 61.0 & 9.6 & 16.2 \\
 & 1 & 41.6 & 60.4 & 13.3 & 15.2 & 43.6 & 60.7 & 13.6 & 16.6 \\
 & 2 & 42.0 & 60.7 & 13.0 & 12.6 & 43.5 & 61.5 & 12.9 & 16.0 \\
 & mean & \(41.8\)\sd{0.3} & \(60.3\)\sd{0.4} & \(13.0\)\sd{0.3} & \(14.4\)\sd{1.6} & \(43.9\)\sd{0.6} & \(61.1\)\sd{0.4} & \(12.1\)\sd{2.1} & \(16.3\)\sd{0.3} \\
\bottomrule
\end{tabular*}
\end{table}

\begin{table}[p]
\centering
\caption{\textbf{Full results for grade-7-only training.} Final-checkpoint scores (\%) are given for each training seed (0, 1 and 2) and as mean $\pm$ sample SD across seeds.}
\label{tab:g7-only-full}
\vspace{5pt}
\scriptsize
\setlength{\tabcolsep}{1pt}
\renewcommand{\arraystretch}{1.15}
\begin{tabular*}{0.62\linewidth}{@{\extracolsep{\fill}}cccccc@{}}
\toprule
\multirow{3}{*}{Method} & \multirow{3}{*}{Seed} & \multicolumn{2}{c}{\dataset{GSM8K}} & \multicolumn{2}{c}{\dataset{MATH-500}} \\
\cmidrule(lr){3-4}\cmidrule(lr){5-6}
& & avg@8 & pass@8 & avg@8 & pass@8 \\
\midrule
\multirow{4}{*}{Uniform} & 0 & 3.3 & 18.0 & 3.5 & 18.0 \\
 & 1 & 4.5 & 21.7 & 3.8 & 16.2 \\
 & 2 & 4.5 & 21.4 & 3.8 & 18.4 \\
 & mean & \(4.1\)\sd{0.7} & \(20.3\)\sd{2.1} & \(3.7\)\sd{0.2} & \(17.5\)\sd{1.2} \\
\midrule
\multirow{4}{*}{G1$\to$G7} & 0 & 6.9 & 27.7 & 4.8 & 21.6 \\
 & 1 & 5.5 & 24.6 & 3.8 & 17.0 \\
 & 2 & 5.3 & 24.2 & 5.1 & 21.2 \\
 & mean & \(5.9\)\sd{0.9} & \(25.5\)\sd{1.9} & \(4.5\)\sd{0.7} & \(19.9\)\sd{2.5} \\
\addlinespace[3pt]
\multirow{4}{*}{G1$\to$G7 + inter.} & 0 & 6.3 & 25.8 & 4.4 & 18.0 \\
 & 1 & 5.9 & 25.2 & 4.2 & 18.8 \\
 & 2 & 3.8 & 18.7 & 2.5 & 14.0 \\
 & mean & \(5.4\)\sd{1.3} & \(23.2\)\sd{4.0} & \(3.7\)\sd{1.1} & \(16.9\)\sd{2.6} \\
\midrule
\multirow{4}{*}{Grade 7 only} & 0 & 4.8 & 21.8 & 4.6 & 20.0 \\
 & 1 & 3.8 & 19.5 & 5.6 & 20.2 \\
 & 2 & 2.8 & 16.6 & 4.8 & 20.6 \\
 & mean & \(3.8\)\sd{1.0} & \(19.3\)\sd{2.6} & \(5.0\)\sd{0.5} & \(20.3\)\sd{0.3} \\
\bottomrule
\end{tabular*}
\end{table}

\begin{table}[p]
\centering
\caption{\textbf{Full scores for the 2BT comparison.} \model{Qwen3-0.6B}. avg@8 and pass@8 (\%) after 1BT and after 2BT for each training seed, and mean $\pm$ sample SD across seeds. After 1BT, G1$\to$G6, then G7 has seen only grades 1--6, and Grade 7, seen twice has completed its first epoch.}
\label{tab:g7-2bt-full}
\vspace{5pt}
\scriptsize
\setlength{\tabcolsep}{1pt}
\renewcommand{\arraystretch}{1.15}
\begin{tabular*}{\linewidth}{@{\extracolsep{\fill}}cccccccccc@{}}
\toprule
\multirow{3}{*}{Method} & \multirow{3}{*}{Seed} & \multicolumn{4}{c}{After 1BT} & \multicolumn{4}{c}{After 2BT} \\
\cmidrule(lr){3-6}\cmidrule(lr){7-10}
& & \multicolumn{2}{c}{\dataset{GSM8K}} & \multicolumn{2}{c}{\dataset{MATH-500}} & \multicolumn{2}{c}{\dataset{GSM8K}} & \multicolumn{2}{c}{\dataset{MATH-500}} \\
\cmidrule(lr){3-4}\cmidrule(lr){5-6}\cmidrule(lr){7-8}\cmidrule(lr){9-10}
& & avg@8 & pass@8 & avg@8 & pass@8 & avg@8 & pass@8 & avg@8 & pass@8 \\
\midrule
\multirow{4}{*}{2BT distinct grade 7} & 0 & 1.6 & 11.1 & 3.3 & 15.4 & 7.6 & 30.9 & 10.2 & 32.6 \\
 & 1 & 2.5 & 14.7 & 3.6 & 17.4 & 8.4 & 31.2 & 8.9 & 30.2 \\
 & 2 & 2.2 & 12.7 & 3.2 & 17.0 & 9.9 & 35.4 & 9.9 & 32.8 \\
 & mean & \(2.1\)\sd{0.5} & \(12.9\)\sd{1.8} & \(3.4\)\sd{0.2} & \(16.6\)\sd{1.1} & \(8.6\)\sd{1.2} & \(32.5\)\sd{2.5} & \(9.7\)\sd{0.7} & \(31.9\)\sd{1.4} \\
\addlinespace[3pt]
\multirow{4}{*}{G1$\to$G6, then G7} & 0 & 3.6 & 19.1 & 3.5 & 16.2 & 11.1 & 35.6 & 10.2 & 32.8 \\
 & 1 & 3.5 & 18.7 & 2.9 & 15.2 & 8.9 & 35.0 & 8.7 & 32.6 \\
 & 2 & 4.6 & 22.5 & 3.5 & 17.6 & 11.0 & 37.0 & 9.8 & 30.8 \\
 & mean & \(3.9\)\sd{0.6} & \(20.1\)\sd{2.1} & \(3.3\)\sd{0.4} & \(16.3\)\sd{1.2} & \(10.4\)\sd{1.3} & \(35.8\)\sd{1.1} & \(9.6\)\sd{0.8} & \(32.1\)\sd{1.1} \\
\addlinespace[3pt]
\multirow{4}{*}{Grade 7, seen twice} & 0 & 2.3 & 13.7 & 2.7 & 15.4 & 8.9 & 32.8 & 9.5 & 31.4 \\
 & 1 & 2.6 & 14.7 & 3.2 & 18.2 & 7.9 & 30.8 & 7.5 & 28.0 \\
 & 2 & 2.6 & 15.7 & 3.6 & 18.4 & 7.5 & 28.7 & 8.0 & 28.4 \\
 & mean & \(2.5\)\sd{0.2} & \(14.7\)\sd{1.0} & \(3.2\)\sd{0.4} & \(17.3\)\sd{1.7} & \(8.1\)\sd{0.8} & \(30.8\)\sd{2.1} & \(8.3\)\sd{1.0} & \(29.3\)\sd{1.9} \\
\bottomrule
\end{tabular*}
\end{table}

\begin{table}[p]
\centering
\caption{\textbf{Full scores on \codesynth.} pass@20 (\%) at the final checkpoint for each training seed, and mean $\pm$ sample SD across seeds.}
\label{tab:code-synth-full}
\vspace{5pt}
\scriptsize
\setlength{\tabcolsep}{1pt}
\renewcommand{\arraystretch}{1.15}
\begin{tabular*}{\linewidth}{@{\extracolsep{\fill}}cccccccccc@{}}
\toprule
\multirow{2}{*}{Method} & \multirow{2}{*}{Seed} & \multicolumn{4}{c}{\model{Qwen3-0.6B}} & \multicolumn{4}{c}{\model{Qwen3-1.7B}} \\
\cmidrule(lr){3-6}\cmidrule(lr){7-10}
& & \dataset{HumanEval+} & \dataset{MBPP+} & \dataset{HumanEval Pro} & \dataset{MBPP Pro} & \dataset{HumanEval+} & \dataset{MBPP+} & \dataset{HumanEval Pro} & \dataset{MBPP Pro} \\
\midrule
\multirow{4}{*}{Uniform} & 0 & 28.0 & 33.9 & 8.7 & 12.2 & 26.8 & 34.1 & 14.9 & 15.6 \\
 & 1 & 26.8 & 31.0 & 11.2 & 14.8 & 28.7 & 32.0 & 11.2 & 15.1 \\
 & 2 & 24.4 & 33.6 & 9.9 & 14.0 & 29.3 & 36.8 & 16.1 & 15.6 \\
 & mean & \(26.4\)\sd{1.9} & \(32.8\)\sd{1.6} & \(9.9\)\sd{1.2} & \(13.7\)\sd{1.4} & \(28.3\)\sd{1.3} & \(34.3\)\sd{2.4} & \(14.1\)\sd{2.6} & \(15.4\)\sd{0.3} \\
\addlinespace[3pt]
\multirow{4}{*}{P1$\to$P4 (80/20)} & 0 & 25.0 & 36.2 & 13.7 & 20.4 & 28.7 & 36.5 & 13.7 & 21.7 \\
 & 1 & 23.8 & 32.8 & 14.9 & 14.3 & 31.1 & 36.2 & 15.5 & 19.6 \\
 & 2 & 25.6 & 36.0 & 12.4 & 16.1 & 31.1 & 36.2 & 14.9 & 21.4 \\
 & mean & \(24.8\)\sd{0.9} & \(35.0\)\sd{1.9} & \(13.7\)\sd{1.3} & \(16.9\)\sd{3.1} & \(30.3\)\sd{1.4} & \(36.3\)\sd{0.2} & \(14.7\)\sd{0.9} & \(20.9\)\sd{1.1} \\
\addlinespace[3pt]
\multirow{4}{*}{P1$\to$P4, linear (95/5)} & 0 & 26.2 & 36.8 & 14.3 & 18.3 & 30.5 & 36.8 & 16.1 & 20.4 \\
 & 1 & 25.0 & 35.7 & 13.0 & 19.6 & 31.7 & 37.6 & 16.8 & 18.8 \\
 & 2 & 22.0 & 33.3 & 14.3 & 17.7 & 31.1 & 36.2 & 15.5 & 19.8 \\
 & mean & \(24.4\)\sd{2.2} & \(35.3\)\sd{1.8} & \(13.9\)\sd{0.8} & \(18.5\)\sd{1.0} & \(31.1\)\sd{0.6} & \(36.9\)\sd{0.7} & \(16.1\)\sd{0.7} & \(19.7\)\sd{0.8} \\
\bottomrule
\end{tabular*}
\end{table}

\end{document}